\documentclass[CGV,biber]{nowfnt} 
\usepackage{amsthm}
\theoremstyle{definition}
\newtheorem{defn}{Definition}[section]
\newtheorem{obs}{Observation}[section]
\usepackage{amsfonts}
\usepackage{mdwlist}
\usepackage[utf8]{inputenc}
\usepackage{comment}
\usepackage{booktabs}
\usepackage{color,soul}
\usepackage{mwe}
\usepackage{amssymb,booktabs}
\usepackage{multirow}
\usepackage{amsmath}
\usepackage{mathtools}
\usepackage{tikz}
\usepackage{booktabs,tabularx,array}
\renewcommand{\arraystretch}{1.15}

\usetikzlibrary{arrows, circuits, patterns, positioning, shapes}

\DeclareMathOperator*{\argmin}{arg\,min}

\def\piref{\pi_{\text{ref}}}
\def\pisft{\pi_{\text{sft}}}
\def\T{\mathcal{T}}
\DeclareMathOperator{\spn}{span}

\title{Robustness in Foundation Models}

\subtitle{A Priori, A Posteriori, and Post-hoc Robustness}

\maintitleauthorlist{
Ghassan AlRegib\\
Georgia Institute of Technology \\
alregib@gatech.edu
\and
Mohit Prabhushankar \\
Georgia Institute of Technology \\
mohit.p@gatech.edu
}

\issuesetup
{%
 copyrightowner={G.~AlRegib and M.~Prabhushankar},
 volume        = 18,
 issue         = 2-3,
 pubyear       = 2026,
 doi           = 10.1108/FTCGV-05-2026-0117,
 firstpage     = 141,
 lastpage      = 334,
 }

\author[1]{AlRegib,Ghassan}
\author[2]{Prabhushankar,Mohit}

\affil[1]{Georgia Institute of Technology; alregib@gatech.edu}
\affil[2]{Georgia Institute of Technology; mohit.p@gatech.edu}

\articledatabox{\nowfntstandardcitation}

\begin{document}

\onecolumn 
\begin{basedescript}{\desclabelstyle{\pushlabel}\desclabelwidth{6em}}
{\footnotesize
\item[\textbf{Citation}]{AlRegib G, Prabhushankar M (2026), "Robustness in foundation models". Foundations and Trends in Computer Graphics and Vision, Vol. 18 No. 2-3 pp. 141–334, \\ doi: https://doi.org/10.1108/FTCGV-05-2026-0117}

\item[\textbf{Bibtex}]{@article{10.1108/FTCGV-05-2026-0117,\\
    author = {AlRegib, Ghassan and Prabhushankar, Mohit},\\
    title = {Robustness in foundation models},\\
    journal = {Foundations and Trends in Computer Graphics and Vision},\\
    volume = {18},\\
    number = {2-3},\\
    pages = {141-334},\\
    year = {2026},\\
    month = {11},\\
    issn = {1572-2740},\\
    doi = {10.1108/FTCGV-05-2026-0117},\\
    url = {https://doi.org/10.1108/FTCGV-05-2026-0117},
}}

\item[\textbf{Review}]{Data of Submission : January 2026 \\ Date of Revision : July 2026 \\ Date of Accept: August 2026}

\item[\textbf{Github}]{\url{https://github.com/olivesgatech/awesome-foundation-model-lifecycle}}

\item[\textbf{Copyright}]{\textcopyright\ This author accepted manuscript is deposited under a Creative Commons Attribution Non-commercial 4.0 International (CC BY-NC) licence. This means that anyone may distribute, adapt, and build upon the work for non-commercial purposes, subject to full attribution. If you wish to use this manuscript for commercial purposes, \href{https://marketplace.copyright.com/rs-ui-web/mp}{please visit Marketplace.}}

\item[\textbf{Contact}]{\{alregib, mohit.p\}@gatech.edu \\ \url{https://alregib.ece.gatech.edu/}}

\item[\textbf{Corresponding author}]{alregib@gatech.edu}

\item[\textbf{Acknowledgment}]{The work is supported by the Franklin Foundation through the John and Marilu McCarty Chair Professorship and by the ML4Seismic Consortium at Georgia Tech.}
}
\end{basedescript}

\thispagestyle{empty}
\newpage
\clearpage
\setcounter{page}{1}

\makeabstracttitle

\begin{abstract}
Foundation models have transformed artificial intelligence by providing general-purpose representations that can be adapted to a wide range of tasks and modalities. As these models become increasingly integrated into real-world systems, robustness can no longer be viewed as a single property evaluated at deployment. Instead, robustness emerges throughout the entire lifecycle of a foundation model, from pretraining and adaptation to deployment, monitoring, and human interaction. This survey presents a unified framework for robustness in foundation models based on three complementary paradigms: \textit{a priori robustness}, which shapes representations during pretraining; \textit{a posteriori robustness}, which adapts and aligns models after training; and \textit{post hoc robustness}, which evaluates and safeguards models during deployment. We introduce primary and secondary robustness as complementary perspectives on the learning problem and use them to analyze self-supervised learning, transformers, multimodal fusion, task-specific adaptation, alignment, representation editing, red teaming, explainability, and uncertainty quantification. We further extend robustness beyond technical model properties to include socio-technical deployment factors such as accountability, fairness, privacy, human-AI interaction, and operational adoption. By organizing existing research through a lifecycle perspective, we show that robust foundation models arise not from a single technique, but from the interaction of learning objectives, adaptation mechanisms, transparency tools, and governance processes that collectively support reliable and trustworthy deployment.

\end{abstract}

\chapter{Introduction}
\label{chap:Robustness}
Robustness is an all-encompassing term used to guarantee the workings of an automated system under duress. The importance of robust AI systems are well recognized including in national memorandums~\citep{biden2024memorandum} and executive orders~\citep{biden2023executive} in the USA, and European Union Artificial Intelligence Act (AIA)~\citep{madiega2021artificial} among others. Specifically, Article 15(4) of the AIA defines robustness as \emph{errors, faults, or inconsistencies that may inadvertently occur as the system interacts with its real-world environment}. While guidelines from governmental policies provide a good start to a discussion, rarely do they translate to actionable insights for researchers. Specifically,~\cite{nolte2025robustness} discuss the deficiencies of the AIA in (i) definition of robustness, (ii) performance metrics used to assess robustness, and (iii) bias and consistency when handling inferential robustness for online and reinforcement learning. In this chapter, we start by formally defining learning and the need for robustness. We then discuss robustness-adjacent and robust-wrapped terms like reliability, resilience, sensitivity, and stability. Finally, robustness from the perspective of foundation models is considered.

\begin{figure}[t]
    \centering
    \includegraphics[width=0.99\linewidth]{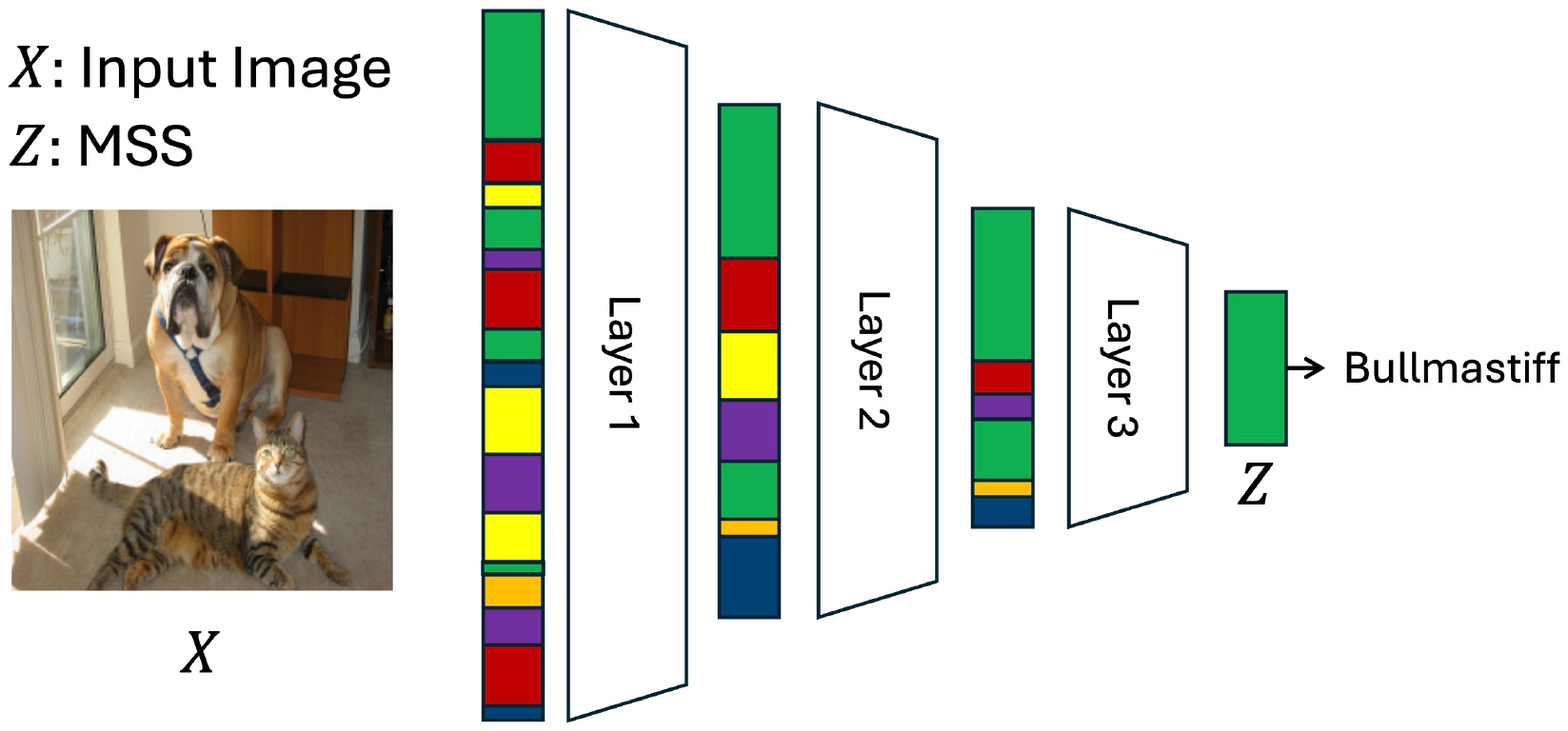}
    \caption{Information Bottleneck Principle for a classification network across multiple layers of a deep neural network. The colors correspond to semantic features in the image.}
    \label{fig:IBP}
\end{figure}

\section{The Learning-Robustness Tradeoff}
\label{sec:Chap1_LearningRobustnessTradeoff}

\subsection{The Learning Problem}
\label{subsec:Learning_Problem}
Machine Learning (ML) is a branch of Artificial Intelligence (AI) that develops data-driven algorithms, as opposed to instruction-coded algorithms, for decision making. Modern ML algorithms are generally equipped with inductive reasoning. Inductive reasoning is a feed-forward process where an algorithm has learned decision-specific patterns within data during training. At inference, the existence of learned patterns is ascertained to make pattern-specific decisions. Consider the training data domain $\mathcal{X}$, with a corresponding probabilistic random variable $X$. Let $X = {x_1, x_2, \cdots x_m}$ be some associated \emph{concepts} in $\mathcal{X}$. Note that traditional ML algorithms treat these concepts as features. However, deep learning algorithms take in data directly without a specific feature extraction stage. The idea of concepts will further be elaborated on in Section~\ref{chap:SSL}. Let $\mathcal{Y}$ denote a lower dimensional decision or target space characterized by variable $Y$.~\cite{shwartz2017opening} suggest that the learning problem in ML is equivalent to finding the minimally sufficient statistical mapping $f^*(X)$ with respect to the mutual information $I(X; Y)$,

\begin{equation}
\label{eq:minimal-sufficient-statistic}
f^*(X) = \argmin_{f_w: I(f_w(X); Y) = I(X; Y)} I(f_w(X); X),
\end{equation}

Equation~\ref{eq:minimal-sufficient-statistic} suggests two stages for decision making. During training, the model $f_w(\cdot)$ is optimized to cast $X$ into a lower dimensional space parameterized by $Y$. Note that $f^*(\cdot)$ represents the ideal model, while $f_w(\cdot)$ represents a learned model parameterized by $w$. The goal of the training phase of any ML model is to maximize the mutual information $I(f_w(X); Y)$ between the representation space $f_w(X)$ and the target distribution $Y$. To accomplish this maximization, the model must compress irrelevant information in $X$, irrelevance defined as least informative features in $X$ that lead to the lower dimensional target $Y$. In Equation~\ref{eq:minimal-sufficient-statistic}, the mutual information $I(f_w(X); X)$ between the representation $f_w(X)$ and the input distribution $X$ is minimized. Using the Lagrange multiplier $\beta$, the constrained Eq.~\ref{eq:minimal-sufficient-statistic} can be rewritten as,

\begin{equation}
\label{eq:IBP}
f^*(X) = \argmin_{f_w} I(f_w(X); X) - \beta I(f_w(X);Y).
\end{equation}

Eq.~\ref{eq:IBP} is the information bottleneck principle~\citep{tishby2000information} (IBP). IBP is inspired from the rate-distortion theory in signal processing which constructs a compression algorithm that simultaneously preserves the relevant information, and maximizes reconstruction of the input signal with the least possible loss. In deep learning, $f_w(\cdot)$ is derived from training data $D = \{y_i, x_i\}_{i=1}^{n}$ often collected from a subset of the input space $\mathcal{X}_{ID} \subset \mathcal{X}$ where the subscript ID refers to \emph{in-distribution}. As a result, the model optimizes towards the in-distribution variable $(Y_{ID}, X_{ID})$ which implies that only the sufficient information that directly leads from $X$ to $Y$ is maintained and all other information is discarded. This minimally sufficient statistic (MSS), represented by variable $Z$ is shown in Fig.~\ref{fig:IBP} in green. Note that a trained neural network processes an input $x$ through multiple computational layers, all of which work towards extracting $z$ that leads to a classification label of bull-mastiff in Fig.~\ref{fig:IBP}.

\subsection{The Robustness Problem}
\label{subsec:Robustness_Intro_Robustness}

Robustness is a broad term that has evolved over time. Robustness in signal processing literature deals with sensitivity analyses for signal estimation, detection, and quantization.~\cite{kassam2005robust} describe robust signal processing techniques \emph{``are useful in situations where imprecise a priori knowledge of input characteristics makes the sensitivity of performance to deviations from assumed conditions an important factor in the design of good signal processing schemes"}. This definition of robustness has traditionally been sufficient in literature. However, with the expanded applicability of deep learning in deployed and interactive settings, the overton window for robustness has shifted significantly. Inference typically involves processing out-of-distribution (OOD) data that may not be part of the training set, even when the data is within the training domain ($\mathcal{X}_{OOD} \subset \mathcal{X}: \mathcal{X}_{OOD} \cap \mathcal{X}_{ID} = \emptyset$).~\cite{benkerttransitional} make the case that information compression between $X$ and $f_w(X)$ produces arbitrarily bad results when $f_w$ is forced to predict on OOD data at inference. Note that the fragility of neural networks to noisy or OOD data is well documented in literature~\citep{Temel2017_CURETSR, dodge2017study, temel2018cure, Hendrycks2019ImageNetC}. In this section, we analyze robustness as a distance measure to setup the learning-robustness tradeoff. 

Let the input space $\mathcal{X}$ be equipped with a meaningful distance $d_X$. At the image level, this distance can simply be the difference between pixels. Traditional modeling with orthonormal bases leads to the construction of some model $h_w: \mathcal{X} \rightarrow \mathcal{H}$ where, the distance $d_H$, within the representation space reflects the input distance $d_X$ between two data points $\mathbf{x}_1$ and $\mathbf{x}_2$:

\begin{equation}
\label{eq:representational-feature-preservation}
   d_H(h_w(\mathbf{x}_1), h_w(\mathbf{x}_2)) = d_X(\mathbf{x}_1, \mathbf{x}_2).
\end{equation} 

~\cite{cisse2017parseval} present orthonormal weight matrices that allow Eq.~\ref{eq:representational-feature-preservation}. However, for large-scale neural networks, learning orthonormal weights is impractical. Hence, the orthonormal constraints are relaxed and analysis follows the model's rate of change via lipschitz continuity bounds. A function $f$ is termed L-Lipschitz continuous when,
\begin{equation}
\label{eq:lipshitz-feature-preservation}
   d(f(\mathbf{x}_1), f(\mathbf{x}_2)) \leq L \cdot d(\mathbf{x}_1, \mathbf{x}_2),
\end{equation} 

where $d(\cdot,\cdot)$ is some distance function. The subscripts $H$ and $X$ in distances are dropped in favor of using a common distance metric. Let $\mathbf{x}_2 = \mathbf{x}_1 + \delta$, where $\delta$ is some small perturbation. Traditionally, for a large $\delta$ and large $L$, a function $f(\cdot)$ is robust when the distance between the representations of $f(x)$ and $f(x+\delta)$ are small. Hence, the value of $L$ is inversely proportional to robustness and is generally used to define \emph{certifiable} robustness~\citep{huang2021training}. We expand on this traditional view of robustness as \emph{primary robustness} and also showcase its insufficiency by defining \emph{secondary robustness}. 

\subsubsection{Primary Robustness}
\label{subsec:Primary Robustness}

Let $f_w(\cdot)$ be a learnable neural network with parameters $w$, and $g_w(\cdot)$ be the decision function on top of the representations from $f_w(\cdot)$ such that $g_w(x):=\arg\max_k f_k(x)$. Given $d(\cdot,\cdot)$ to be an $l_p$ norm,~\cite{huang2021training} state the following regarding $L$-Lipshitz robustness of $f_w(\cdot)$ and $g_w(\cdot)$ (Proposition 3.1):

\begin{defn}[Primary Robustness]\label{obs:primary_robustness}
$g_w(\cdot)$ is provably robust under perturbations $\|\delta\|_p< \frac c L\text{margin}(f_w(x))$, i.e.
\begin{equation}\label{eq:margin_certification}
    g_w(x+\delta)=g_w(x) \quad\text{ for all } \delta \text{ with } \|\delta\|_p <  c/L\cdot \text{margin}(f_w(x)).
\end{equation}
Here $c=\sqrt[p] 2/2$ is a constant depending only on the norm $\|\cdot\|_p$, which is $1/2$ for the $\ell_\infty$-norm, and $\text{margin}(f_w(x))$ is the margin between the largest and second largest output logits.
\end{defn}

$L$-Lipshitz criterion provides \emph{certifiable} robustness that is important in safety critical applications. Note that this robustness is tied to the decision function $g_w(\cdot)$ and the existence of some ground truth distribution $\mathcal{Y}$. It follows the intuition that smaller the $L$, more is the radius of robustness (defined by $l_p$ norm) around the data point $x$. The definition of robustness in Eq~\ref{eq:margin_certification} can further be decomposed into reliability, stability, and resilience. Let $\mathcal{G}(\cdot)$ be some ground truth generating function. For instance, for the same data $x$, $\mathcal{G}(x)$ can either be a classification output $y \in \mathbb{R}^{1\times 1}$ or a segmentation output such that $y$ is the same size as $x$.

\paragraph{Reliability} is a quantifiable measure that assesses the probability that a model decides correctly under known training conditions~\citep{zissis2019r3}. Given a model trained on $X$, reliability assesses some performance metric $PI(f(x), \mathcal{G}(x))$ against known ground truth $\mathcal{G}(x)$ when $x$ is also in the domain $X$ but unseen at training. Empirically, reliability is reported as $PI(\cdot)$ against a large test dataset. Theoretically, reliability is presented as generalizability guarantees when $f(\cdot)$ and $X$ are known. Reliability is the basic requirement of any machine learning model and directly certifies robustness from Eq~\ref{eq:margin_certification}.

\paragraph{Stability} is a quantifiable measure that deals with assessing whether the outputs of a model change based on slight perturbations to the data. An algorithm is stable if there is no change. Formally, stability is measured as a performance metric $PI(f(P(x)), \mathcal{G}(P(x)))$, where $PI(\cdot)$ can be a simple moment like variance. $P(\cdot)$ is some perturbation generator that takes in an input $x$ and outputs multiple perturbed values. The perturbations can range from simple additive noise $(x_2 = x_1 + \delta)$ to more complex interventions designed to test the tolerance of input features and variables. The goal is to test the margin in Eq~\ref{eq:margin_certification} against a variety of linear and non-linear perturbations and report a variance metric that quantifies the stability of $g_w(\cdot)$ on the learned representations $f_w(\cdot)$.  

\paragraph{Resilience} is traditionally a system-wise measure that quantifies the recovery of an AI system when there is a modular failure within acceptable parameters~\citep{zissis2019r3}. Resilience can be defined as an objective performance metric $PI(f(x_r), \mathcal{G}(x))$ when an outside, and probably malicious, entity intervenes on test data $x_r = R(f(x))$ to specifically change the outputs for given models and exceed the margin from Eq~\ref{eq:margin_certification}. Adversarial attacks~\citep{goodfellow2014explaining, kurakin2018adversarial} are one instance of intervened data that are explicitly engineered to break model decisions. Note that recovering from such attacks is also part of resilience.

Reliability and stability are model-based sample-wise measure. The final quantity is derived as an expectation across a sufficiently large number of test data. Resilience, however, is a system-measure. This implies simple performance metrics like accuracy are insufficient since other components like interfaces, database, and other system-level components are maybe at fault. Note that all terminologies are measured against the original ground truth of the data. This is opposed to the following definition of secondary robustness.

\subsubsection{Secondary Robustness}
\label{subsec:Secondary Robustness}

Primary robustness asserts that $g_w(x+\delta) = g_w(x)$. $\delta$ is viewed as a nuisance that must be discarded while finding the MSS. However, research fields that employ sensitivity analyses directly oppose this assertion. 

\paragraph{Sensitivity} is a quantifiable measure that deals with adding generic perturbations to the test data $x' = P(x)$ and assessing some performance metric $PI(f(x'), \mathcal{G}(x'))$. The perturbations can range from simple noise to more complex interventions designed to test the tolerance of input features and variables. Sensitivity analysis is popular in specialized applications where tolerance is critical including in environmental engineering~\citep{razavi2021future}, biomedical clinical trials~\citep{thabane2013tutorial}, and deep space imaging~\citep{leboulleux2018sensitivity} among others. However, sensitivity analyses is generally dealt at training, specifically with the design of experiments. In this article, we discuss it as an evaluation benchmark. Note that the difference between sensitivity and stability is (i) ground truth for comparison within $PI(\cdot)$ is against the original data $\mathcal{G}(x)$ rather than perturbed data $\mathcal{G}(x')$, and (ii) while sensitivity is also used to assess variable importance within $x'$, stability is analyzed for simple noise perturbations. For predictive models, stability is generally the same as sensitivity. However, in some other applications like regression and segmentation, stability and sensitivity give rise to different results.

\begin{defn}[Secondary Robustness]\label{obs:secondary_robustness}
Given a ground truth generating function $\mathcal{G}(\cdot)$ and distance in the representation space $d(\cdot,\cdot)$, we say that $f_w(\cdot)$ is secondarily robust under perturbations
$\|\delta\|_p < \frac{c}{L}\text{margin}(f_w(x))$ if the representation displacement is L-Lipschitz equivalent to the target displacement, i.e., there exist constant $L$ such that
\begin{equation}
    d\!\left(f_w(x), f_w(x + \delta)\right)
    \leq
    L \cdot d\!\left(\mathcal{G}(x),\mathcal{G}(x+\delta)\right).
\end{equation}

Here, $c=\sqrt[p]{2}/2$ is the norm-dependent constant and
$\text{margin}(f_w(x))$ is the margin between the largest and second largest output logits. Unlike primary robustness, which concentrates on preserving the final prediction $g_w(x+\delta)=g_w(x)$, secondary robustness is concerned with
whether the model's representation is consistent with the perturbation-induced change of the data.
\end{defn}

Hence, secondary robustness indirectly connects to model predictions and quantifies whether the predictions remain aligned with the local ground-truth generator $\mathcal{G}(\cdot)$ under small input perturbations. This is appropriate when the correct label is itself perturbation-dependent, as in regression, physical systems, or other settings where the target varies smoothly with the input. In deep learning, sensitivity analysis is treated as an application-specific measurement, particularly for explainability, uncertainty, and trustworthy attributes. These are described below.

\paragraph{Explainability} is a research field dealing with identifying features that lead a model towards its decision. Visual explanations~\citep{prabhushankar2020contrastive} identify such features in images and videos.~\cite{alregib2022explanatory} provide a probabilistic definition of explainability and categorization of evaluatory techniques. Robustness is a class of targeted evaluatory technique where more interpretable models are ~\cite{nielsen2022robust} connects robustness within the field of explainability as an evaluatory mechanism.~\cite{prabhushankar2022introspective} utilize explainability techniques at inference to construct more robust models.~\cite{wang2021robust} connect adversarial robustness to explainability. Note that explainability is part of the larger field of interpretability~\citep{garouani2024investigating}. Interpretability refers to the extent to which a model's internal mechanisms are transparent and understandable to humans. A model is said to be interpretable when its structure enables a human user to inspect and understand the mathematical operations that transform an input to an output. Classical techniques like sparse linear models, decision trees, and rule-based systems are inherently interpretable. While interpretability is defined as a system-wise measure~\citep{doshi2017towards}, explainability is model- and instance-specific. In this article, we concentrate on robustness of instance-specific outputs and hence, focus on explainability in Chapter~\ref{chap:Explainability}.

\paragraph{Uncertainty} quantification is a broad research field that assigns probabilities regarding decisions made under some unknown states of the system. A number of techniques including~\citep{gal2016dropout, van2020uncertainty, benkert2023gaussian, zhou2022ramifications, lee2022gradient, lee2023probing, prabhushankar2024counterfactual, prabhushankar2024voice, benkerttransitional} quantify uncertainty as a probability score. In deep learning, UQ is studied as a function of its source. If the source of uncertainty is the inherent sampling within training data, it is termed aleatoric uncertainty. Otherwise, uncertainty originates because of the misspecification of the model used and is termed epistemic uncertainty. On non-simulated data, there is no \emph{ground truth} for uncertainty~\citep{prabhushankar2024cracks}. Hence, experimental setups with progressively increasing perturbations~\citep{prabhushankar2024voice} or out-of-distribution data~\citep{benkerttransitional, lee2023probing} are employed to gauge uncertainty. A model that is more robust against perturbed data is assumed to be less uncertain.

\paragraph{Trust} is an esoteric quantity~\citep{prabhushankar2024counterfactual} that is only indirectly related to robustness. A direct definition of trust is provided in~\cite{josang2006trust} based on subjective logic where trust is a quantification that is dependent on belief, uncertainty, and apriori probability of new data. Similarly,~\cite{jiang2018trust} describe trust for the application of classification as agreement between the classifier and a modified nearest-neighbor classifier on the testing example. However, these definitions are not transferable to large-scale foundation models. Instead, \emph{trust} is replaced by \emph{trustworthiness attributes} for models. Characterizing these attributes is an active research field with~\cite{toreini2020relationship} identifying fairness, explainability, auditability and safety of ML models as trustworthiness attributes. A governance based perspective on trustworthiness attributes is presented in~\cite{shneiderman2020bridging}.~\cite{varshney2022trustworthy} pedagogically describe applications that satisfy the trustworthiness attributes of performance, reliability, human interaction, and aligned purpose. In the field of computer vision, traditional robustness applications including explainability~\citep{alregib2022explanatory}, out-of-distribution detection~\citep{lee2023probing, huang2021importance}, adversarial detection~\citep{lee2022gradient}, interpretability~\citep{doshi2017towards}, causal analysis~\citep{chalupka2014visual, prabhushankar2021extracting}, noise robustness~\citep{prabhushankar2022introspective}, anomaly detection~\citep{kwon2020backpropagated}, misprediction detection~\citep{prabhushankar2024counterfactual}, visual uncertainty quantification~\citep{kendall2017uncertainties}, and bias detection~\citep{serna2021insidebias} are trustworthiness attributes.

\cite{park2023quantifying} take a direct view of secondary robustness by asserting that for some test data $x'$ there may exist multiple embeddings $x'_s$ satisfying
\begin{equation} \label{eq:nb}
    d(f_w(\mathbf{x}'), f_w(\mathbf{x}'_s)) \leq L \cdot d(\mathbf{x}', \mathbf{x}'_s). 
\end{equation}
Given $g_w$ is Lipschitz continuous, the variance of downstream prediction at $x'$ is bounded by:
\begin{equation} \label{eq:ens_var}
\text{Var}(g_{i}(f_w(\mathbf{x}')) \le (\sqrt{2} L_t d(\mathbf{x}', \mathbf{x}'_s) + \sigma_{r,t})^2.
\end{equation}

In this case, the variance of output predictions is an indicator of robustness.

\subsection{The Primary-Secondary Robustness Tradeoff in the Learning Problem}
\label{subsec:Robustness_Intro_Learninig-Robustness-Paradox}

Our goal is to connect robustness constraints with the learning problem in Equation~\ref{eq:minimal-sufficient-statistic}. This tradeoff is well researched in literature and sometimes referred to as accuracy-robustness tradeoff~\citep{tsipras2018robustness}. Specifically,~\cite{tsipras2018robustness} demonstrate the tradeoff between accuracy and adversarial robustness both theoretically and empirically.~\cite{ilyas2019adversarial} tie adversarial samples with predictive, but brittle, non-robust features learned during training. They analyze the tradeoff by curating training datasets that separate robust and non-robust features.~\cite{prabhushankar2021extracting} analyze such robust and non-robust features interms of causal and context feature selection for interpretability.~\cite{tramer2020adaptive} discuss primary-vs-secondary tradeoff under the names sensitivity-based and invariance-based adversarial examples.~\cite{pang2022robustness} further distinguish between local invariance and local equivariance. ~\cite{zhang2019theoretically} propose a theoretically motivated TRADES (TRadeoff-inspired Adversarial DEfense via Surrogate-loss minimization) technique to mitigate the accuracy-robustness tradeoff in adversarial examples.~\cite{schneider2024understanding} showcase the learning phases in a neural network based on information retention, thereby providing guidelines for generalizability and transfer learning before learning completion. Finally,~\cite{jacobsen2018excessive} discuss the consequences of overfitting to either primary or secondary robustness definitions. Given that the task, data, and interactions are unknown in modern deployed neural networks, this paper expands the definition of robustness and the resulting tradeoff.  

\begin{defn}[Primary-Secondary Robustness Tradeoff]\label{obs:Paradox}
    Preserving distances in the learned representation space is beneficial if the preserved distances contribute to primary robustness (i.e. learn label distributions), and oppose the learning problem otherwise. 
\end{defn}

Let \(\Tilde{X} = X + \delta\), where \(\delta\) is an admissible perturbation. Define the
\emph{primary robustness error} as

\[
e_P(\Tilde{X})
=
d_Y\bigl(f(\Tilde{X}), \mathcal{G}(X)\bigr),
\]

and the \emph{secondary robustness error} as

\[
e_S(\Tilde{X})
=
d_Y\bigl(f(\Tilde{X}), \mathcal{G}(\Tilde{X})\bigr).
\]

The primary error compares the model's prediction on the perturbed input \(\Tilde{X}\) against the original ground truth \(\mathcal{G}(X)\). The secondary error compares the
model's prediction on the perturbed input \(\Tilde{X}\) against the perturbed ground truth \(\mathcal{G}(\Tilde{X})\). Note that, for simplicity, we assume the distance $d_Y(\cdot,\cdot)$ is defined in the label space.

By the triangle inequality,

\[
d_Y\bigl(\mathcal{G}(x), \mathcal{G}(\Tilde{X})\bigr)
\le
d_Y\bigl(\mathcal{G}(X), f(\Tilde{X})\bigr)
+
d_Y\bigl(\mathcal{G}(\Tilde{X}), f(\Tilde{X})\bigr).
\]

Equivalently,

\[
e_P(\Tilde{X}) + e_S(\Tilde{X})
\ge
d_Y\bigl(\mathcal{G}(X), \mathcal{G}(\Tilde{X})\bigr).
\]

Thus, whenever the true target changes significantly under the perturbation, a model cannot simultaneously have small primary and secondary error at the same perturbed point. The amount of target variation inside the perturbation set imposes a lower bound on the combined error.

For a perturbation set

\[
B_\varepsilon(X)
=
\{\Tilde{X} \in X : d_X(\Tilde{X},X) \le \varepsilon\},
\]

define the worst-case primary and secondary errors as

\[
R_P(f;X,\varepsilon)
=
\sup_{\Tilde{X} \in B_\varepsilon(X)}
d_Y\bigl(f(\Tilde{X}), \mathcal{G}(X)\bigr),
\]

and

\[
R_S(f;x,\varepsilon)
=
\sup_{\Tilde{X} \in B_\varepsilon(X)}
d_Y\bigl(f(\Tilde{X}), \mathcal{G}(\Tilde{X})\bigr).
\]

Then the pointwise inequality implies the lower bound

\[
R_P(f;x,\varepsilon) + R_S(f;x,\varepsilon)
\ge
\sup_{\Tilde{X} \in B_\varepsilon(X)}
d_Y\bigl(\mathcal{G}(X), \mathcal{G}(\Tilde{X})\bigr).
\]

Therefore, the tradeoff between primary and secondary robustness is controlled by the local variation of the ground-truth function \(\mathcal{G}\). If \(\mathcal{G}\) is invariant
on \(B_\varepsilon(X)\), then the two robustness notions are compatible. If \(\mathcal{G}\) varies substantially on \(B_\varepsilon(x)\), then enforcing invariance to the
original target \(\mathcal{G}(X)\) conflicts with tracking the perturbed target \(\mathcal{G}(\Tilde{X})\).

For squared regression loss, suppose \(Y\) is a Hilbert space and the loss is
\(\| \cdot \|^2\). Then, for any \(a,b,u \in Y\),

\[
\|u-a\|^2 + \|u-b\|^2
\ge
\frac{1}{2}\|a-b\|^2.
\]

Taking

\[
u = f(\Tilde{X}), \qquad a = \mathcal{G}(X), \qquad b = \mathcal{G}(\Tilde{X}),
\]

we obtain

\[
\|f(\Tilde{X})-\mathcal{G}(X)\|^2
+
\|f(\Tilde{X})-\mathcal{G}(\Tilde{X})\|^2
\ge
\frac{1}{2}
\|\mathcal{G}(X)-\mathcal{G}(\Tilde{X})\|^2.
\]

Thus, for squared loss,

\[
R_P^{(2)}(f;x,\varepsilon)
+
R_S^{(2)}(f;x,\varepsilon)
\ge
\frac{1}{2}
\sup_{\Tilde{X} \in B_\varepsilon(X)}
\|\mathcal{G}(X)-\mathcal{G}(\Tilde{X})\|^2,
\]

where

\[
R_P^{(2)}(f;x,\varepsilon)
=
\sup_{\Tilde{X} \in B_\varepsilon(X)}
\|f(\Tilde{X})-\mathcal{G}(X)\|^2
\]

and

\[
R_S^{(2)}(f;x,\varepsilon)
=
\sup_{\Tilde{X} \in B_\varepsilon(X)}
\|f(\Tilde{X})-\mathcal{G}(\Tilde{X})\|^2.
\]

This gives a formal expression of the tradeoff:

\[
\boxed{
R_P^{(2)}(f;x,\varepsilon)
+
R_S^{(2)}(f;x,\varepsilon)
\ge
\frac{1}{2}
\sup_{\Tilde{X} \in B_\varepsilon(x)}
\|\mathcal{G}(X)-\mathcal{G}(\Tilde{X})\|^2
}
\]

The tradeoff is therefore a geometric consequence of the target function itself. Enforcing primary robustness encourages local invariance, while enforcing secondary robustness encourages the model to track local variation in the ground truth. Note that this tradeoff is studied in adversarial robustness literature and the formulation of primary robustness in Eq.~\ref{eq:margin_certification} is an adversarial robustness problem.~\cite{shafahi2018adversarial} argue that adversarial examples are inevitable in geometrically high-dimensional spaces. Under geometric and distributional assumptions of the data and for the application of classification, inputs are either already misclassified or lie close to a region assigned to another class. The authors further provide theoretical bounds that connect dimensionality and distribution with guarantees of the existence of adversarial examples. Techniques like adversarial training~\citep{madry2017towards} can partially address this problem based on some knowledge of the downstream task and data. 

We follow the mutual-information analysis of~\cite{benkerttransitional} to showcase a theoretical approach to addressing the tradeoff. Let $(\mathcal{X}, d_X)$ be a metric input space with random variable $X \sim p_X$, and let the input space be partitioned into unique distance sets
\[
    \mathcal{X} = \bigcup_{k=1}^{N_p} M_k,
    \qquad
    \bigcap_{k=1}^{N_p} M_k = \emptyset,
\]
where each $M_k$ is defined with respect to a fixed anchor point $x_k$ and induces an injective distance map
\[
    f_k^X(x) = d_X(x_k, x), \qquad x \in M_k.
\]
We define the learned representation $f_w:\mathcal{X}\to\mathcal{F}$ and a transitional representation $\Delta f_w:\mathcal{X}\to\mathcal{V}$.

We separate the learning objective into a \emph{primary} compression term and a
\emph{secondary} distance-preservation term:
\begin{equation}
\label{eq:primary_secondary_distance_objective}
f^*(X)
=
\arg\min_{f_w}
\sum_{k=1}^{N_p}
\underbrace{
\mathrm{diam}\!\left(f_w(M_k)\right)
}_{\text{primary compression}}
\;-\;
\beta
\sum_{k=1}^{N_p}
\underbrace{
\mathrm{diam}\!\left(\Delta f_w(M_k)\right)
}_{\text{secondary distance preservation}},
\end{equation}
where
\[
    \mathrm{diam}\!\left(f_w(M_k)\right)
    =
    \sup_{x_i,x_j \in M_k}
    d_{\mathcal{F}}\!\left(f_w(x_i), f_w(x_j)\right),
\]
and
\[
    \mathrm{diam}\!\left(\Delta f_w(M_k)\right)
    =
    \sup_{x_i,x_j \in M_k}
    d_{\mathcal{V}}\!\left(\Delta f_w(x_i), \Delta f_w(x_j)\right).
\]

The first term enforces compression within each partition $M_k$, collapsing the injective distance structure in the final representation and thereby removing information needed for secondary robustness. The second term preserves the injective distance geometry in a transitional representation, so that
distance information remains available for secondary tasks like uncertainty estimation, before it is collapsed by later layers. Equivalently, secondary robustness requires that there exists a strictly monotone map $\phi_k$ such that:

\begin{equation}
\label{eq:secondary_injective_tracking}
d_{\mathcal{V}}\!\left(\Delta f_w(x_k), \Delta f_w(x)\right)
=
\phi_k\!\left(d_X(x_k, x)\right),
\qquad x \in M_k,
\end{equation}
while primary robustness allows the final predictor to collapse
within-partition variation as long as the label-relevant partition identity is preserved.~\cite{benkerttransitional} use uncertainty quantification to quantify secondary robustness.

\begin{figure}[t]
    \centering
    \includegraphics[width=0.99\linewidth]{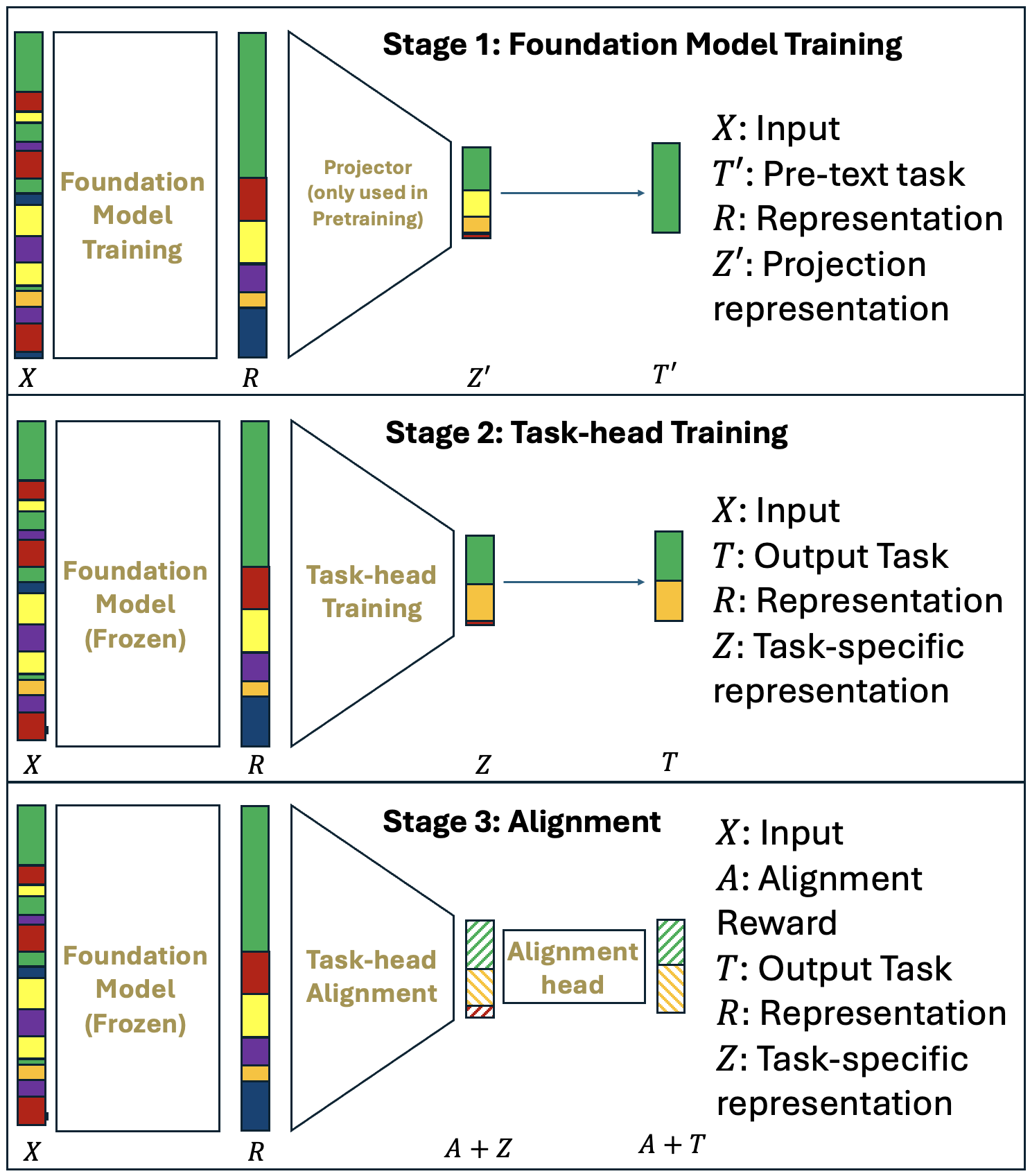}
    \caption{Three stages of application-specific foundation model training.}
    \label{fig:Training_stages}
\end{figure}

However, all discussed approaches to addressing the tradeoff assume the existence of benchmarks and applications for primary-secondary robustness. Modern foundation models are adapted across applications and data, and the knowledge of the downstream task and deployment adversaries maybe unknown. Theoretical bounds and approaches maybe inapplicable in these settings. Practical approaches to resolving the tradeoff include label-independent training objectives in self-supervised learning~\citep{bardes2021vicreg}, improvements in transformer architectures by explicitly reducing sensitivity~\citep{guo2023improving}, and multimodal information fusion~\citep{kim2026countering}. These are further elaborated in Chapters~\ref{chap:SSL}, and ~\ref{chap:Transformer}.

\section{Foundation Models}
\label{sec:foundation models}
The training of foundation models is described in~\cite{bommasani2021opportunities} as \emph{transfer learning at-scale}. Billions of samples and terabytes of data are integrated during learning to construct foundation models. For instance, the Segment Anything Model (SAM)~\citep{kirillov2023segment} is a foundation model specializing in visual segmentation tasks. SAM allows users to provide prompts, such as bounding boxes or point prompts~\citep{quesada2024pointprompt}, promoting interactivity between SAM and the user. SAM is trained on $11$ billion object masks using self-supervised learning (SSL) strategies. Self-supervised learning (SSL) refers to a family of unsupervised training strategies that generates a pretext task to be optimized for during training~\citep{gui2024survey}. While learning this pretext task, the model produces a corresponding representation space that reflects the structure of the original data space without needing explicit tasks and annotations. Since learning is not tied to any given task, SSL is a key step in constructing foundation models. In addition to vision foundation models, multi-modal foundation models including text-to-image models like DALL-E~\citep{dall}, and language-based Generative Pre-trained Transformer (GPT) models~\citep{gpt} utilize some variants of SSL during training. User-facing applications like ChatGPT are built on top of these foundation models. Additionally, transformer architectures that do not necessarily make any assumptions regarding the properties of data, form the backbone architectures. 

\paragraph{Foundation Model Architecture.} The architecture of foundation models can be divided into two parts: (i) encoder for representation learning, and (ii) task specific network-head. The encoder is generally a transformer architecture while the network head is dependent on the application. For segmentation in SAM model, the network head is a complicated decoder with multiple transformers and multi-layer perceptrons (MLP). For domain-specific applications like biomarker detection in optical coherence tomography (OCT) volumes~\citep{kokilepersaud2023clinically}, a simple MLP is the network head. The encoder architecture is generally trained in an SSL fashion while the network head is trained application-dependent and trained in a supervised fashion. The generalizability of SSL and the multi-modal long-context attention within transformers are key in foundation models adapting to different domains. To enable this adaptability, foundation models leverage user prompts as a means of guiding the model to predict the desired outputs. Allowing users to influence the model outputs through prompts adds a layer of sensitivity. For instance, the model accuracy in few-shots learning can range between 4\% to 92\% for a given task depending on the format of the prompt \cite{sclar2023quantifying}. The robustness of Human-AI interaction is an active research area~\citep{chowdhury2026bald}. To facilitate this research field, several works have introduced visual prompt~\citep{quesada2024pointprompt}, and textual prompt datasets \cite{yu2022scaling,wang2023diffusiondb, kaviani2025hierarchical} to enable objective benchmarking and further analysis of human prompting techniques. In Chapters~\ref{chap:SSL} and~\ref{chap:Transformer}, we discuss SSL and transformers respectively.

\paragraph{LLMs vs Foundation Models.} Large Language Models (LLMs) are a class of foundation models that only deal with language data as inputs.~\cite{bommasani2021opportunities} refer to foundation models as a superset of LLMs that take in any input modality, not just language. While newer LLMs also accept visual data, they align non-language data modalities to language rather than treating each modality as its own dominant subspace. Language alignment is not always preferable under information disparity~\citep{kim2026countering} in multimodal settings. For the purpose of this article, we consider all LLMs to be foundation models, but not all foundation models are LLMs. 

\section{Robustness in Foundation Models}
\label{sec:FoundationModels_Robustness}

\cite{bommasani2021opportunities} describe the \emph{homogenization} of machine learning (ML) systems where all new methodologies consolidate around foundation models. Foundation models like llama~\citep{touvron2023llama} and SAM are open sourced and used by researchers and entrepreneurs to build task-specific applications. While homogenization makes ML systems accessible to all, it creates a single point of failure, in this case the foundation model. For instance, MedSAM~\cite{ma2024segment} finetunes on top of SAM using curated biomedical images datasets. However, the performance is observed to be similar to models trained from scratch using the same curated dataset. Fault delineation in geological subsurface images also suffers from similar performance issues~\citep{quesada2025large}.~\cite{quesada2025large} describe the domain shift between training and finetuning images as the cause for performance decrease. In-context learning~\citep{brown2020language} is an alternative form of using trained foundation models where only few prompts are used to guide models to generalize to new domains and tasks. However,~\cite{quesada2024benchmarking} showcase the inability of SAM to generalize to biomedical and seismic domains using human prompts. In supervised learning settings, these performance drops are attributed to the representation space suffering from overfitting and feature collapse. In SSL-trained foundation models, with the lack of tasks at training, objectively evaluating the trained representation space is a nontrivial challenge that lacks a clear formulation.

\section{Paradigms in Foundation Model Robustness}


A typical feature in any research field is the shifting Overton window regarding the difficulty of the task to be solved. In robustness, simple noise-based sensitivity analyses experiments have given way to resilience against complex engineered adversarial noise. In this article, we provide a logistical view of robustness, logistics defined based on the stage of learning. Robustness research and techniques fall under one of the following four paradigms:

\begin{itemize}
    \item \emph{a priori}: Translates to \emph{from earlier}. Analyzing phases of optimization to enhance dimensionality as well as grouping concepts using attention during training form the \emph{a priori} paradigm of robustness.
    \item \emph{a posteriori}: Translates to \emph{from the latter}. These applications require further evidence after a model is trained. Supervised finetuning, prompting, and reinforcement learning are examples of this paradigm.
    \item \emph{post hoc}: Translates to \emph{after this}. Applications like Out-of-Distribution detection whose goal is to use a trained model to construct scores that categorize whether inferential data is in-distribution or out-of-distribution is an example of \emph{post hoc} robustness.
    \item \emph{ad hoc}: Translated to \emph{for this}. Techniques that tackle a specific purpose are \emph{ad hoc}. For instance, anomaly detection algorithms detect data that are \emph{far} from a known distribution. To define far, the underlying distribution must be and the constrained and these constraints must be implemented during training. Unlike \emph{a priori}, \emph{ad hoc} techniques are application specific.
\end{itemize}

In this article, we concentrate on \emph{a priori} (Chapters~\ref{chap:SSL} and~\ref{chap:Transformer}), \emph{a posteriori} (Chapters~\ref{chap:Finetuning} and~\ref{chap:Alignment}), and \emph{post hoc} (Chapters~\ref{chap:Misprediction} and~\ref{chap:Explainability}). We conclude with socio-technical definition of robustness~\ref{chap:Conclusion}.

\begin{center}
\begin{table}[t!]
\tiny
\renewcommand{\arraystretch}{1.15}
\begin{tabular}{ |c c| }
 \hline
 $\mathcal{X}$ & Input domain / sample space \\
 \hline
 $X$ & Random variable associated with $\mathcal{X}$ \\
 \hline
 $x$ & Instance of a datapoint (single input sample) \\
 \hline
 $x^{(j)}$ & $j$-th feature / coordinate of a datapoint \\
 \hline
 $D$ & Dataset sampled from $\mathcal{X}$ \\
 \hline
 $n$ & Number of samples in a dataset $D$ \\
 \hline
 $m$ & Number of input features / coordinates \\
 \hline
 $p_X$ & Probability density/mass function of the input distribution \\
 \hline
 $\mathcal{Y}$ & Output space (assumed discrete in this chapter) \\
 \hline
 $Y$ & Output / target random variable \\
 \hline
 $N$ & Number of output classes \\
 \hline
 $f(\cdot)$ & Generic model \\
 \hline
 $f_w(\cdot)$ & Learnable model with parameters $w$ \\
 \hline
 $f^*(\cdot)$ & Optimal / minimally sufficient mapping \\
 \hline
 $h_w(\cdot)$ & Generic learned mapping from input to representation space \\
 \hline
 $g_w(\cdot)$ & Decision function / classifier head on top of $f_w(\cdot)$ \\
 \hline
 $\mathcal{G}(\cdot)$ & Ground-truth generating function \\
 \hline
 $\mathcal{H}$ & Representation space in the classical robustness discussion \\
 \hline
 $\mathcal{F}$ & Learned feature / representation space \\
 \hline
 $\mathcal{V}$ & Transitional representation space \\
 \hline
 $Z$ & Latent representation / minimally sufficient statistic \\
 \hline
 $\mathcal{M} = \bigcup_{k=1}^{N_p} M_k$ & Partition of $\mathcal{X}$ into unique distance sets \\
 \hline
 $M_k$ & $k$-th unique distance set / partition \\
 \hline
 $N_p$ & Number of partitions / unique distance sets \\
 \hline
 $x_k$ & Anchor point associated with partition $M_k$ \\
 \hline
 $d_X, d_Y, d_H, d_F, d_V$ & Distances in input, label, representation, feature, and transitional spaces \\
 \hline
 $\delta$ & Input perturbation \\
 \hline
 $\tilde{x}$ & Perturbed input, typically $\tilde{x} = x + \delta$ \\
 \hline
 $x'$ & Generic perturbed or test-time sample \\
 \hline
 $\|\cdot\|_p$ & $\ell_p$ norm \\
 \hline
 $L$ & Lipschitz constant \\
 \hline
 $c$ & Norm-dependent constant in certifiable robustness bounds \\
 \hline
 $\varepsilon$ & Perturbation radius \\
 \hline
 $B_\varepsilon(X)$ & $\varepsilon$-ball around $X$ in the input space \\
 \hline
 $I(\cdot;\cdot)$ & Mutual information \\
 \hline
 $\mathrm{diam}(\cdot)$ & Diameter of a set under a metric \\
 \hline
 $\beta$ & Tradeoff coefficient / Lagrange multiplier \\
 \hline
 $\varphi_k$ & Strictly monotone map linking input and transitional distances \\
 \hline
 $\mathrm{MSS}$ & Minimally sufficient statistic \\
 \hline
 $X_{\mathrm{ID}}$ & In-distribution inputs \\
 \hline
 $X_{\mathrm{OOD}}$ & Out-of-distribution inputs \\
 \hline
 $P(\cdot)$ & Perturbation generator \\
 \hline
 $P_I(\cdot)$ & Performance indicator / evaluation metric \\
 \hline
 $x_r$ & Intervened or adversarially modified test input \\
 \hline
 $R(\cdot)$ & Intervention / corruption map \\
 \hline
 $\sigma_{r,t}$ & Residual uncertainty term for task $t$ \\
 \hline
 $\mathrm{Var}(\cdot)$ & Variance operator \\
 \hline
\end{tabular}\caption{Mathematical notations used in the article.}
\end{table}
\end{center}

\chapter{\emph{A priori} Robustness I: Self-supervised Learning}
\label{chap:SSL}
Self-supervised learning (SSL) is a suite of training strategies that allow Stages 1 and 2 in Figure~\ref{fig:Training_stages}. SSL generates pseudo-labels from unlabeled data to train the underlying foundation models. Labeled data is later used to train a task-specific head while the foundation model is frozen. Recent advancements in SSL have resulted in performance metrics that approach or surpass supervised strategies across a number of tasks \citep{chen2020improved,chen2020simple,dwibedi2021little,zbontar2021barlow,bardes2021vicreg,chen2021exploring, kokilepersaud2025hex, kokilepersaud2025adadim}. In this section, we expand on the robustness of SSL strategies, specifically contrastive learning. 


\section{Self-supervised Learning}

The learning problem described in Section~\ref{subsec:Learning_Problem} and Fig.~\ref{fig:IBP} is the supervised learning paradigm. Supervised learning assumes a Markov chain $X \rightarrow Z \rightarrow Y$. This chain is predicated on the knowledge of $Y$ at training. On the other hand, self-supervised learning does not assume access to labeled data at training. 

\begin{figure}
\centering
\includegraphics[scale = 0.25]{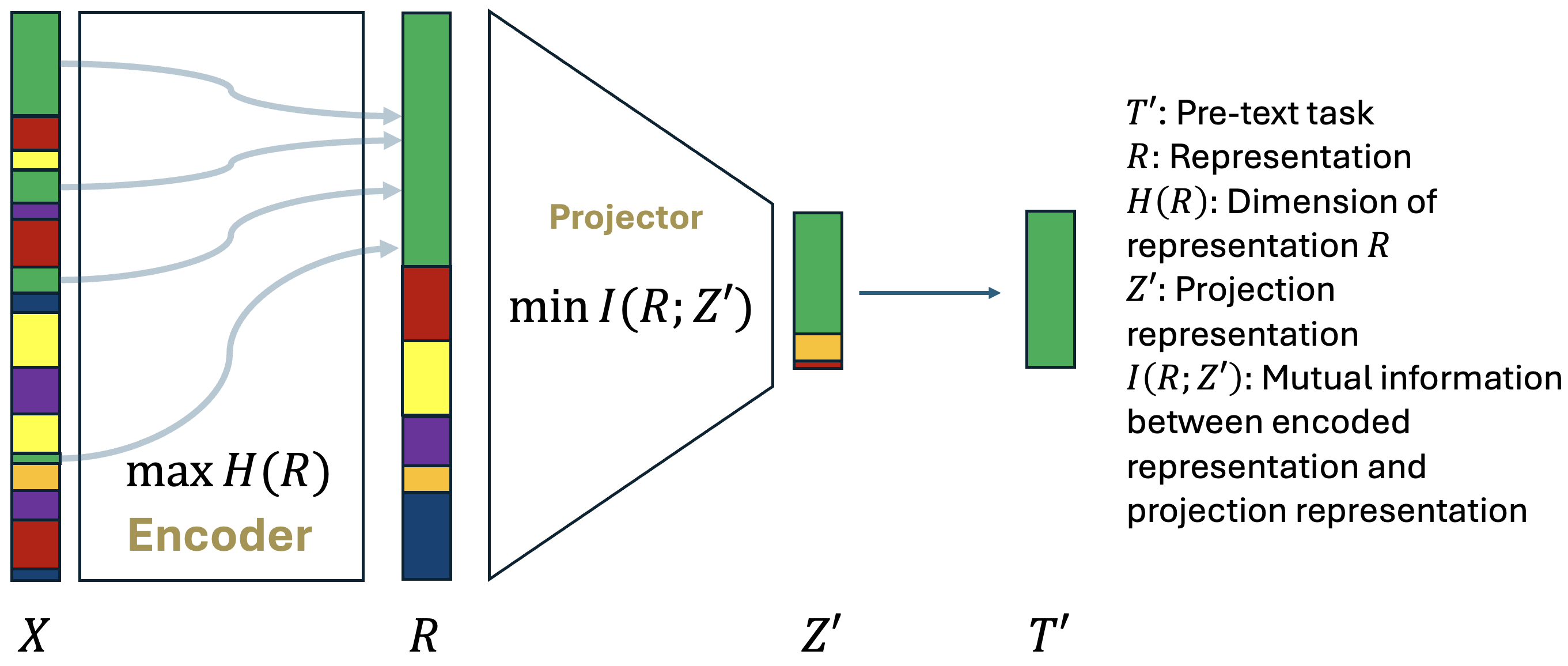}
\caption{Workflow of SSL algorithms.}\label{fig:SSL_IBP}
\end{figure}

A toy diagram of SSL information flow is presented in Fig.~\ref{fig:SSL_IBP}. Unlike supervised learning from Fig.~\ref{fig:IBP}, SSL does not create task-specific minimally sufficient statistics $Z$. Qualitatively, SSL first learns a representation space $R$ that is independent of the downstream task and labels $Y$. A projector head is learned on top of the representation space to extract some pseudo-task specific statistics $Z'$. Note that this pseudo-task is termed pretext task. The goal of the pretext task is to learn the data features in $R$. In images, this is achieved by deliberately processing the data $T'(X)$ where $T'(\cdot)$ is some transformation like rotation, masking, changing brightness, and adding noise among others. For instance, when $T'(\cdot)$ is a rotation function, SSL trains the representation $R$ to extract image features and a projector head to extract rotation-specific features $Z'$ from $R$ that predicts the angle of rotation. By separating feature learning from task-specific feature extraction, SSL provides a mechanism that allows robust foundation model training. Note that the projector is removed during inference on the true downstream task $Y$. Hence, the parameters of interest in this article are the encoder weights and their output $R$ in Fig.~\ref{fig:SSL_IBP}.

\subsection{SSL Mechanism}

\subsection{Pretext tasks}
Depending on the pretext task, there are a wide variety of SSL techniques. Different pre-text tasks enable the model to first learn various features of the images beyond the primary task, such as rotation, masking, brightness, noise, etc., to prepare for downstream prediction tasks. Unlike unsupervised learning, this approach avoids blind feature extraction by leveraging targeted auxiliary tasks. Hence, while the exact task and labels are unknown at training, the best pretext tasks maintain some relationship with the downstream tasks. Feature extraction between pseudo and downstream labels should yield similar or related features. Some common pretext tasks are described below.

\paragraph{Transformation Prediction}

Transformation Prediction task performs some transformation on data and tasks the model with trying to learn the nature of the transformation~\citep{gidaris2018unsupervised}. For instance, predicting image rotation angles is a commonly used pretext task, introduced in~\citep{chen2020simple}.

\paragraph{Masked Prediction}

Masked Prediction removes some part of the data, and the model is tasked with trying to predict what was removed~\citep{pathak2016context}. For instance, random regions in images are masked and given as inputs to the model. The model is trained to predict the missing regions using an encoder-decoder structure. In the process of masked-region prediction, the model learns features relevant to the data. 

\paragraph{Deep Clustering}

The goal of deep clustering pre-text task is to identify clusters of features and iteratively assign pseudo-labels to train the model~\citep{caron2018deep}. As the network is exposed to more data, it learns features that more semantically similar. Simple clustering algorithm like K-nearest neighbors identify subsets of the data that \emph{may} exist under a single class. Note that cluster labels are calculated across different phases of training and may align with the true classes across epochs. However, clustering may also lead to regression over time~\citep{benkert2024targeting} and reinforce biases.


\section{Contrastive learning}

Contrastive learning is a class of pre-text tasks that identifies positive and negative pairs of data, and learns to distinguish between them. The model is tasked with learning similarities to discriminate between such pairs. In this article, we describe SimCLR~\citep{chen2020simple} and VICReg~\citep{bardes2021vicreg} contrastive learning techniques that are sample-contrastive and dimension-contrastive methods respectively. Consider an image $i$ drawn from a training pool $i \in \mathcal{X}$. $i$ is passed into two random transformations $t(i) = x_i$ and $t^{'}(i) = x_i^{'}$ where $t$ and $t^{'}$ are drawn from the set of all random augmentations $T$. Both $x_i$ and $x_i^{'}$ are passed into an encoder network $f(\cdot)$. This results in the representations $f(x) = r_i$ and $f(x^{'})  = r_i^{'}$. These representations are then passed into a projection head $h(\cdot)$ that produces the embeddings $h(x_i) = z_i$ and $h(x_i^{'}) = z_i^{'}$. The collection of all representations and embeddings within a batch of $n$ samples can be represented by the $R$, $R^{'}$, $Z$, and $Z^{'}$ matrices. In this case, all matrices are composed of $n$ vectors with $F$ features. From this setup, we can compute the $L_{NCE}$ and $L_{VICReg}$ losses. $L_{NCE}$ represents a sample contrastive loss used in SimCLR while $L_{VICReg}$ represents a feature decorrelation loss used in VICReg. The two equations can be written as:
 \begin{align}
    L_{NCE} = \sum_{i\in{I}}(-z_{i}\cdot z_{i}^{'})/\tau + \underbrace{log({\sum_{a\in{A(i)}}exp(z_{i}\cdot z_{a}/\tau)}))}_{uniformity}
    \label{eq:NCE}
\end{align} 
\begin{align}
    L_{VICReg} = \lambda s(Z,Z^{'}) + \mu [v(Z) + v(Z^{'})] + \underbrace{\nu[c(Z) + c(Z^{'})]]}_{decorrelation}
    \label{eq:VICReg}
\end{align}
The second term in equation~\ref{eq:NCE} represents a sample uniformity loss as it distances the image of interest $z_i$ away from all other samples in the batch of interest $a\in A(i)$. Also, the final term in equation~\ref{eq:VICReg} represents a decorrelation loss as it tries to drive the covariance matrix of the embeddings towards an identity matrix. Both methods promote higher dimensionality in $R$ and $R'$.

\section{Robust SSL and Dimensionality}

A wide variety of works~\citep{garrido2023rankme,agrawal2022alpha,thilak2023lidar,kokilepersaud2025adadim} suggest that SSL representations should have a higher dimensionality to promote feature diversity. Both types of methods involve using an encoder to produce a representation space and then a projector to produce an embedding space where the method of interest is applied. Optimizing for higher dimensionality is done through dimension contrastive approaches~\citep{bardes2021vicreg,zbontar2021barlow,ermolov2021whitening} that encourage feature decorrelation or through a sample-contrastive method that promotes a uniform spread of sample representations~\citep{wang2020understanding, chen2020simple, chen2020improved}.

The theoretical basis behind dimensionality being a good surrogate metric for downstream performance is understood from core results in statistical learning theory.~\cite{kokilepersaud2026information} make use of Cover's Theorem~\citep{cover1965geometrical} to justify the utility of dimensionality: 

\begin{obs}
    A complex pattern-classification problem, cast in a high-dimensional space nonlinearly, is more likely to be linearly separable than in a low-dimensional space, provided that the space is not densely populated~\citep{haykin1998neural}
\end{obs}

In simpler terms, higher dimensional spaces are more separable and are more likely to result in better performance for a specific, albeit unknown, downstream task. A number of machine learning techniques including kernel methods are a direct resultant of identifying a task-informative higher dimensional space.

\begin{figure*}[htb!]
\centering
\includegraphics[scale=.3]{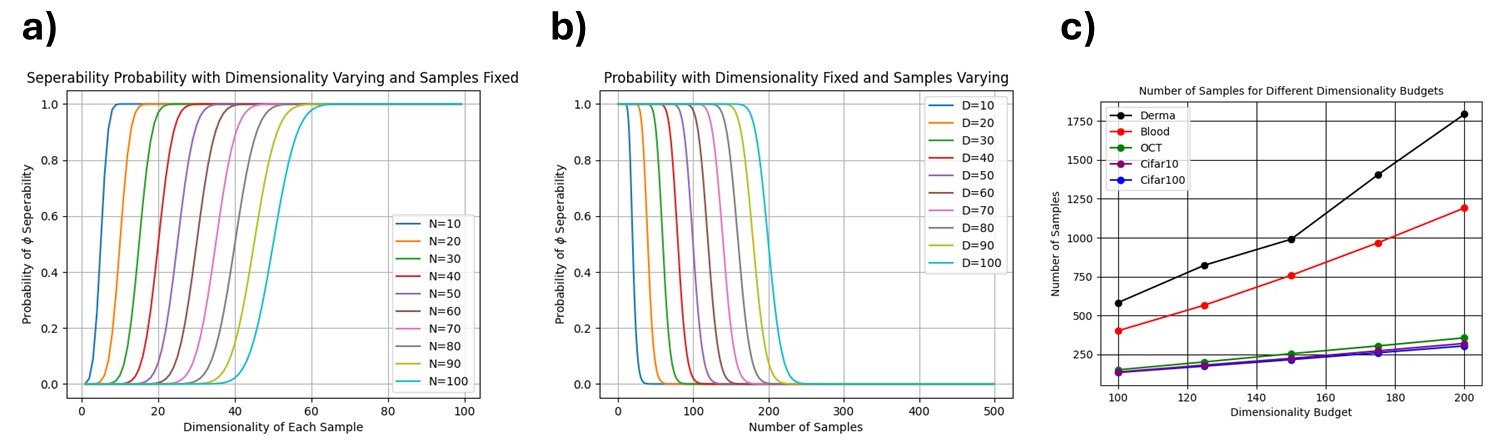}
\caption{a) A numerical simulation in~\cite{kokilepersaud2026information} of the change in probability of $\phi$ linearity similarity under a fixed number of samples $N$ and varying dimensionality. b) This is the same simulation with a fixed dimensionality $D$ and varying number of samples. c) This shows the number of samples required to reach varying budgets of dimensionality for different datasets.}
\label{fig: dim_samples}
\end{figure*}

However, the caveat of a \emph{densely populated space} is unclear. To formulate this,~\cite{cover1965geometrical} assumed the existence of patterns $X = [x_1,x_2, ..., x_N]$ that are chosen independently with some probability $\mu$ and are members of $m$-space. $N$ refers to the number of samples. Additionally, assume the existence of a measurement function $\phi$ that maps points from $m$-space to $d$-space. $\phi$-separability refers to a space that is linearly separable after the transformation $\phi(x_i)$. In the context of this article, the transformation is a neural network that maps from the image space to a corresponding representation space. If we assume that these patterns are linearly independent, then any dichotomy of $X$ is $\phi$-separable with probability $P(N,d)$ where $d$ is the dimensionality of the space. $P(N,d)$ can be formulated as: 
\begin{equation}
    P(N,d) = (\frac{1}{2})^{N-1} \sum_{k=0}^{d-1} \binom{N-1}{k}
\end{equation}
\cite{kokilepersaud2026information} perform a numerical simulation of this formula whose results are reproduced in Figures~\ref{fig: dim_samples}a and b. In Figure~\ref{fig: dim_samples}a, the number of samples are fixed and the dimensionality is varied along the x-axis. This is plotted against the probability generated from the associated $(N,d)$ pair. Note that the probability of $\phi$-separability increases as the dimensionality increases which follows the literature of traditional dimension-based metrics. However, in Figure~\ref{fig: dim_samples}b, when the dimensionality is fixed and the number of samples increases, the probability of $\phi$-separability decreases. Hence, a space with high density is a space where additional samples added do not correspond to any meaningful increase in the overall dimensionality of the space. Therefore, a dataset with this property of high density is less likely to be $\phi$-separable.

\paragraph{Quantifying dimensionality} Given an SSL representation space $R$, dimensionality is analytically defined as its entropy $H(R)$~\citep{von2018mathematical,renyi1961measures}. The entropy $H(R)$ is calculated via the eigenvalue spectra of matrix $R$. This definition of dimensionality works well in practice since $H(R)$ quantifies both feature decorrelation and uniform spread in the representation space $R$. To calculate entropy, the model of interest $f(\cdot)$ has their weights frozen and the entirety of the chosen inference dataset $X_i$ is passed into the network to produce the associated inference representation matrix $R_i$. This produces a set of representations from each inference dataset $R_i \in R_I$. The results in Figure~\ref{fig: dim_samples}c across multiple datasets are obtained in this fashion. In literature, the exponent of the spectral entropy is reported and termed as effective rank~\citep{roy2007effective}. Effective rank is given by:

\begin{equation}
    \text{exp}(-\sum_{k=1}^{\text{min}(N,K)} p_k \text{log}(p_k))
\end{equation}

where

\begin{equation}
    p_k = \frac{\sigma_k(Z)}{||\sigma(Z)||_{1}} + \epsilon,
\end{equation}
and $N$ denotes the number of samples, $K$ denotes the number of features, and $\sigma_k$ refers to the $k^{th}$ singular value of $Z$. $\epsilon$ is a term used for numerical stability that is set to a low value $1e-7$ in Figure~\ref{fig: dim_samples}.

\section{Other Robustness Evaluation Metrics}

\begin{figure}[h!]
\centering
\includegraphics[scale = .25]{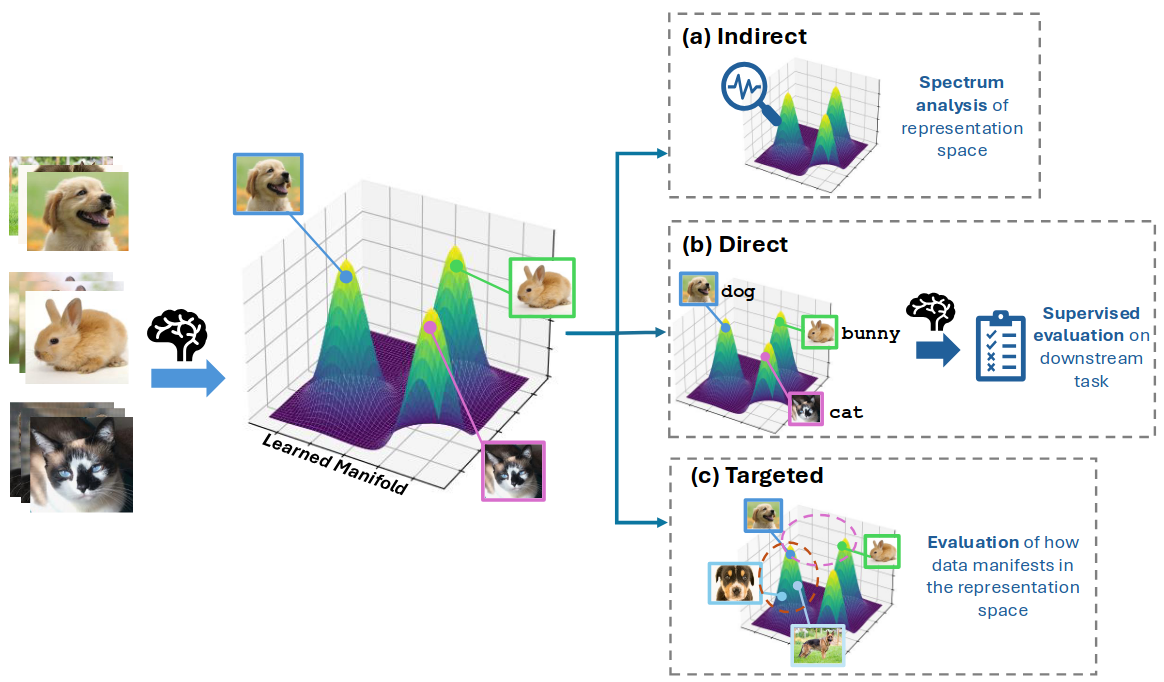}
\caption{This shows an example of a) Indirect b) Direct and c) Targeted evaluation strategies.}\label{fig: routing}
\end{figure}

We group the existing SSL representation evaluation metrics into three categories in Table~\ref{tab: taxonomy}. The three categorizations are explained via Figure~\ref{fig: routing}. Given the SSL-trained model, a batch of data is passed through the model to produce a representation space. \emph{Direct} evaluation strategies assume that this data belongs to the downstream task and the labels associated with the tasks are available~\citep{chen2020simple}. Hence, a new task-specific network is trained on top of the SSL representations and performance metrics from supervised learning like accuracy (either fine-tuning, transfer learning, or semi-supervision) are used. However, these methods rely on potentially inaccessible annotated data. Paradoxically, it also requires some understanding of the unlabeled and inaccessible training distribution to guide the model towards the task of interest. The second categorization are \emph{Indirect} approaches that construct some surrogate measure of representational quality. A well-researched surrogate measure of SSL representation quality is the degree of dimensional collapse \citep{jing2021understanding}, which is where higher-dimensional representations span a lower-dimensional subspace. Since the downstream task is unknown, representations spanning lower dimensions may miss key information. Existing work such as \citep{garrido2023rankme} measures dimensional collapse via the effective rank metric \citep{roy2007effective} or through a decay rate parameter on the eigenspectrum~\citep{agrawal2022alpha}, termed as $\alpha$-REQ. The third SSL-evaluatory categorization are \emph{Targeted} approaches. Targeted evaluation strategies identify specific properties in the representation manifold and test for their efficacy.~\cite{wang2020understanding} demonstrate that both representational alignment and uniformity of samples are desirable properties for contrastive representations.~\cite{hjelm2018learning} argue that good representations should maximize the mutual information between the input and the produced representation. Regularizing the embedding covariance matrix~\citep{bardes2021vicreg} to increase feature dimensionality is another targeted approach.~\cite{kokilepersaud2025hex} focus on the importance of local dimensionality and a method to overcome dimensional collapse at both local and global levels.

\begin{table}[]
\scriptsize
\centering
\begin{tabular}{@{}cccc@{}}
\hline
Indirect       & Direct                     & \multicolumn{2}{c}{Targeted}               \\ \hline
               &                            & Local              & Global                \\ \hline\hline
Effective Rank  & Semi-Supervised Accuracy               & Alignment        & Uniformity         \\
$\alpha$ - REQ   & Fine-Tuning Accuracy     & Equivariance    & Feature Decorrelation \\
               & Transfer Learning Accuracy & Mutual Info.  &                       \\
               & & Dimensionality &\\
              
              \hline
\end{tabular}
\caption{Indirect, Direct, and Targeted evaluation strategies for SSL.}
\label{tab: taxonomy}
\end{table}

Geometrically, uniformity is computed with respect to the distribution of points on a hypersphere, rather than the resulting space that the points lie in. This reduces how influenced the metric is by the overall dimensionality of the space. Uniformity is measured as the logarithm of the average pairwise gaussian potential of the representation after normalization onto the unit hypersphere~\citep{wang2020understanding}. This takes the form of 

\[\text{log}(\mathbf{E}_{(x,y) \sim \mathcal{X}}[e^{-2||f(x)-f(y)||^2_{2}}]),\] 

where $(x,y)$ are pairwise points drawn from the data distribution $\mathcal{X}$. This measure approaches an optimal value as the resultant distribution of the associated points approaches a uniform distribution across the corresponding hypersphere. The pairwise Gaussian potential decreases as the distance between two points increases. This means that points closer to each other contribute more to the sum, while points farther apart contribute less. By averaging this potential over all pairs of points, the metric captures the overall ``closeness" of points in the space. Distributing points more uniformly may correspond to better performance as the model learns to overcome the higher medical density problem.

\section{Case Study: Dimensionality Analyses}

\begin{figure}[h!]
    \centering
    \includegraphics[width=\linewidth]{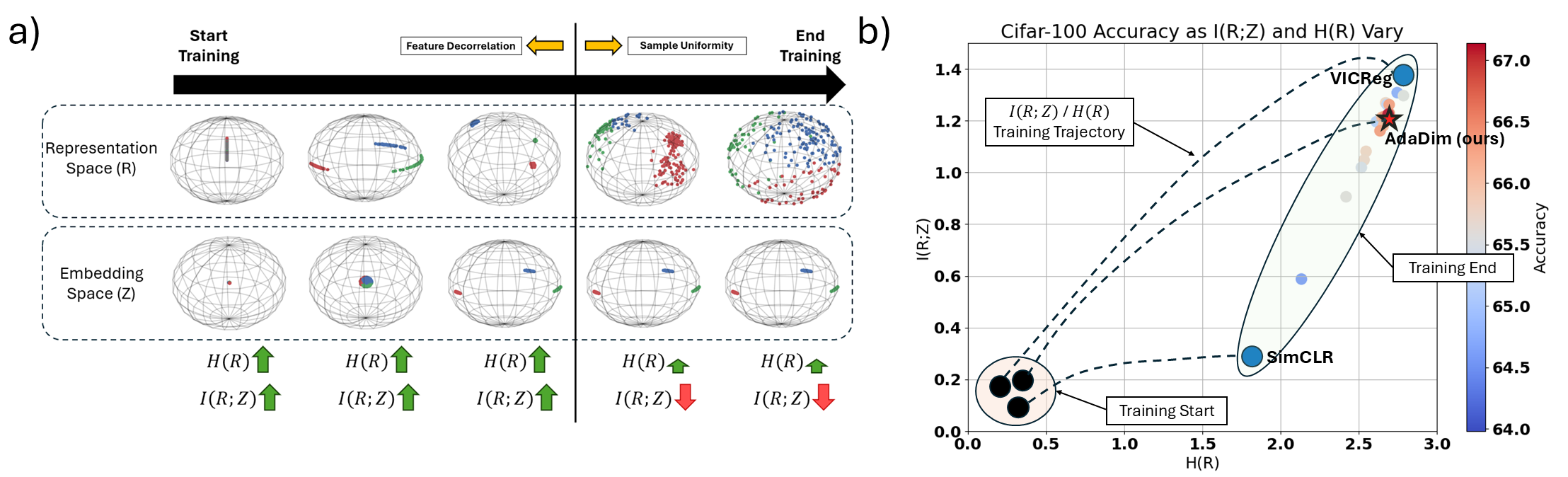}
    \caption{Figure from~\cite{kokilepersaud2025adadim}. a) Shows the change in the representation space ($R$) and embedding space ($Z$) of a 3D toy dataset with 200 samples and 3 classes during training. b) This plot shows how performance on 20 generated models changes as $H(R)$ and $I(R;Z)$ varies for 20 SSL models trained on Cifar-100 as well as the training trajectories for 3 models of interest.}
    \label{fig:intro}
\end{figure}   

In this section, we comprehensively analyze the dimensionality property. Specifically,~\cite{kokilepersaud2025adadim} make the following observation based on training dynamics in SSL. Note that, in literature, dimensionality is used as a \emph{post hoc} evaluatory mechanism. Higher the dimensionality, better is the representation space for downstream tasks. 

\begin{obs}[Dimensionality vs Mutual Information]\label{obs:DimVMutual}
   Higher dimensionality $H(R)$ comes at the expense of mutual information between $R$ and $Z$. Understanding training dynamics and adapting dimensionality leads to an optimal $H(R)$ and $I(R;Z)$ for the highest downstream performance.
\end{obs}

The toy example in Figure~\ref{fig:intro} demonstrates the motivation for observation~\ref{obs:DimVMutual}. The dynamics between $H(R)$ and $I(R;Z)$ across training epochs is shown in Figure~\ref{fig:intro}a). In row 1, given $200$ samples belonging to $3$ classes, $H(R)$ increases by projecting data onto a progressively higher dimensional 3D space at the start of training. At the end of training, the data in 3D is uniformly distributed across the sphere. Similarly, row 2 of Figure~\ref{fig:intro}a), shows the evolution of the $Z$ space over training. For the same $200$ samples as in row 1, the number of dimensions in $Z$ increases from a 1D to 2D space, and hence $I(R;Z)$ increases in tandem with $H(R)$ at the start of training. However, the increase in sample uniformity of $R$ at the end of training is not reflected in $Z$ causing $I(R;Z)$ to decrease. This directly contradicts the efficacy of using only dimensionality as a \emph{post hoc} measure of goodness of an SSL-generated representation space.

\cite{kokilepersaud2025adadim} investigate this discrepancy in training dynamics between a high dimensional space $R$ and its projection $Z$, by performing a simulation within a Gaussian setting. Assume Gaussian distributed data represented by $R \sim \mathcal{N}(\mu_{R},\Sigma_{R})$ where $R \in \mathcal{R}^{m}$. Additionally, assume that there is some projection of $R$ represented by $Z \sim \mathcal{N}(\mu_{Z},\Sigma_{Z})$ where $Z \in \mathcal{R}^{n}$ such that $n < m$. $R$ and $Z$ form a jointly multivariate normal distribution. Together, this distribution is defined by a block covariance matrix of the form $\Sigma = \begin{bmatrix}
    \Sigma_{Z} & \Sigma_{ZR} \\
    \Sigma_{RZ} & \Sigma_{R} \\
\end{bmatrix}$. In this setting, the closed form solution for $I(R;Z) = \frac{1}{2}(ln(|\Sigma_R|) + ln(|\Sigma_Z|) - ln(|\Sigma|)).$ Applying Shur's complement to the block covariance matrix results in the following equation when all covariance matrices are invertible:
\begin{align}
I(R;Z) = \frac{1}{2}(ln(|\Sigma_Z|) - ln(|Var(Z|R)|)) = \frac{1}{2}(ln(|\Sigma_R|) - ln(|Var(R|Z)|))
\label{eq:gauss_mutual}
\end{align}
In equation \ref{eq:gauss_mutual}, $Var(Z|R) = \Sigma_{Z} - \Sigma_{RZ}\Sigma_{R}^{-1}\Sigma_{ZR}$ and $Var(R|Z) = \Sigma_{R} - \Sigma_{ZR}\Sigma_{Z}^{-1}\Sigma_{RZ}$. From this construction of the problem, several trends emerge. $I(R;Z)$ increases when the variance of the space of interest increases while its corresponding conditional variance remains relatively lower. Smaller conditional variance implies that observing the conditioning term reduces the degree of variance in the term of interest. Generally, this occurs when the projection preserves the variance for both $R$ and $Z$. These variance changes can occur through, (i) a larger number of features, or (ii) through a more uniform spread of data samples. 
\begin{figure}[h!]
    \centering
    \includegraphics[width=\linewidth]{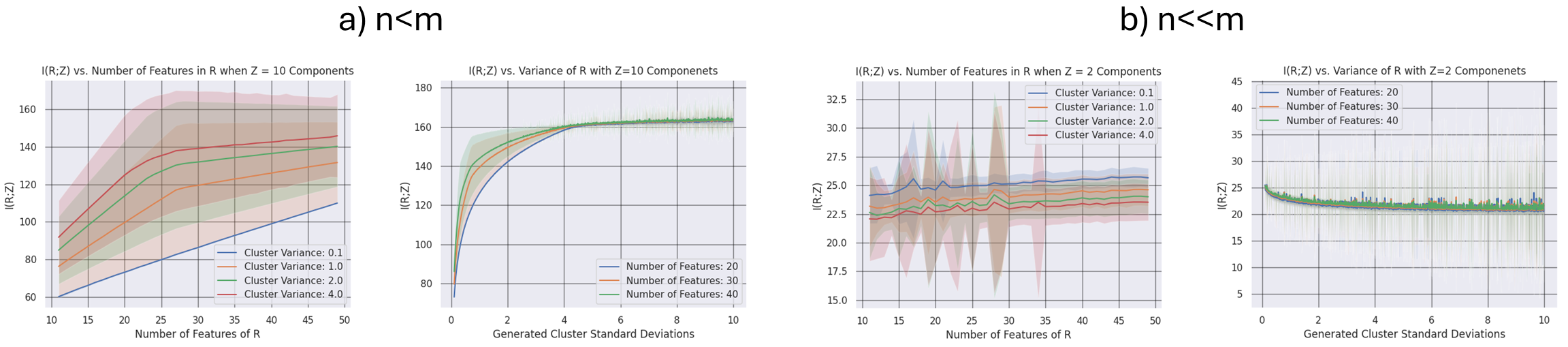}
    \caption{Figure from~\cite{kokilepersaud2025adadim}, analyzing relationship between Gaussian data $R$ impacts $I(R;Z)$. Perturbations to $R$ are done by adding additional features or by adding additional variance. a) These simulations occur after projecting $R$ via PCA with 10 components. b) The simulations are repeated with 2 components.}
    \label{fig:simulation}
\end{figure}

Figure~\ref{fig:simulation} demonstrates a simulation of the effect of both scenarios by generating a synthetic gaussian dataset with 1000 samples, a defined variance for each of 5 generated clusters, and a defined number of features $m$ to simulate $R$. This data is then projected to generate $Z$ with  10 PCA components in part a) and 2 PCA components in part b). These parts correspond to the SSL dynamics where $n<m$ at the start of training and $n << m$ closer to the end of training. For each part, two experiments are performed. The first experiment involves varying the number of features in $R$ while keeping the sample variance fixed. This corresponds to the feature decorrelation setting. The second experiment involves varying the sample variance while keeping the number of features fixed which corresponds to the sample uniformity setting. Note that within this Gaussian setting, PCA serves as a representative projection due to most of the information content of this data being represented by the variance parameter of an $m$-dimensional Gaussian. In Figure~\ref{fig:simulation}a), for different cluster variance values, increasing the number of features in $R$ corresponds to an increase in $I(R;Z)$. Also, increasing the sample variance initially increases $I(R;Z)$, but it gradually plateaus as the sample variance increases further. This suggests that the projection cannot capture the variance along certain dimensions after a specific point. In Figure~\ref{fig:simulation}b), increasing the number of features corresponds to an increase in $I(R;Z)$ while increasing the sample variance by any amount reduces $I(R;Z)$. Overall, Figure~\ref{fig:simulation} allows the following observation:

\begin{obs}
    $I(R;Z)$ increases with a greater number of decorrelated features regardless of the degree of the projection. In contrast, $I(R;Z)$ increases, plateaus, or decreases based on the degree of sample variance and projection from space $m$ to $n$.
\end{obs}

Using $G$ as the constant to denote $I(Y;Z)$,~\cite{kokilepersaud2025adadim} rewrite the information bottleneck principle as: 
\begin{align}
    I(Y;R) \leq G + \underbrace{\frac{1}{2}(ln(|\Sigma_R|)-ln(|\Sigma_Z|))}_{K(Both)} + \underbrace{\frac{1}{2}ln(|Var(Z|R)|)}_{V(I(R;Z))} + \underbrace{\frac{m}{2}(ln(2\pi)+1)}_{D(H(R))}.
    \label{eq:info_gaussian}
\end{align}
Equation~\ref{eq:info_gaussian} suggests that the bound on $I(Y;R)$ can be decomposed into three terms: a variance differential term $K$, a conditional variance term $V$, and a total dimension term $D$. Each term is labeled by its effect on $I(R;Z)$ or $H(R)$. Ideally, increasing each of these terms together would result in a higher overall bound on $I(Y;R).$ Hence, SSL training leads to the emergence of a dynamical system where increasing one of these terms can potentially limit the growth of others. For example, if $H(R)$ increases via feature decorrelation then $D$ will increase due to a greater number of features $m$, but $V$ will decrease due to corresponding feature decorrelation in the projection $Z$ causing $I(R;Z)$ to correspondingly increase. Additionally, $K$ will be limited in this setting due to both of its terms increasing together. However, if $H(R)$ increases due to sample uniformity, then $D$ is fixed in the number of dimensions which acts as a bound on how large $H(R)$ can grow. In contrast, $K$ and $V$ increase due to an increase in the variance of $R$ without the projection $Z$ having a corresponding increase in variance which lowers $I(R;Z)$. This oscillatory behavior between each of these terms suggests that the downstream performance represented by $I(Y;R)$ cannot be maximized by optimizing for each term individually and requires finding an optimal point.

\begin{figure}[h!]
    \centering
    \includegraphics[width=\linewidth]{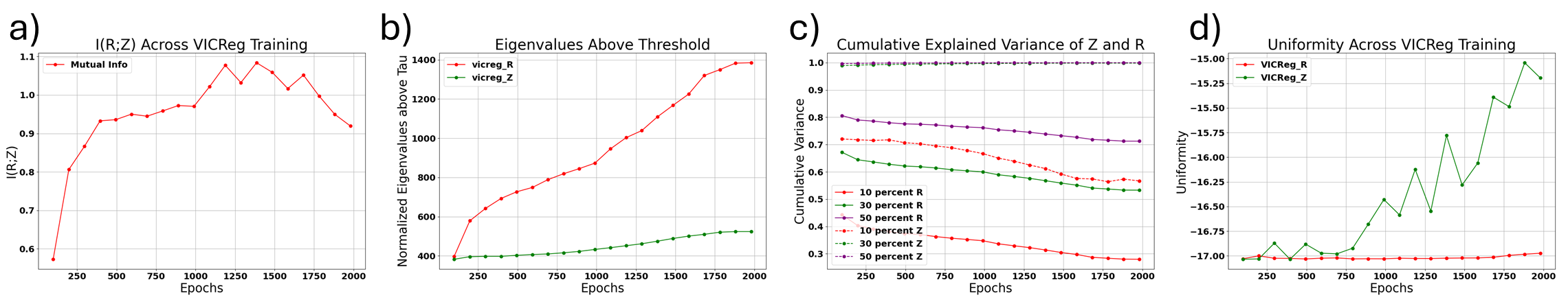}
    \caption{Figure from~\cite{kokilepersaud2025adadim}. This is an analysis of a VICReg SSL model trained for 2000 epochs. This analysis includes changes in a) $I(R;Z)$, b) the number of eigenvalues above a threshold of $\tau = .01$ for $R$ and $Z$, c) the cumulative explained variance ratio for a percentage $p$ of eigenvalues for both $R$ and $Z$, and d) the uniformity of $R$ and $Z$.}
    \label{fig:2000_eig_simulation}
\end{figure}

An empirical analysis within a real SSL setting is shown in Figure~\ref{fig:2000_eig_simulation}. This experiment involves training a ResNet-50 model \cite{he2016deep} with the VICReg SSL method for 2000 epochs on Cifar-100. The projector is designed such that $R$ and $Z$ both have 2048 features. In Figure~\ref{fig:2000_eig_simulation}a), $I(R;Z)$ increases rapidly at the start of training and gradually decreases closer to the end of training. $I(R;Z)$ is measured using a matrix mutual information approximator~\citep{tan2023information}. Figures~\ref{fig:2000_eig_simulation}b) and c) analyze the eigenvalue trends that cause this $I(R;Z)$ behavior. In Figure~\ref{fig:2000_eig_simulation}b), a threshold $\tau = .01$ is set on the normalized eigenvalues for both $R$ and $Z$. The number of eigenvalues above this threshold is counted across training epochs. For both $R$ and $Z$, the number of non-zero eigenvalues increases monotonically, which shows that feature decorrelation is preserved across both spaces. Note that the difference between the two curves increases across training which indicates that the number of dimensions that $R$ varies in grows at a faster rate. This shows that $Z$ is tasked with compressing a greater degree of the variance of $R$ over the course of training. It is also interesting to note that the curve gradually plateaus at the end of training which suggests that feature decorrelation is emphasized more at the start of training. In Figure~\ref{fig:2000_eig_simulation}c), the cumulative explained variance ratio~\citep{jolliffe2016principal} is measured between the sum of a specified top percentage of eigenvalues and the sum of all eigenvalues for both $R$ and $Z$. Given a set of eigenvalues $\lambda = [\lambda_1, \lambda_2, ..., \lambda_N]$ where the eigenvalues are ordered by decreasing magnitude, cumulative explained variance quantifies the variance of data represented by the top $p$ percentage of eigenvalues: $\frac{\sum_{i=1}^{p*N}\lambda_i}{\sum_{i=1}^{N}\lambda_i}$. The following observation can be made:

\begin{obs}\label{obs:explained_variance}
    The cumulative explained variance of $R$ for all percentage thresholds decreases during training which indicates that $H(R)$ is increasing due to a more uniform spread of eigenvalues and will gradually depend more on sample uniformity as training progresses.
\end{obs} 

However, in $Z$, this metric only decreases for the top 10\% of eigenvalues which means that most of the variance of $Z$ is contained within only a small number of top eigenvalues. This suggests that samples in $Z$ distribute uniformly along a restricted subset of dimensions which is in contrast to the behavior of space $R$ that tries to distribute uniformly on as many dimensions as possible. This discrepancy in sample uniformity can also be visualized in Figure~\ref{fig:2000_eig_simulation}d) with the uniformity metric~\citep{wang2020understanding}. This metric is designed such that a larger negative value corresponds to a more uniformly distributed representation. Therefore, $Z$ becomes more clustered compared to $R$ as training progresses with significant divergence in this metric between the two spaces. Together, the observations of Figure \ref{fig:2000_eig_simulation} show the trend of feature decorrelation preserved across both spaces while the behavior of sample uniformity diverges between the spaces later in training. In summary, an SSL objective that optimizes for feature decorrelation will promote higher $H(R)$, but also encourage a larger $I(R;Z)$ value. Similarly, an SSL objective that encourages sample uniformity will be limited on how large $H(R)$ can grow, but have the benefit of a smaller $I(R;Z).$ Instead, an SSL algorithm should arrive at an ideal balance between both terms.

\texttt{AdaDim} in~\cite{kokilepersaud2025adadim} takes advantage of the above training dynamics to adaptively weight a loss based on feature decorrelation at the start of training and sample uniformity at the end of training. Figure~\ref{fig:intro}b) showcases the trajectories of $H(R)$ (on x-axis) and $I(R;Z)$ (on y-axis) of three models trained on the CIFAR-100 dataset as a function of downstream performance (color of markers) from the start to end of training. In particular, the VICReg dimension contrastive approach that encourages feature decorrelation has higher $H(R)$ and $I(R;Z)$ values while the SimCLR sample contrastive approach that encourages sample uniformity has a lower $H(R)$ and $I(R;Z)$. However, even with differing $H(R)$ and $I(R;Z)$, both SimCLR and VICReg have similar performances. \texttt{AdaDim} results in the best performing model at an intermediate point between the highest $H(R)$ values and lowest $I(R;Z)$ values. Additionally, part b) of Figure~\ref{fig:intro} shows that as other trained SSL models (indicated by transparent color markers) approach this optimal $H(R)$ and $I(R;Z)$, the performance gradually improves. A large number of ablation studies showcasing the efficacy of \texttt{AdaDim} are presented in~\cite{kokilepersaud2025adadim}. \texttt{AdaDim} works by constructing an adaptive parameter $\alpha$ that weights $L_{NCE}$ and $L_{VICReg}$ during training and presents direct evidence in support of the importance of considering training dynamics. A robust representation space weighs $H(R)$ and $I(R;Z)$ optimally instead of optimizing for one metric.

\chapter{\emph{A priori} Robustness II: Transformers and Multi-modal Learning}
\label{chap:Transformer}
A key component of foundation models is their ability to integrate multimodal data. Convolutional neural networks (CNNs) traditionally found success in vision applications due to the stationary property of images. Images can be projected on a sparse set of carefully constructed basis vectors without loss of perceptual quality~\citep{temel2016unique}. This allows learning a limited set of convolutional kernels that embed the required features in a generalizable representation space. However, the same stationary principle does not hold for multimodal 1D data.~\cite{kaviani2025hierarchical} showcase the deficiencies in CNN architectures for sequential 1D data from biomechanical sensors, inertial measurement units (IMU), and electrocardiogram (ECG) sensors. 

Transformer architectures were proposed to analyze data without making any inherent assumptions regarding data characteristics, specifically for natural language processing (NLP) applications~\citep{vaswani2017attention}. Hence, transformers are not inductively biased to any one modality. Transformers are now adopted across computer vision research fields including image processing~\citep{dosovitskiy2020image}, video processing~\citep{arnab2021vivit}, image and video segmentation~\citep{kirillov2023segment}, and image and video generation~\citep{mdi5} among others. A fundamental contribution in transformer architectures is the concept of attention. In language applications, self-attention allows information from surrounding words (upto some context length) be embedded into the information from the current word. In images, self-attention operates by constructing patch-based relationships between different parts of the same image.~\cite{devlin2019bert} devise a Multi-head Self Attention (MHSA) mechanism whereby multiple self-attention blocks within transformers are initialized. Cross-attention allows the input representation to be transferred to an output representation. Both self- and cross-attention are key to robustness in transformers.

\begin{figure*}[htb!]
\centering
\includegraphics[scale=.23]{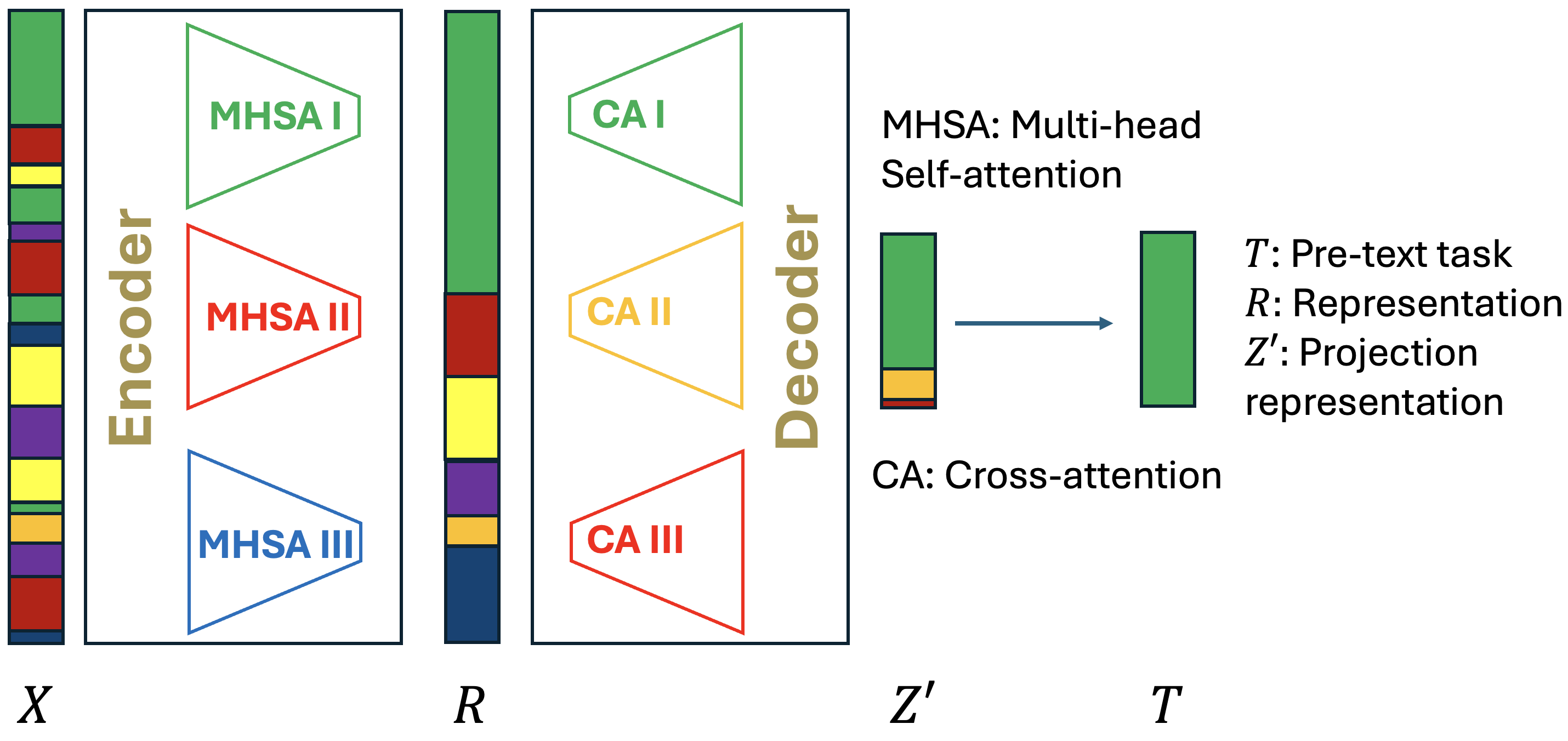}
\caption{Information flow in Transformers.}
\label{fig:transformers}
\end{figure*}

Depending on the capacity (number of parameters) of the network, transformers can imbue global and local information robustly. In CNNs, local information is encoded and combined along the layers to obtain global information. The task-specific statistics $Z$ are retained while the task-irrelevant information is discarded. A toy diagram of information flow in transformer architectures is shown in Figure~\ref{fig:transformers}. Combined with SSL, transformers do not rely on reducing the size of the embedding space. Recently,~\citep{zhou2022understanding} show that the MHSA blocks add robustness to visual applications wherein each MHSA block implicitly learns some semantic concepts in the image, without explicit training. Hence, while SSL provides training strategies for foundation models in Stages 1 and 2 of Figure~\ref{fig:Training_stages}, transformers provide a mechanistic implementation of the architecture that allows $R$ and $Z'$ to be learned. In this section, we concentrate on key aspects of transformers that aid robustness and multimodal learning. These include: (i) Tokenization, and positional encodings, (iii) attention mechanisms, and (iii) layer normalization. We first start by describing the data preprocessing.

\section{Data Preprocessing, Tokenization, and Position Embeddings}
\label{subsec:FoundationModels_Transforems}

\subsection{Data Preprocessing}

The Vision Transformer (ViT) processes an image as a sequence of patches, similar to treating a sentence as a sequence of words in NLP. Each patch is termed a token. Every token flattened and linearly embedded, creating a sequence of patch embeddings. The spatial structure of flattened and linearized patches is maintained through positional encoding. This procedure is described in detail as follows:

\begin{itemize}
\item \textbf{Step 1: Image Partitioning}

Given an input image \( x \in \mathbf{R}^{H \times W \times C} \), where \( H \) and \( W \) are the height and width of the image, and \( C \) is the number of color channels (e.g., 3 for RGB images). The image is divided into non-overlapping patches, each of size \( P \times P \), where \( P \) is the patch dimension.

\item \textbf{Step 2: Flattening Patches}

Each patch is flattened into a 1D vector. The total number of patches \( N \) can be calculated as:
\[
N = \frac{H \times W}{P^2}
\]
Each patch is then reshaped to a vector of dimension \( P^2 \times C \).

\item\textbf{Step 3: Linear Projection of Patches}

Each patch vector is linearly projected to a \( D \)-dimensional embedding space using a learnable linear projection. This operation can be represented as:
\[
z_p = x_p \cdot E
\]
where \( x_p \) is the flattened patch vector, and \( E \in \mathbf{R}^{(P^2 \cdot C) \times D} \) is the learnable embedding matrix. This step produces a sequence of embeddings for the patches, which serves as input to the transformer encoder.

\item\textbf{Step 4: Position Embedding}

To retain spatial information (i.e., where each patch is located in the image), positional embeddings are added to each patch embedding. These positional embeddings are learnable and allow the model to maintain the spatial structure of the input image, despite the flattening and embedding process.

\end{itemize}

Additionally, for classification applications, a learnable classification token $\texttt{[CLS]}$ is prepended to the sequence of patch embeddings. This token accumulates the information from the patches through the transformer layers and is ultimately used for classification tasks. The resulting sequence, with the classification token and embedded patches, is then passed to the transformer encoder from Figure~\ref{fig:transformers}. This approach allows the transformer to process an image as a series of patches, focusing on relationships between them rather than processing individual pixels. However, it has been shown that cross-domain applications for transfer learning are better served by providing a random \texttt{[CLS]} token~\citep{zou2024closer}. Note that while steps 1-4 are described for images, there is no inherent assumption made regarding the data itself and the preprocessing procedure is applicable across data modalities.

\subsection{Tokenization}

For models, \emph{tokens} are building blocks of data, used to process any inputs. In NLP, it has been noted that while tokens can range from characters~\citep{xue2022byt5} to full words, the tokens most conducive to large language model operations are sub-words~\citep{sennrich2015neural}. For instance in the word \texttt{[`Frequentist']}, the tokens can be the entire word, or characters \texttt{[`F', `r', `e', `q', `u', `e', `t', `i', `s', `t',]} or sub-words \texttt{[`Frequent', `ist']}. Sub-words are preferred since the second token can be combined with other words like \texttt{[`conservation']} to produce a new word \texttt{[`conservationist']}. Note that tokenization is an active research area, specifically in vision. While~\cite{dosovitskiy2020image} directly used patches from images, recent works~\citep{chen2024sam} have shown that region level tokenization improves 2D and 3D performance in visual foundation models.~\cite{schmidt2025segment} propose a foveated tokenization scheme that utilizes prompts and the segment anything model to efficiently select patches of varying sizes based on spatial information instead of uniform patches.

\section{Robustness in Self-attention}

\subsection{Multi-head self-attention (MHSA)}
The self-attention mechanism allows the model to dynamically focus on specific parts of the input sequence. Attention is computed using three matrices: the query $Q$, the key $K$, and the value $V$, each derived from the input sequence and with learnable and distinct weights. The model computes the relevance of each input token by calculating the dot product between the query and each key, resulting in an attention score. This score is scaled by \( \sqrt{d_k} \), where \( d_k \) is the dimensionality of the key vectors, to control the variance. The resulting attention scores are normalized using a softmax function, producing weights that highlight the most relevant tokens. These weights are then applied to the value vectors, producing the final attention output. Hence, scaled self-attention is gien by:

\begin{equation}\label{eq:self-attention}
    \text{Self-attention}(Q, K, V) = \text{softmax}\left( \frac{QK^{\top}}{\sqrt{d_k}} \right) V.
\end{equation}

This mechanism captures both local and global dependencies within the input tokens. Transformers also employ multi-head attention to enhance their ability to capture diverse relationships in the data. In multi-head attention, several sets of query, key, and value matrices are used, each capturing different aspects of the relationships within the sequence. The output from each attention head is concatenated and transformed by a weight matrix $W_O$, forming the final representation:

\begin{equation}\label{eq:MHSA-concat}
    \text{MultiHead}(Q, K, V) = \text{Concat}(\text{head}_1, \dots, \text{head}_h) W_O,
\end{equation}
where, each head is computed as:

\begin{equation}\label{eq:MHSA-head}
    \text{head}_i = \text{Attention}(QW_i^Q, KW_i^K, VW_i^V)
\end{equation}

This multi-headed approach allows the model to attend to different parts of the input sequence simultaneously, enriching its capacity to understand complex relationships. 

\subsection{Robustness}

Self-attention has shown to produce semantic segmentations of specific objects per head~\citep{zhou2022understanding}, even when the object labels are not provided. We reproduce the findings of~\cite{zhou2022understanding} below.

Consider a soft-clustering problem where the goal is to cluster the data point $X$ with index $i$ into clusters with indices $c$. The data is assumed to span a gaussian distribution given by:

\begin{equation}
    p(\textbf{x}|i) \propto \text{exp}\bigg[-\frac{1}{2\epsilon^2}(\lvert\lvert x - x_i\rvert\rvert^2)\bigg]
\end{equation}

Consider a cluster $\mathcal{M}$ with $\mathcal{M}_x$ being the data points assigned to that cluster. From~\cite{tishby2000information}, the soft clustering update at the $t^{th}$ step is given by,

\begin{align}
    q^t(\mathcal{M}|i) &= \frac{\text{log} q^{t-1}(c)}{K(x, \beta)}\text{exp}\bigg[-\beta \text{KL} [p(x|i)||q^{t-1}(x|\mathcal{M})\bigg] \label{eq:cluster_update} \\
    q^t(\mathcal{M}) &= \frac{n_c^t}{N} \\
    q^t(x|\mathcal{M}) &= \frac{1}{n_c^t} \sum_{i \in \mathcal{M}_x} p(x|i).
\end{align}

Here $K(x, \beta)$ is the normalizing factor, $p(i)$ is assigned as $1/N$, a uniform prior to the $N$ data points.

Consider a gaussian distribution for $q(x|\mathcal{M})$ such that $q(x|\mathcal{M}) = g(x|\mathcal{M}) = \mathcal{N}(x|\mu_\mathcal{M}, \Sigma_\mathcal{M})$. Then, the KL divergence of the terms that are depend on the cluster is given by,

\begin{equation}
    \text{KL}([p(x|i) || g(x|\mathcal{M})]) \propto (\mu_\mathcal{M} - x_i)^T \Sigma^{-1} (\mu_\mathcal{M} - x_i)) + \text{log det}\Sigma_\mathcal{M}.
\end{equation}

Replacing the above into Eq.~\ref{eq:cluster_update}, and omitting terms that are independent of the cluster assignment, gives the soft assignment of the $i$th data point to cluster $M$ as 

\begin{equation} q^{(t)}(M\mid i) = \frac{ \dfrac{\log q^{(t-1)}(M)}{\det \boldsymbol{\Sigma}_{M}} \exp\left[ -\beta \left( \boldsymbol{\mu}_{M}-\mathbf{x}_{i} \right)^{\top} \boldsymbol{\Sigma}_{M}^{-1} \left( \boldsymbol{\mu}_{M}-\mathbf{x}_{i} \right) \right] }{ \displaystyle \sum_{M'} \dfrac{\log q^{(t-1)}(M')}{\det \boldsymbol{\Sigma}_{M'}} \exp\left[ -\beta \left( \boldsymbol{\mu}_{M'}-\mathbf{x}_{i} \right)^{\top} \boldsymbol{\Sigma}_{M'}^{-1} \left( \boldsymbol{\mu}_{M'}-\mathbf{x}_{i} \right) \right] }. \label{eq:soft_cluster_assignment} \end{equation}

The exponential term assigns a larger probability to clusters whose centers are closer to $\mathbf{x}_{i}$ under the Mahalanobis distance. The determinant term accounts for the volume of the cluster covariance, while $q^{(t-1)}(M)$ represents the cluster prior. Therefore, the update performs a soft assignment rather than assigning each data point to a single cluster.

The cluster representation is subsequently updated by minimizing the divergence between the empirical cluster distribution $q^{(t)}(\mathbf{x}\mid M)$ and its Gaussian approximation $g(\mathbf{x}\mid M)$. For a sufficiently small $\epsilon$, this minimization produces a weighted average of the input features: 

\begin{equation}\label{eq:cluster_center_update} 
\boldsymbol{\mu}_{M}^{(t)} = \frac{1}{N} \sum_{i=1}^{N} q^{(t)}(M\mid i)\mathbf{x}_{i}. 
\end{equation} 

Thus, each updated cluster representation aggregates information from all input points, with the contribution of each point determined by its soft cluster assignment. To relate this update to self-attention, assume that all clusters share a covariance matrix, $\boldsymbol{\Sigma}_{M}=\boldsymbol{\Sigma}$, and that their centers are normalized with respect to the inverse covariance, given by 

\begin{equation} \label{eq:cluster_center_normalization} 
\left(\boldsymbol{\mu}_{M}^{(t-1)}\right)^{\top} \boldsymbol{\Sigma}^{-1} \boldsymbol{\mu}_{M}^{(t-1)} =1.
\end{equation} 

Expanding the quadratic term in Eq.~\eqref{eq:soft_cluster_assignment} gives 

\begin{align} \label{eq:mahalanobis_expansion} 
& -\left( \boldsymbol{\mu}_{M}-\mathbf{x}_{i} \right)^{\top} \boldsymbol{\Sigma}^{-1} \left( \boldsymbol{\mu}_{M}-\mathbf{x}_{i} \right) \nonumber\\ &= -\boldsymbol{\mu}_{M}^{\top} \boldsymbol{\Sigma}^{-1} \boldsymbol{\mu}_{M} + 2\boldsymbol{\mu}_{M}^{\top} \boldsymbol{\Sigma}^{-1}\mathbf{x}_{i} - \mathbf{x}_{i}^{\top} \boldsymbol{\Sigma}^{-1}\mathbf{x}_{i}. 
\end{align} 

The first term is constant under Eq.~\eqref{eq:cluster_center_normalization}, and the third term does not depend on the cluster index $M$. Both terms are therefore absorbed by the normalization. The assignment probability consequently depends on the similarity $\boldsymbol{\mu}_{M}^{\top}\boldsymbol{\Sigma}^{-1}\mathbf{x}_{i}$: 

\begin{equation}\label{eq:attention_cluster_assignment} 
q^{(t)}(M\mid i) \propto \frac{\log q^{(t-1)}(M)}{\det\boldsymbol{\Sigma}} \exp\left[ \frac{ \left(\boldsymbol{\mu}_{M}^{(t-1)}\right)^{\top} \boldsymbol{\Sigma}^{-1}\mathbf{x}_{i} }{d} \right], 
\end{equation} 

where $d$ is a scaling factor that absorbs the constants associated with $\beta$ and the covariance assumptions. Substitution into Eq.~\eqref{eq:cluster_center_update} yields 
\begin{equation} \label{eq:ib_attention_update} 
\boldsymbol{\mu}_{M}^{(t)} = \frac{1}{N} \sum_{i=1}^{N} \frac{ \dfrac{\log q^{(t-1)}(M)} {\det\boldsymbol{\Sigma}} \exp\left[ \dfrac{ \left(\boldsymbol{\mu}_{M}^{(t-1)}\right)^{\top} \boldsymbol{\Sigma}^{-1}\mathbf{x}_{i} }{d} \right] }{ \displaystyle \sum_{M'} \exp\left[ \dfrac{ \left(\boldsymbol{\mu}_{M'}^{(t-1)}\right)^{\top} \boldsymbol{\Sigma}^{-1}\mathbf{x}_{i} }{d} \right] } \mathbf{x}_{i}.
\end{equation} 

Define the matrices 
\begin{equation} \begin{split} \mathbf{Q} &= \boldsymbol{\Sigma}^{-1} \left[ \mathbf{x}_{1},\ldots,\mathbf{x}_{N} \right],\\ \mathbf{K} &= \left[ \boldsymbol{\mu}_{1}^{(t-1)},\ldots, \boldsymbol{\mu}_{C}^{(t-1)} \right],\\ \mathbf{V} &= \left[ \mathbf{x}_{1},\ldots,\mathbf{x}_{N} \right]\mathbf{W}_{V}, 
\end{split} \label{eq:ib_qkv} 
\end{equation} 

where $\mathbf{Q}$ contains covariance-normalized input features, $\mathbf{K}$ contains the temporary cluster centers, and $\mathbf{V}$ contains the features that are aggregated. The iterative clustering update can then be written in matrix form as 

\begin{equation} \mathbf{Z} = \operatorname{softmax} \left( \frac{\mathbf{Q}^{\top}\mathbf{K}}{d} \right) \mathbf{V}^{\top}. \label{eq:ib_self_attention} \end{equation} 

Equation~\eqref{eq:ib_self_attention} has the same functional form as the self-attention operation in Eq.~\ref{eq:self-attention}. The query-key product computes the compatibility between each input token and the temporary cluster representations, the softmax produces the corresponding soft assignments, and the value operation updates each representation by aggregating the assigned input features. This leads to the following important observation:

\begin{obs}
    Self-attention is interpreted as one iteration of an information-bottleneck-based soft-clustering procedure.
\end{obs}

This observation provides a connection between self-attention, visual grouping, and robustness. Image patches associated with the same semantic component are mapped to similar token representations and are progressively aggregated across transformer blocks. At the same time, perturbations that are not consistently associated with a semantic group receive smaller attention weights and are suppressed during aggregation. Stacking self-attention blocks in Figure~\ref{fig:transformers} can consequently be viewed as repeatedly refining the visual groups while filtering task-irrelevant variations.

Multi-head self-attention generalizes this observation by treating each head as a separate soft-clustering process, or equivalently as a mixture of information bottlenecks. Different heads may attend to distinct objects, object parts, textures, or contextual components. Increasing the number of heads can improve the diversity of these groupings and enhance corruption robustness. However, for a fixed embedding dimension, increasing the number of heads reduces the number of channels available to each head and may reduce clean accuracy. Hence, robustness depends on balancing the number of clustering processes against the representational capacity assigned to each process.

\section{Other Attention Mechanisms}

\subsection{Relative Positional Attention} 
The original transformer architecture in~\cite{vaswani2017attention} consists of absolute positional encoding.~\cite{shaw2018self} show that relative position encoding is more suitable for long range dependencies within sequences. Instead of combining the embeddings with absolute positional encoding, relative positional encoding adds weights to keys and values during calculation of attention.~\cite{wu2021rethinking} extend the concept of relative position encoding for vision transformers.

The advantages of relative positional encoding is two fold:

\begin{itemize}
    \item Absolute position encoding assigns exact values to each patches based on its absolute location within an image. Hence, the size of the image is preprocessed to be fixed. This is not mandated for relative positional encoding that accepts data of arbitrary sizes.
    \item Empirical work has shown that relative positioning forces shallow layers to attend more to local patches, thereby improving robustness.
\end{itemize}

\subsection{Cross attention}
A key strength of transformers is the utilization of multiple modalities as inputs. For instance, the segment anything model~\citep{kirillov2023segment} takes in inputs from image encoder and prompt encoder. Cross-attention differs from self-attention in the choice of inputs. Quantitatively, cross-attention is calculated as,
\begin{equation}
    \text{Cross-attention}(K,Q,V) = softmax\bigg(\frac{QK^T}{\sqrt{d_K}}\bigg)V,
\end{equation}
where the key $K$ and value $V$ are derived from the image input encoder while the query $Q$ is derived from the prompt encoder. In self-attention, all of $K, Q,$ and $V$ are derived from the same encoder. Note that different applications take in different $K,Q,$ and $V$ inputs. Generalizable multi-head cross-attention (MHCA) blocks is constructed in~\cite{zhong2023anticipative} for feature fusion across multiple modalities.~\cite{kim2025multi} use MHCA blocks for the application of action anticipation using video and text data across multiple hierarchies of labels. In MHCA blocks for video-text inputs, visual cues from video encoder are queries $Q$ while text inputs are keys $K$ and values $V$. In natural language processing applications like machine translation, cross-attention takes in inputs from encoder and decoder blocks where both inputs are tokens from different applications. 

Cross-attention can be considered to be a generalization of self-attention, in the presence of multi-modal data. A key challenge in multi-sensor data collection is some sensor data being lost or corrupted. For instance, as much as $50\%$ of data from a single sensor maybe lost in a 20-modal collection setup~\citep{kaviani2025hierarchical}. In such instances, robust data understanding implies overcoming lost or corrupted data by utilizing multi-modal data setups. Transformer architectures equipped with cross-attention enable robust data understanding during such setups.

\section{Layer Normalization and Robustness}

Layer normalization is essential in transformer architectures, addressing the limitations of batch normalization for sequence data. Unlike batch normalization, which calculates mean and variance across the batch, layer normalization operates independently on each token, making it better suited for varying sequence lengths.

Batch normalization requires a fixed batch size and relies on running mean and variance statistics, which can lead to inconsistencies during inference, especially in sequence tasks. In contrast, layer normalization applies normalization within each token, making it invariant to batch size and sequence length. Layer normalization is given by:
\[
y = \frac{x - \mathbf{E}[x]}{\sqrt{\text{Var}[x] + \epsilon}} \cdot \gamma + \beta
\]
where \( \mathbf{E}[x] \) and \( \text{Var}[x] \) denote the mean and variance of the input \( x \), computed across the features of each token. The parameters \( \gamma \) and \( \beta \) are learnable, allowing the model to scale and shift the normalized values. This operation standardizes the input for each token, enabling the model to maintain consistency across different sequence lengths and ensuring stable representations without being affected by varying batch sizes. Layer normalization offers several advantages over batch normalization, including the ability to operate effectively with any batch size. It also does not require storage of mean and variance statistics during training, reducing memory requirements and avoiding potential discrepancies between training and inference phases. Layer normalization processes data independently within each token.

\section{Robustness in Multi-modal Learning}
\label{sec:Transformers_Multimodal}

\subsection{Multi-modal Processing}
\label{sec:Transformers_Challenges}

Tasks such as human action anticipation~\citep{kim2025multi}, activity understanding~\citep{kaviani2025hierarchical}, and action recognition~\citep{yarici2025subject} are conducive to multi-modal learning where data is available from multiple sensors. Complementary information regarding personalized health, movements, spatial and temporal cues, add to visual information in human activity understanding~\citep{kaviani2025hierarchical}. All these sensor measurements require domain-specific processing. In other applications, including healthcare~\citep{prabhushankar2022olives} and geophysics~\citep{prabhushankar2024cracks}, multi-modal inputs are essential for decision making. Foundation models differ from LLMs in their ability to process, fuse, and decide based on multi-modal data. Transformer architectures are unbiased to data properties, allowing them to accept multi-modal data. Once processed, the challenge in multi-modal learning is fusing heterogeneous data streams~\citep{akkus2023multimodal}.

\begin{figure*}[htb!]
\centering
\includegraphics[scale=.4]{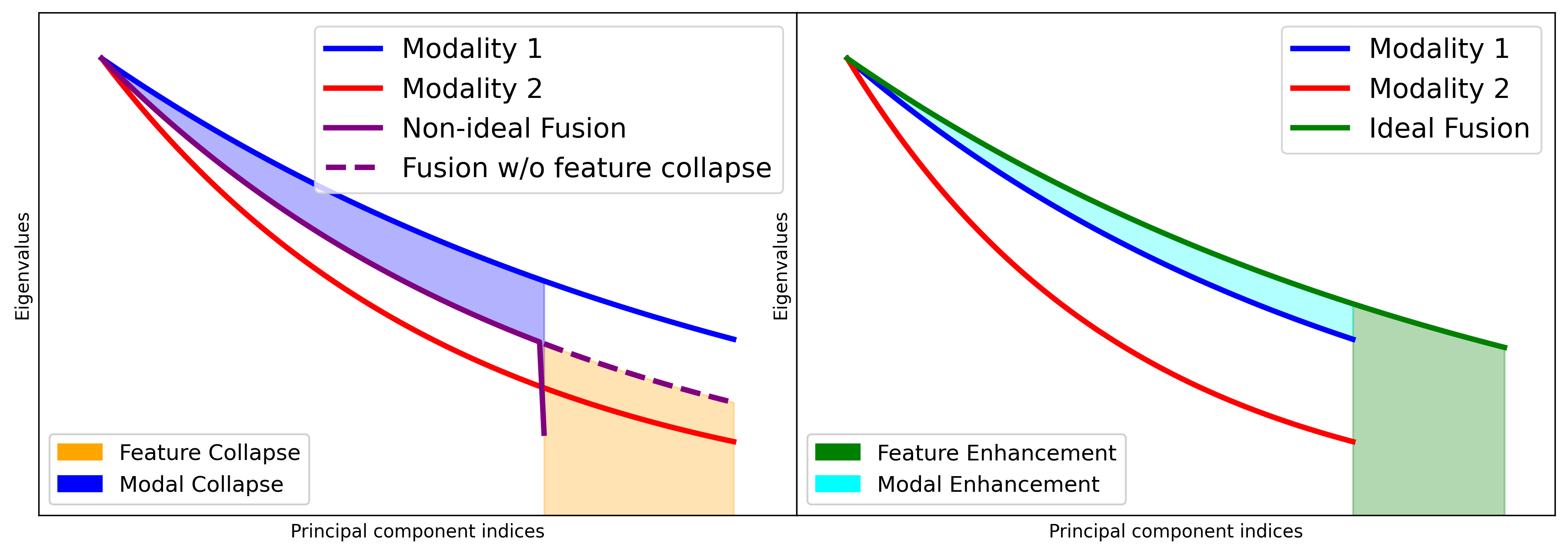}
\caption{a) Feature collapse and Modal collapse for non-ideal fusion. b) Ideal fusion enhances number of features and eigenvalues associated with each feature.}
\label{fig:multimodal_collapse}
\end{figure*}

There are two means to categorize multi-modal fusion. Traditional categorization involves classifying fusion strategies based on the location within the processing pipeline where the fusion occurs. Fusion maybe early (pre-processing), late (post-processing), or intermediate in the middle layers during processing. This categorization was adopted when feature extraction and processing were done separately. In large deep learning models, there is no specific delineation between feature extraction and processing. Hence, the current categorization of multi-modal fusion is based on the methods used for intermediate fusion. Aggregation-based fusion strategies combine multi-modal features through concatenation, summation, or attention pooling~\citep{valada2020self}. Alignment-based fusion strategies temporally or semantically align modality representations~\citep{wang2016learning, kim2025multi}. Finally, hybrid approaches integrate both aggregation and alignment techniques~\citep{baltruvsaitis2018multimodal}. Despite their architectural advances, these fusion strategies often suffer from feature redundancy where redundant or weakly informative features from one modality can overwhelm the shared representation space, resulting in suboptimal fusion~\citep{liu2025tacfn}. Specifically, multi-modal fusion methods must overcome two limitations, namely feature collapse and modal collapse~\citep{liu2025tacfn}. 

\subsection{Challenges in Multi-modal Fusion}
\label{subsec:challenges_Multimodal_Fusion}
Let the representations produced by two modality-specific encoders be 

\begin{equation} \mathbf{Z}^{\alpha} = f_{\alpha}\left(\mathbf{X}^{\alpha}\right) \in \mathbb{R}^{N \times d_{\alpha}} \quad \text{and} \quad \mathbf{Z}^{\beta} = f_{\beta}\left(\mathbf{X}^{\beta}\right) \in \mathbb{R}^{N \times d_{\beta}}, 
\end{equation} 

where $\mathbf{X}^{\alpha}$ and $\mathbf{X}^{\beta}$ denote two modalities and $N$ is the number of samples or tokens. A multimodal fusion operator $\mathcal{F}(\cdot)$ produces the fused representation 

\begin{equation} \mathbf{Z}^{f} = \mathcal{F}\left( \mathbf{Z}^{\alpha}, \mathbf{Z}^{\beta} \right). \end{equation} 

Ideally, $\mathbf{Z}^{f}$ should retain the task-relevant information shared by the modalities while also preserving complementary modality-specific information. This requires the fused representation to span meaningful feature directions contributed by both modalities. 

\paragraph{Feature collapse} Feature collapse~\citep{laurent2023feature} occurs when a high-dimensional representation occupies only a limited number of effective directions. Although $\mathbf{Z}^{f}$ may have a nominal dimension of $d_f$, its samples may be concentrated in a substantially lower-dimensional subspace. In the singular value decomposition $\mathbf{Z}^{f} = \mathbf{U} \boldsymbol{\Sigma} \mathbf{V}^{\top}$, feature collapse is indicated by a spectrum in which a small number of singular values dominate and the remaining singular values are close to zero. The representation then has low effective rank, implying that many feature channels contain redundant or weakly informative variations. Figure~\ref{fig:multimodal_collapse}(a) illustrates this failure as a concentration of the fused samples along only a few feature directions. The fusion operation may combine the inputs, but it does not necessarily increase their representational diversity. For example, if the features from $\mathbf{Z}^{\beta}$ are strongly aligned with directions that are already dominant in $\mathbf{Z}^{\alpha}$, their addition primarily reinforces existing components. The nominal number of features may increase, while the number of independent and informative directions does not. Feature collapse reduces robustness because the fused model bases its decision on a narrow set of representation directions. Furthermore, task-relevant but lower-variance features may be suppressed during fusion, making the model less sensitive to subtle semantic differences. In action understanding, for example, several activities may share similar appearance and differ primarily through motion, depth, or inertial information. A collapsed representation can discard these fine-grained differences. 

\paragraph{Modal collapse} Modal collapse~\citep{chaudhuri2025closer, javaloy2022mitigating} occurs when the fused representation becomes dominated by one modality and makes insufficient use of the remaining modalities. Suppose that modality $\alpha$ is easier to optimize, has a higher signal-to-noise ratio, or is more strongly correlated with the training labels than modality $\beta$. The fusion network may learn a shortcut in which predictions are based primarily on $\mathbf{Z}^{\alpha}$, even when $\mathbf{Z}^{\beta}$ contains complementary information. In the limiting case, 

\begin{equation} \mathcal{F}\left( \mathbf{Z}^{\alpha}, \mathbf{Z}^{\beta} \right) \approx \mathcal{F}\left( \mathbf{Z}^{\alpha}, \mathbf{0} \right), 
\end{equation} 

which indicates that removing modality $\beta$ produces little change in the fused representation or final prediction. Figure~\ref{fig:multimodal_collapse}(a) represents modal collapse by showing that the directions associated with one modality dominate the shared feature space, while features unique to the other modality are attenuated or excluded. Unlike feature collapse, which concerns the number and diversity of retained feature directions, modal collapse concerns the source of those directions. A representation may have a relatively high rank but still exhibit modal collapse if most of its informative directions originate from only one modality. Several factors can produce modal collapse. First, differences in feature magnitude can cause aggregation-based fusion methods, such as summation or concatenation followed by projection, to favor the higher-magnitude modality. Second, one modality may converge faster during training and reduce the gradient signal available to the other encoders. Third, the training data may contain modality-specific shortcuts. For instance, an RGB stream may provide sufficient appearance information for most training samples, causing a model to ignore depth or inertial measurements even when those modalities would be valuable under occlusion, poor illumination, or viewpoint changes. Finally, missing or noisy observations from one sensor can encourage the model to depend consistently on the more available modality. Modal collapse creates an illusion of multimodal robustness. The model may achieve high performance when the dominant modality is reliable, but its behavior can deteriorate sharply when that modality is missing or corrupted. Multi-modal learning improves robustness only when the model learns to retain and use information from all modalities.

\paragraph{Relationship between feature and modal collapse} Feature collapse and modal collapse can occur separately or simultaneously. Feature collapse may occur even when both modalities contribute to the fused representation, if their contributions are highly redundant and occupy the same subspace. Conversely, modal collapse may occur without severe feature collapse when the dominant modality itself spans many feature directions. The most harmful case occurs when one modality dominates the fusion and that modality is represented through only a small number of directions. The resulting representation is simultaneously imbalanced across modalities and fragile within its feature space.

\paragraph{Ideal multimodal fusion} Figure~\ref{fig:multimodal_collapse}(b) illustrates ideal fusion. In ideal fusion, the fused representation preserves task-relevant directions from each modality and incorporates complementary directions supplied by the other modality. Consequently, the singular value spectrum becomes less concentrated, the effective rank increases, and neither modality is systematically suppressed. Note that the expansion of the spectrum in Fig.~\ref{fig:multimodal_collapse}(b) does not require every feature direction to have equal variance. Some directions may be more informative than others. Rather, the objective is to prevent the fused representation from being supported by only a small number of dominant features or by only one modality~\citep{kim2026information}. A richer spectrum indicates that the fusion mechanism has access to a larger set of features when the input conditions change. Ideal fusion also implies a mutual representational benefit. Information from modality $\beta$ should enrich the representation associated with modality $\alpha$, while information from modality $\alpha$ should similarly enrich modality $\beta$. If only one representation gains feature diversity after fusion, the combination remains asymmetric and may still be susceptible to modal dominance. The usefulness of a modality pair therefore depends not only on the individual quality of each modality but also on the complementarity of their representation subspaces. This interpretation motivates the use of spectral measures to evaluate multimodal fusion. A higher effective rank after fusion suggests that additional feature directions have been retained, whereas a low effective rank indicates concentration and possible feature collapse. However, effective rank should be evaluated separately for each modality and for the fused representation. A high effective rank of the final representation does not, by itself, demonstrate that all modalities contribute meaningfully. Accordingly, a robust fusion mechanism should satisfy three properties: 

\begin{itemize} 

\item \textbf{Feature diversity:} the fused representation should preserve multiple informative directions rather than concentrating information in a low-dimensional subspace. 

\item \textbf{Modal balance:} predictions should not depend exclusively on a single modality when complementary evidence is available. 

\item \textbf{Data missingness:} the model should retain useful performance when one modality is missing or corrupted. 

\end{itemize} 

These properties connect multimodal fusion directly to robustness. The information-bottleneck formulation in the following subsection provides a theoretical means to study whether modality-specific representations preserve shared semantic information without introducing unnecessary redundancy.

\subsection{Multi-modal Robust Information Bottleneck Principle}

Recent work in~\cite{almudevar2025aligning} describe multi-modal alignment using information bottleneck principle. Their work is adapted from the perspective of robustness. Consider two paired modalities $\mathbf{X}^{\alpha}$ and $\mathbf{X}^{\beta}$ that describe the same underlying event or semantic concept $Y$.~\cite{almudevar2025aligning} define the semantic concept $Y$ from Section~\ref{chap:SSL} as an essence variable that is present in both $X_{\alpha}$ and $X_{\beta}$. The modality-specific encoders produce 

\begin{equation} \mathbf{Z}^{\alpha} = f_{\alpha}\left(\mathbf{X}^{\alpha}\right), \qquad \mathbf{Z}^{\beta} = f_{\beta}\left(\mathbf{X}^{\beta}\right), \label{eq:modality_specific_representations} \end{equation} 
and the fusion operator produces 
\begin{equation} \mathbf{Z}^{f} = \mathcal{F}\left( \mathbf{Z}^{\alpha}, \mathbf{Z}^{\beta} \right). \label{eq:fused_multimodal_representation} 
\end{equation} 

The shared variable $Y$ represents the task-relevant semantics present in both modalities. For example, RGB and depth observations may encode the same human action while providing different appearance and geometric cues.

A sufficient representation of modality $\alpha$ should preserve the information that $\mathbf{X}^{\alpha}$ contains about $Y$: 
\begin{equation} I\left(\mathbf{Z}^{\alpha};Y\right) \approx I\left(\mathbf{X}^{\alpha};Y\right). \label{eq:multimodal_sufficiency_alpha} 
\end{equation} 

An analogous condition applies to modality $\beta$. However, retaining all information in an input is neither necessary nor desirable. Sensor noise, background characteristics, and modality-specific artifacts may be unrelated to the task. The information bottleneck therefore seeks a representation that preserves information about $Y$ while compressing irrelevant information from the input: 

\begin{equation} \mathcal{L}_{\mathrm{IB}}^{\alpha} = I\left(\mathbf{Z}^{\alpha}; \mathbf{X}^{\alpha}\right) - \lambda_{\alpha} I\left(\mathbf{Z}^{\alpha};Y\right), \label{eq:unimodal_ib_alpha} 
\end{equation} 

where $\lambda_{\alpha}>0$ controls the trade-off between compression and semantic sufficiency. Similarly, 

\begin{equation} \mathcal{L}_{\mathrm{IB}}^{\beta} = I\left(\mathbf{Z}^{\beta}; \mathbf{X}^{\beta}\right) - \lambda_{\beta} I\left(\mathbf{Z}^{\beta};Y\right). \label{eq:unimodal_ib_beta} 
\end{equation}

In multimodal learning, $Y$ may be unavailable or only sparsely annotated in one modality while available in the other modality. Because $\mathbf{X}^{\alpha}$ and $\mathbf{X}^{\beta}$ describe the same underlying event, their representations should agree on the semantic information shared across the modalities. This motivates maximizing 
\begin{equation} I\left(\mathbf{Z}^{\alpha}; \mathbf{Z}^{\beta}\right), \label{eq:cross_modal_information} 
\end{equation} 
or, equivalently, minimizing a divergence between their conditional representation distributions.

Let the stochastic encoders be described by $p_{\theta_{\alpha}} (\mathbf{z}\mid\mathbf{x}^{\alpha})$ and $p_{\theta_{\beta}} (\mathbf{z}\mid\mathbf{x}^{\beta})$. A cross-modal alignment loss can be written as 

\begin{equation} 
\begin{split} \mathcal{L}_{\mathrm{align}} = \mathbb{E}_{p(\mathbf{x}^{\alpha}, \mathbf{x}^{\beta})} \Big[ D_{\mathrm{KL}}\big( p_{\theta_{\alpha}} (\mathbf{z}\mid\mathbf{x}^{\alpha}) \Vert p_{\theta_{\beta}} (\mathbf{z}\mid\mathbf{x}^{\beta}) \big) \Big]. 
\end{split} \label{eq:cross_modal_kl} 
\end{equation} 

Minimizing Eq.~\eqref{eq:cross_modal_kl} encourages paired samples to produce compatible latent representations. Consequently, information available in one modality can be used to constrain the representation learned from the other modality.

To illustrate the relationship between distributional alignment and feature alignment, assume that the modality encoders produce Gaussian conditional distributions with a shared isotropic covariance: 

\begin{equation} 
\begin{split} 
p_{\theta_{\alpha}} (\mathbf{z}\mid\mathbf{x}^{\alpha}) &= \mathcal{N}\left( \mathbf{z}; \boldsymbol{\mu}_{\alpha}, \sigma^{2}\mathbf{I} \right),\\ p_{\theta_{\beta}} (\mathbf{z}\mid\mathbf{x}^{\beta}) &= \mathcal{N}\left( \mathbf{z}; \boldsymbol{\mu}_{\beta}, \sigma^{2}\mathbf{I} \right), 
\end{split} \label{eq:multimodal_gaussian_encoders} 
\end{equation} 
where $\boldsymbol{\mu}_{\alpha} =\boldsymbol{\mu}_{\theta_{\alpha}} (\mathbf{x}^{\alpha})$ and $\boldsymbol{\mu}_{\beta} =\boldsymbol{\mu}_{\theta_{\beta}} (\mathbf{x}^{\beta})$. Under the equal-covariance assumption, their KL divergence becomes 
\begin{equation} 
D_{\mathrm{KL}}\left( p_{\theta_{\alpha}} \Vert p_{\theta_{\beta}} \right) = \frac{1}{2\sigma^{2}} \left\| \boldsymbol{\mu}_{\alpha} - \boldsymbol{\mu}_{\beta} \right\|_{2}^{2}. \label{eq:gaussian_cross_modal_kl} 
\end{equation} 

Taking the expectation over paired observations gives 
\begin{equation} 
\begin{split} \mathcal{L}_{\mathrm{align}} = \frac{1}{2\sigma^{2}} \mathbb{E}_{p(\mathbf{x}^{\alpha}, \mathbf{x}^{\beta})} \left[ \left\| \boldsymbol{\mu}_{\theta_{\alpha}} (\mathbf{x}^{\alpha}) - \boldsymbol{\mu}_{\theta_{\beta}} (\mathbf{x}^{\beta}) \right\|_{2}^{2} \right]. 
\end{split} \label{eq:expected_cross_modal_alignment} 
\end{equation} 

Thus, under these assumptions, minimizing the expected cross-modal KL divergence is equivalent, up to the constant $1/(2\sigma^{2})$, to minimizing the squared Euclidean distance between the mean embeddings of paired modalities.

Although Eq.~\ref{eq:expected_cross_modal_alignment} promotes semantic agreement, alignment alone does not guarantee robust multimodal fusion. If its weight is too large, the modality representations may be forced to become nearly identical. Such a solution can eliminate useful modality-specific information and reduce the union of the representation subspaces $\mathcal{S}_{\alpha}$ and $\mathcal{S}_{\beta}$. In the extreme case, \begin{equation} \mathcal{S}_{\alpha} \approx \mathcal{S}_{\beta}, \label{eq:complete_subspace_alignment} \end{equation} and fusion introduces few new feature directions. This behavior can produce feature collapse even though the paired representations are well aligned.

Alignment can also contribute to modal collapse. If modality $\alpha$ provides an easier optimization path or a stronger correlation with the training labels, the representation of modality $\beta$ may be adjusted primarily to imitate $\mathbf{Z}^{\alpha}$. The fused model may then satisfy the alignment objective while relying almost entirely on modality $\alpha$. Cross-modal agreement must therefore be balanced with objectives that preserve the sufficiency and diversity of each modality.

Multimodal robust information bottleneck can be expressed as 

\begin{equation} 
\begin{split} 
\mathcal{L}_{\mathrm{MRIB}} = &\; \mathcal{L}_{\mathrm{task}} + \gamma_{\mathrm{IB}} \left( \mathcal{L}_{\mathrm{IB}}^{\alpha} + \mathcal{L}_{\mathrm{IB}}^{\beta} \right)\\ &+ \gamma_{\mathrm{align}} \mathcal{L}_{\mathrm{align}} + \gamma_{\mathrm{div}} \mathcal{L}_{\mathrm{div}} + \gamma_{\mathrm{rob}} \mathcal{L}_{\mathrm{rob}}, 
\end{split} 
\label{eq:multimodal_robust_ib} 
\end{equation} 
where $\mathcal{L}_{\mathrm{task}}$ preserves downstream utility, $\mathcal{L}_{\mathrm{IB}}^{\alpha}$ and $\mathcal{L}_{\mathrm{IB}}^{\beta}$ control compression and modality-specific semantic sufficiency, $\mathcal{L}_{\mathrm{align}}$ preserves shared information, $\mathcal{L}_{\mathrm{div}}$ discourages representational collapse, and $\mathcal{L}_{\mathrm{rob}}$ promotes robustness when modalities are corrupted or unavailable.

The robust information-bottleneck interpretation can now be related to Fig.~\ref{fig:multimodal_collapse}. Under non-ideal fusion, excessive compression or alignment can concentrate information in a small number of feature directions, producing feature collapse. An imbalanced task or alignment objective may additionally cause the shared representation to follow the dominant modality, producing modal collapse. In ideal fusion, the bottleneck removes task-irrelevant information while preserving three components: semantic information shared by both modalities, complementary information specific to modality $\alpha$, and complementary information specific to modality $\beta$. The resulting representation has a less concentrated singular value spectrum and remains useful when one input stream is degraded. The objective in Eq.~\eqref{eq:multimodal_robust_ib} should therefore not be interpreted as maximizing cross-modal similarity without constraint. Under this interpretation, the multimodal information bottleneck provides a theoretical connection between semantic alignment, representational diversity, resistance to feature and modal collapse, and degradation under data missingness and non-ideal sensor conditions.

\section{Case Study: Multi-modal Action Anticipation}

Modern data collection paradigms~\citep{DARaiDataset} utilize multifarious sensor modalities to represent an environment, as each modality captures unique aspects of a scene. For example, RGB excels at conveying visual cues in objects such as color or texture, while depth captures geometric structures and directional relationships between objects. Hence, multi-modal learning is indispensable for human-centric tasks such as action anticipation~\citep{kim2025multi}, video understanding~\citep{kaviani2025hierarchical}, and action recognition~\citep{yarici2025subject}, where single modalities fall short in expressing subtle semantic variations within or across scenes. Specifically, long-term action anticipation seeks to forecast an extended sequence of future actions from a long-range video, aiming to predict events far into the future. Unlike action recognition, which identifies an action after observing most or all of its execution, action anticipation must infer future events from incomplete data. This problem is particularly challenging over long prediction horizons, where an observed action may be followed by several plausible action sequences. To predict long-term action, recent advances in action anticipation leverage multi-modal inputs to capture complementary contextual cues. For example, RGB video captures appearance, color, texture, and contextual information; depth captures three-dimensional geometry and spatial relationships; inertial measurement units capture body motion; multiple camera views reduce viewpoint ambiguity; and textual descriptions provide semantic context.

Let modalities $\mathbf{X}^{\alpha}$ and $\mathbf{X}^{\beta}$, and fusion operator $\mathcal{F}$ be defined as before. As discussed in Section~\ref{subsec:challenges_Multimodal_Fusion}, an ineffective fusion mechanism may produce feature collapse by concentrating the representation in a small number of directions, or modal collapse by allowing one modality to dominate the prediction. multi-modal information content is measured using effective rank. Effective rank is used to analyze representational collapse.

\subsection{\texttt{R3D} Multimodal Fusion}
\cite{kim2026countering} propose the Rank-enhancing Token Fuser (\texttt{R3D}). Given modality-specific representations $\mathbf{Z}^{\alpha}$ and $\mathbf{Z}^{\beta}$, \texttt{R3D} identifies weakly informative feature directions in one modality and selectively supplements them with complementary directions from the other modality. By directing cross-modal information toward less expressive components, the Rank-enhancing Token Fuser seeks to flatten the singular value spectrum and increase the effective rank of each modality-specific representation. The resulting representations are denoted by $\mathbf{Z}^{\alpha\leftarrow\beta}$ and $\mathbf{Z}^{\beta\leftarrow\alpha}$, where the arrow indicates the direction in which complementary information is transferred. \texttt{R3D} uses effective rank as a common measure for addressing both feature and modal collapse. Feature collapse is reduced when rank-targeted fusion introduces informative directions outside the dominant subspace of the receiving modality. Modal collapse is evaluated by determining whether the exchange is mutually beneficial: modality $\beta$ should increase the effective rank of modality $\alpha$, while modality $\alpha$ should also increase the effective rank of modality $\beta$. A modality pair is therefore preferred when both $\Delta_{\alpha\leftarrow\beta}>0$ and $\Delta_{\beta\leftarrow\alpha}>0$, rather than when only the dominant modality benefits. For multimodal action anticipation, \texttt{R3D} instantiates this approach using RGB and depth representations. The method shows that depth supplies geometric directions that complement the appearance and contextual directions encoded by RGB, thereby maintaining a more balanced multimodal representation. Experiments are conducted on NTURGBD~\citep{shahroudy2016ntu}, UTKinect~\citep{xia2012view}, and DARai~\citep{kaviani2025hierarchical} with \texttt{R3D} reporting improvements of up to $3.74\%$ over prior methods.

\subsection{Individual modality improvement after \texttt{R3D} fusion}

\begin{figure}[t!]
\begin{center}
\includegraphics[width=0.8\linewidth]{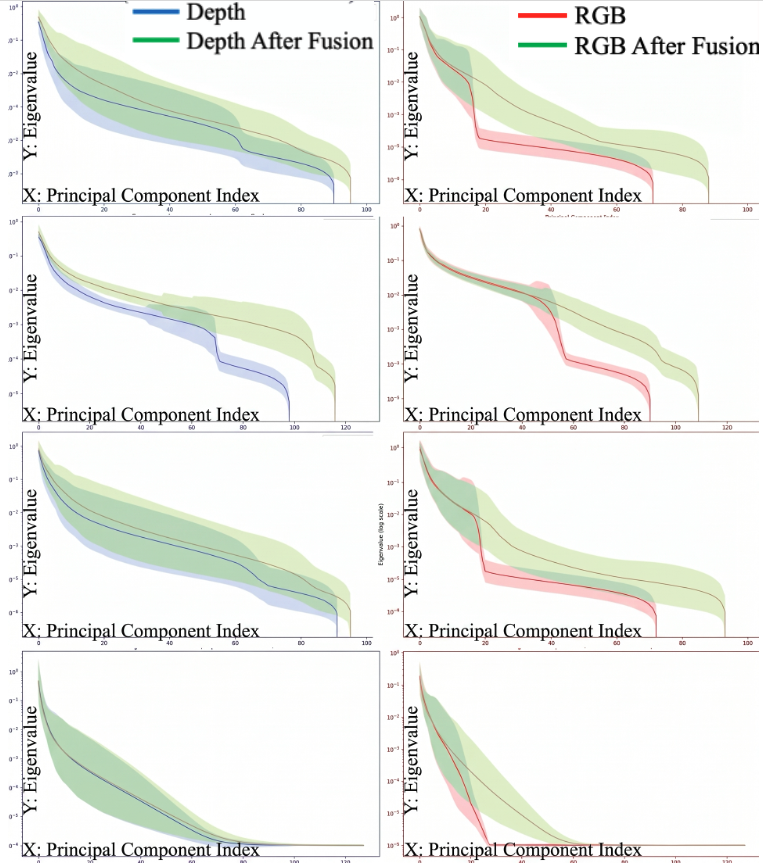}
\end{center}
\vspace{-0.5cm}
   \caption{The figure adapted from~\citep{kim2026countering} compares the eigenvalue spectra of each modality before (Depth - blue, RGB - red) and after fusion (green). The left column shows the spectrum for the Depth modality, and the right column for RGB. Rows 1 and 3 correspond to DARai~\citep{kaviani2025hierarchical} (coarse labels and fine-grained labels respectively), row 2 corresponds to UTKinetics~\citep{xia2012view}, and row 4 corresponds to NTURGBD~\citep{shahroudy2016ntu} datasets. Across all datasets and label granularities, the fused modality consistently exhibits a flatter spectrum in mid-to-lower components as well as the dominant ones.}
\label{fig:eigen-spectra}
\vspace{-0.5cm}
\end{figure}

Figure~\ref{fig:eigen-spectra} shows that across all datasets, the spectra of both RGB and Depth representations become flatter after fusion. This flattening reflects a more uniform distribution of eigenvalues. In other words, fusion not only enhances the effective rank of RGB through Depth modality, but also enhances Depth through RGB, confirming that the representational benefit is mutual. This mutual increase is desirable because it ensures that the fused representation integrates complementary information from both modalities, rather than favoring one. Such mutual improvement requires the injected features to be sufficiently orthogonal to the dominant subspace of the target modality. This may not be present for every pairwise combination of modalities and motivates a deeper investigation into which modality combinations support balanced and mutual rank enhancement.

\subsection{Quantifying Modality Complementarity}

\begin{figure}[t!]
\begin{center}
\includegraphics[width=0.6\linewidth]{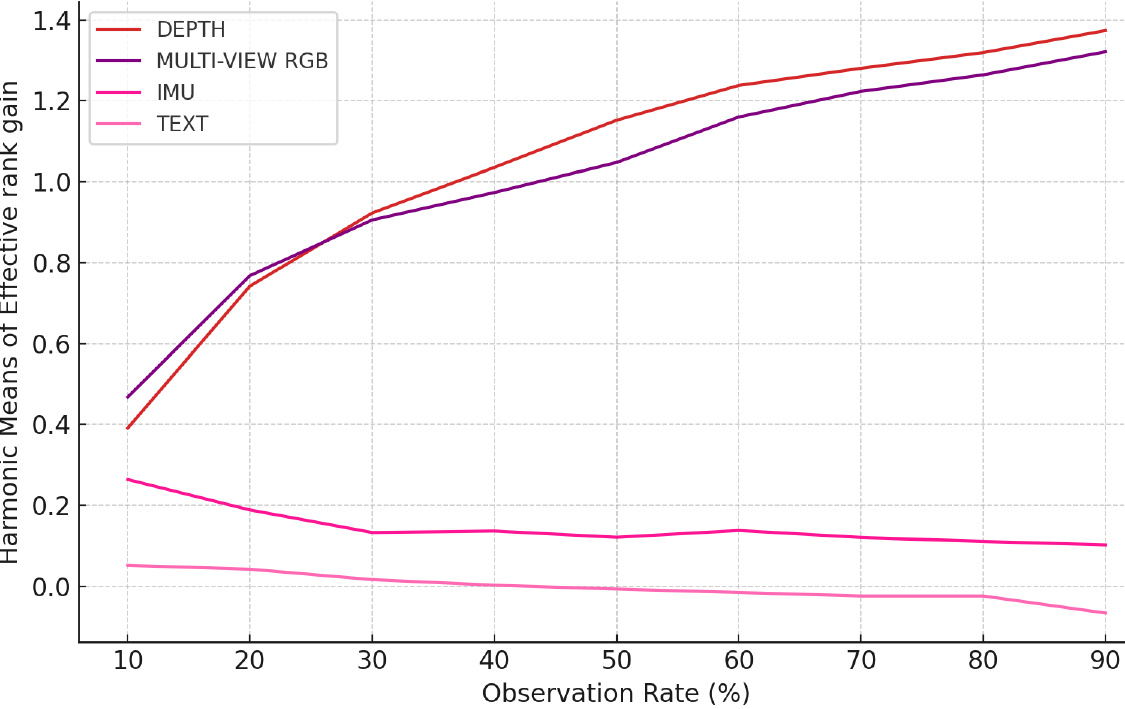}
\end{center}
\vspace{-0.5cm}
   \caption{This figure compares the Harmonic Mean of effective rank gain across four modalities: Multi-view RGB, Text, IMU, and Depth. Depth consistently achieves the highest harmonic mean across all observation rates, indicating a more balanced interaction with RGB compared to other modalities.}
\label{fig:modality-comparison}
\vspace{-0.6cm}
\end{figure}

Not all modality pairs are equally effective for preserving modality-specific features. To quantify this,~\cite{kim2026countering} analyze how the effective rank of each modality changes after fusion with RGB across 4 different modalities: Depth, Multi-view RGB, IMU, and Text, each denoted as $\Delta_{\text{Depth}}$, $\Delta_{\text{MVRGB}}$, $\Delta_{\text{IMU}}$, $\Delta_{\text{Text}}$, respectively. In this case, all modalities are used within a fusion framework for an action anticipation task. For analysis,~\cite{kim2026countering} extract the fused representation of each modality at an intermediate point in the network. Then, the harmonic mean of effective rank gains is introduced as the evaluation metric. This is because this score captures both the magnitude and the symmetry of increases in effective rank across both modalities. A high harmonic mean implies that both modalities gain substantially from fusion and do so in a balanced manner. Figure~\ref{fig:modality-comparison} visualizes this harmonic mean score for four modality combinations:
$\frac{2 \cdot \Delta_{\text{RGB}} \cdot \Delta_{\text{Depth}}}{\Delta_{\text{RGB}} + \Delta_{\text{Depth}}}, \frac{2 \cdot \Delta_{\text{RGB}} \cdot \Delta_{\text{MVRGB}}}{\Delta_{\text{RGB}} + \Delta_{\text{MVRGB}}}, \frac{2 \cdot \Delta_{\text{RGB}} \cdot \Delta_{\text{IMU}}}{\Delta_{\text{RGB}} + \Delta_{\text{IMU}}}, \frac{2 \cdot \Delta_{\text{RGB}} \cdot \Delta_{\text{Text}}}{\Delta_{\text{RGB}} + \Delta_{\text{Text}}}$. As shown, Depth consistently achieves the highest harmonic mean across all observation rates. This suggests that fusion with Depth yields substantial improvements in overall representational capacity (magnitude) and distributes those improvements symmetrically across both RGB and Depth modalities. In contrast, other modalities tend to enhance one modality while degrading or leaving the other unchanged. Based on this analysis,~\cite{kim2026countering} identify depth as the most complementary modality to RGB, as it supports mutual enhancement without collapsing the expressive structure of either representation.


\begin{table}[h]
\centering
\scalebox{0.7}{
\begin{tabular}{c c c}
\toprule
\textbf{Dataset} & \(\mathbf{X \leftarrow Y}\) (Fusion Direction) & \textbf{Angle between subspaces (°)} \\
\midrule
\multirow{2}{*}{\shortstack{DARai\\(Coarse)}} & RGB   \(\leftarrow\) Depth  & 48.74\\
                                              & Depth \(\leftarrow\) RGB    & 47.73\\
\midrule
\multirow{2}{*}{UTKinect} & RGB   \(\leftarrow\) Depth  & 63.80\\
                                              & Depth \(\leftarrow\) RGB    & 65.57\\
\midrule
\multirow{2}{*}{\shortstack{DARai\\(Fine-grained)}} & RGB   \(\leftarrow\) Depth  & 48.68\\
                                                   & Depth \(\leftarrow\) RGB    & 47.20\\
\midrule
\multirow{2}{*}{NTURGBD}                      & RGB   \(\leftarrow\) Depth  & 34.25\\
                                              & Depth \(\leftarrow\) RGB    & 31.95\\
\bottomrule
\end{tabular}}
\caption{This shows an orthogonality (in degrees) between the principal subspaces \(\mathbf{X}\) and the injected channels \(\mathbf{Y_{C_{low}}}\). Higher values (closer to 90°) indicate stronger orthogonality, which contributes more effectively to rank increase.}
\label{tab:orthogonality}
\vspace{-0.3cm}
\end{table}

\subsection{Dataset Characteristics and Orthogonality}

In Figure~\ref{fig:eigen-spectra},~\cite{kim2026countering} show that the extent of improvement varies across datasets. For instance, in UTKinect (Figure~\ref{fig:eigen-spectra}b), Depth shows more pronounced spectral expansion than RGB, whereas in DARai (a,c) and NTURGBD (d), RGB shows more expansion than Depth. To explain this, Table~\ref{tab:orthogonality} quantifies modality-to-modality orthogonality via principal angles. In UTKinect, the angle from Depth to RGB (65.57°) is larger than the reverse (63.80°), suggesting that RGB contributes more novel information to Depth—consistent with the stronger spectral expansion observed in Depth. In contrast, the smaller and more symmetric angles in DARai and NTURGBD correspond to more prominent gains in RGB.~\cite{kim2026countering} provide further theoretical insighta that orthogonality between modalities governs how much each modality benefits from fusion.

\chapter{\emph{A posteriori} Robustness I: Task-specific Head}
\label{chap:Finetuning}
SSL learns an encoder and projector on some pretext task. The encoder is termed the \emph{foundation model}. We utilize $f^{SSL}$ to denote the foundation model from Figure~\ref{fig:Training_stages}. Given a new task with data and labels $(X, Y)$, the projector is discarded and a new task-specific head is trained on the required task. Generally, the task-specific head is a simple learnable model as long as the representation space $R$ from the foundation model is trained to produce robust representations. We describe commonly used task-specific heads that aid robustness in the downstream tasks. In this section, we use $g_w(\cdot)$ to denote the task-specific head. Note that this is the same notation as used for primary robustness in Observation~\ref{obs:primary_robustness} since the task-specific head performs the same function and ensures reliability, stability, and resilience.

\section{Task-specific Heads}

\subsection{Linear Probes}

The simplest task-specific head is a linear probe that acts on the representation $R$. The weights of the model $f^{SSL}$ are frozen and a linear layer is appended to the output of the encoder. This setup is trained on the new task-specific data $(X,Y)$. Note that the data for training such linear probes are generally orders of magnitudes less than training the encoder. Classical training strategies like cross-entropy loss and stochastic gradient descent are used to train the linear probe $g_w(\cdot)$. Linear probes are given by weights and biases $(W, b)$ where the final output is calculated as a simple linear operation given by $(W\cdot f^{SSL}(X) +b)$. Note that linear probes are useful for decision interpretability. The individual weights linearly influence individual features in $X$ that lead to a decision. In applications like healthcare that require interpretable decisions, linear probes are preferred~\citep{kokilepersaud2023clinically}. Linear probes have the added advantage that they do not overfit to the task data, specifically when $(X, Y)$ is a small dataset. Section~\ref{sec:BiomarkerDetection_BHI} discusses a case study of utilizing linear probes for biomarker detection.

\subsection{Gaussian Processes}

Gaussian processes (GP) are a non-parametric family of supervised learning methods to train task-specific heads. The utility of GPs in principled classification and regression techniques is well researched for robust predictions with uncertainty quantification~\citep{rasmussen2003gaussian}. In sensitive applications like healthcare that require both primary and secondary robustness properties, GPs are a preferred means to construct uncertainty-aware heads. In patient risk prediction,~\cite{lu2024uncertainty} showcase the utility of uncertainty estimation along with the prediction. Section~\ref{sec:BiomarkerDetection_BHI} discusses a case study of utilizing linear probes for biomarker detection.

\subsection{Transformers}

In applications like segmentation, the representation space $R$ must be reconstructed back to a segmented output. Unlike classification or regression tasks where the output is a single entity, the segmentation outputs are often high resolution and require a complex task-head. In the Segment Anything Model (SAM)~\citep{kirillov2023segment}, a mask decoder comprising of two transformer architectures along with multiple MLPs are utilized as the task-specific head. The mask decoder uses the representation of an input $R_x$ in addition to human-interactive prompts to generates the mask that segments the prompted region. Section~\ref{sec:SAM} discusses SAM further.

\section{Training Task-specific Heads}

\subsection{Supervised Finetuning}

While self-supervised learning pretrains a model on all available noisy data, supervised finetuning (SFT) is performed on good quality and task-specific datasets. Given a pretrained model $f^{SSL}$, the projector is discarded and a linear probe or a small multi-layer perceptron is placed on top of the encoder. Note that the encoder in $f^{SSL}$ is the foundation model. The final task-specific model is a concatenation of the foundation model and a task-specifc head given by $f^{SFT} = (f^{SSL},f^{w})$. Given the size of the dataset $D_{SFT}$ with high quality data $X$ and task-specific labels $Y$, either the full $f^{SFT}$ model or only the task-specific head $f^{w}$ is finetuned or trained in a supervised manner. Mathematically, supervised finetuning can be represented as,

\begin{equation}
    \text{min}_w \mathcal{L}_{head} (f^w(f^{SSL}(X), Y)).
\end{equation}

Note that supervised training of task-specific head leads to good results for in-distribution data but may not always be robust to out-of-distribution data~\citep{chu2025sft}. Other paradigms like reinforcement learning are suggested to generalize better to new data, at the expense of performance on in-distribution data. Note that SFT is an important step in training task-specific foundation models and we use $f^{SFT}$ to denote such models. 

\subsection{Parameter Efficient Finetuning}

SFT requires large datasets for finetuning the full encoder as well as train the task-specific head. However, $D_{SFT}$ may not be large enough. In practice, only the task-specific head is trained and finetuned using $D_{SFT}$. Parameter efficient finetuning (PEFT) techniques are used to finetune parameters in the pretrained encoder. Low-rank adaptation (LoRA)~\citep{hu2022lora} is a PEFT technique proposed for large language models. Given some weights from the encoder $W$, the SFT updates are given by,

\begin{equation}\label{eq: SFT}
    W = W + \Delta W, \Delta W \in \mathbb{R}^{d\times k}.
\end{equation}

LoRA freezes the original parameters of the foundation-model backbone and introduces trainable low-rank updates into selected backbone layers. When adaptation involves a newly initialized task-specific head, both the LoRA parameters and the task-specific head are generally optimized, while the original pretrained backbone parameters remain frozen. The are assumed to be low-rank updates. Hence, $\Delta W = BA$ where $B \in \mathbb{R}^{d \times r}$ and $A \in \mathbb{R}^{r \times k}$ and $r < \text{min}(d, k)$. Note that the weights $W$ may be MLPs, attention block matrices including $W_Q, W_K, W_V$, convolutional weights, or any other block within the encoder architecture. Given an input $x$, the outputs from the LoRA weights are represented as,

\begin{equation}\label{eq: LoRA}
    Wx = Wx + BAx.
\end{equation}

Note that $Ax$ is low-rank projection while matrix $A$ ideally extracts task-specific information from the projection.

\subsection{Supervised Contrastive Learning}

Traditional contrastive learning algorithms~\citep{chen2020simple,chen2020improved} make use of the information theoretic noise contrastive estimation loss (sample contrastive) that takes the form:

  $$
    L_{self} = -\sum_{i\in{I}} log\frac{exp(z_{i}\cdot z_{j(i)}/\tau)}{\sum_{a\in{A(i)}}exp(z_{i}\cdot z_{a}/\tau)}
$$
This loss takes as input an image $i$ into an encoder network $f(\cdot)$ to produce an output $r_{i}$. This is passed through a projection network to produce an embedding $z_{i}$. The loss is trained to maximize the dot product between its embedding $z_{i}$ and the embedding of its data augmentation $z_{j(i)}$ while maximizing the distance between all other embeddings in the batch that are represented by the set $a \in A(i)$ with the notation $z_{a}$. Note that because the loss uses an image and its augmentation as its positives, its completely self-supervised in the manner in which it does its feature extraction. It does not have the capability to incorporate annotation information in order to choose a better set of positives and negatives. \cite{khosla2020supervised} introduced an extension of the sample contrastive loss to obtain the supervised contrastive loss. The introduced loss function is represented by: 
 $$
    L_{supcon} = \sum_{i\in{I}} \frac{-1}{|P(i)|}\sum_{p\in{P(i)}}log\frac{exp(z_{i}\cdot z_{p}/\tau)}{\sum_{a\in{A(i)}}exp(z_{i}\cdot z_{a}/\tau)}
$$
 The objective behind this function is to enforce similarity between images with the same label and dissimilarity between images that have differing labels. Using the language of contrastive learning, this means that labels are used to identify the positive and negative pairs, rather than augmentations. The loss is computed on each image $x_{i}$ where $i \in{I}  = {1, ..., 2N}$ represents the index for each instance within the overall augmented batch. Each image $x_{i}$ is passed through an encoder network $f(\cdot)$, producing a lower dimensional representation $r_{i}$. This vector is further compressed through a projection head to produce the embedding vector $z_{i}$. Positive instances for image $x_{i}$ come from the set $P(i)$ and all positive and negative instances come from the set $A(i)$. The loss function operates in the embedding space where the goal is to maximize the cosine similarity between embedding $z_{i}$ and its set of positives $z_{p}$. $\tau$ is a temperature scaling parameter.

\section{Training-time Robustness for Task-specific Heads}
\label{subsec:da_dg}

Domain adaptation (DA) and domain generalization (DG) address distribution shift in the task-specific head during training.

\subsection{Domain adaptation}
Domain adaptation assumes full access to data from the training source domain and at least some access to data from the task domain~\citep{ganin2016domain, sun2016deep}. In the most common unsupervised domain adaptation setting, the source domain is labeled,
\[
    \mathcal{D}_s
    =
    \{(x_i^s,y_i^s)\}_{i=1}^{n_s},
\]
while the target domain is unlabeled,
\[
    \mathcal{D}_t
    =
    \{x_j^t\}_{j=1}^{n_t}.
\]
The goal is to use the labeled source data and the unlabeled target data to produce a model with low target risk \(\mathcal{L}_t(h)\). A generic DA
objective can be written as
\[
    \min_{\theta,\phi}
    \;
    \underbrace{
    \frac{1}{n_s}
    \sum_{i=1}^{n_s}
    \ell\bigl(h_{\theta,\phi}(x_i^s),y_i^s\bigr)
    }_{\text{source supervised loss}}
    +
    \lambda
    \underbrace{
    D\bigl(
        f_{\theta}(X_s),
        f_{\theta}(X_t)
    \bigr)
    }_{\text{domain discrepancy}}
    +
    \mu
    \underbrace{
    \Omega_t(h_{\theta,\phi};X_t)
    }_{\text{target regularization}},
\]
where \(D(\cdot,\cdot)\) measures the discrepancy between source and target representations, and \(\Omega_t\) is an unsupervised target-domain regularizer. Examples of discrepancy terms include maximum mean discrepancy, correlation alignment, adversarial domain discrimination, and other feature-alignment losses. Examples of target regularization include entropy minimization, consistency regularization, and pseudo-labeling.

In an SSL pipeline, the encoder \(f^{\mathrm{SSL}}\) often provides a robust representation. DA can then be implemented by fine-tuning the encoder and training a new head using source labels and target-domain regularization. Note that DA is most useful when unlabeled or sparsely labeled target samples are available before deployment. However, DA is not guaranteed to improve robustness. If the label spaces differ, feature alignment may cause negative transfer. In such cases, making the source and target representations look similar can erase information that is necessary for target-domain prediction.

\paragraph{Domain generalization}
Domain generalization removes the assumption that target-domain samples are available during training. Instead, the learner observes one or more source domains,
\[
    \mathcal{D}_1,\ldots,\mathcal{D}_m,
    \qquad
    \mathcal{D}_e
    =
    \{(x_i^e,y_i^e)\}_{i=1}^{n_e},
\]
and must generalize to an unseen target domain \(P_t\) that is not accessible during training. A typical DG objective is
\[
    \min_{\theta,\phi}
    \;
    \frac{1}{m}
    \sum_{e=1}^{m}
    \widehat{\mathcal{L}}_e(h_{\theta,\phi})
    +
    \lambda
    \Omega_{\mathrm{inv}}
    \bigl(
        h_{\theta,\phi};
        \mathcal{D}_1,\ldots,\mathcal{D}_m
    \bigr),
\]
where \(\Omega_{\mathrm{inv}}\) encourages the model to learn features or decision rules that are stable across source domains. Another common view is worst-case source-domain training,
\[
    \min_{h}
    \max_{e\in\{1,\ldots,m\}}
    \widehat{\mathcal{L}}_e(h),
\]
which discourages solutions that perform well on one source domain but fail on another.

DG methods improve robustness by forcing the model to distinguish
task-relevant variation from domain-specific nuisance variation. Common strategies include data augmentation, style randomization, domain randomization, invariant representation learning, meta-learning across domains, and robust optimization across source environments~\citep{arjovsky2019invariant, gulrajani2020search, zhou2021domain}. For visual
tasks, this often means reducing reliance on texture, color, sensor artifacts, or scene-specific correlations when those factors vary across the training domains. For an SSL encoder, DG can be viewed as a way to shape the representation space \(\mathcal{R}\) so that task-relevant directions remain
stable across acquisition conditions.

However, if the target domain lies outside the support spanned by $f^{SSL}(\cdot)$, no invariance penalty can fully recover the missing information. In addition, domain-invariant training can sometimes remove features that are predictive in the target domain. Hence, while DG objectives maybe employed in the underlying training module during SSL, it is generally not employed for training the task-specific head.

\section{Inference-Time Robustness in Task-specific Heads}
\label{subsec:tta_icl}

Recent works~\citep{chu2025sft} have shown that supervised training and adaptation of task-specific head lead to good results for in-distribution data but may not always be robust to out-of-distribution data. As such, models must adapt to new conditions at deployment where datasets for SFT and DA may not be available. In such cases, test-time adaptation (TTA) and in-context learning (ICL) provide a learning paradigm where the model adapts to new tasks and/or data at inference. Note that both paradigms assume the existence of a trained task-specific head $g_w(\cdot)$. They are useful when the target distribution changes after deployment.

\subsection{Test-time adaptation}
In addition to the existence of $g_w(\cdot)$, Test-time adaptation assumes that the source data and target labels are not available during deployment. Instead, the model receives an unlabeled test stream
\[
    x_1^t, x_2^t, \ldots
\]
and adapts itself online before or while making predictions. A generic TTA objective over a test batch \(B_t\) is
\[
    w_t
    =
    \arg\min_{w \in \mathcal{A}(w_0)}
    \;
    \sum_{x\in B_t}
    \Omega_{\mathrm{test}}
    \bigl(
        g_{w}(x)
    \bigr)
    +
    \beta
    \|w-w_0\|^2,
\]
where \(w_0\) denotes the pretrained source parameters, \(\mathcal{A}(w_0)\) restricts which parameters may be adapted, and \(\Omega_{\mathrm{test}}\) is an unsupervised test-time objective. Common choices include entropy minimization, pseudo-label consistency, batch-normalization statistic updates, and teacher-student consistency losses~\citep{wang2022continual, yuan2023robust}.

TTA adapts during deployment using only the incoming target samples and the pretrained model. This makes TTA attractive for
settings where the test distribution is not known in advance. For
example, if a model was trained on clean images but deployed on corrupted or low-light images, updating normalization statistics or minimizing prediction entropy on the current test stream can partially correct the mismatch between training and deployment statistics. However, TTA suffers from confirmation bias and catastrophic forgetting of the source model due to the test stream
being correlated, class-imbalanced, or contaminated with
out-of-distribution samples. Robust variants of TTA therefore restrict the adapted parameters, use teacher-student stabilization, maintain memory banks, filter uncertain samples, or periodically restore source-model information.

\subsection{In-context learning}
In-context learning~\citep{brown2020language} provides another inference-time mechanism for robustness, especially for large language and multimodal foundation models. Instead of
changing model parameters, ICL conditions the model on a context containing instructions or demonstrations at test time.
For a foundation model \(F_{\Theta}\), the prediction can be written as
\[
    \hat{y}
    =
    g_w
    \bigl(
        c_1, y_1, \ldots, c_k, y_k, x
    \bigr),
\]
where \((c_i,y_i)\) are in-context examples or demonstrations and \(x\) is the query. The parameters $g_w(\cdot)$ remain fixed. Adaptation occurs through the conditioning context rather than through gradient updates.

Under distribution shift, ICL can reduce degradation by exposing the model to examples from the target domain at inference time. Further variants of ICL including Retrieval-augmented ICL~\citep{long2023adapt} retrieves examples that are similar to the input or representative of the target domain and places them in the prompt. The model is then encouraged to infer both the task rule and the local target-domain distribution from the context. However, ICL is sensitive to example order, prompt format, retrieval quality, and context-window limitations. Severe distribution shifts may still degrade performance if the
pretrained model lacks the necessary concepts. Consequently, ICL is a lightweight inference-time adaptation mechanism rather than a replacement for training-time robustness.

ICL is closely related to TTA in that both operate at inference time. While TTA changes model parameters using unlabeled test data, ICL changes the input context while keeping the model fixed. Thus, ICL is useful when the deployed model is accessible only through an inference interface like an API, or when changing weights is too costly or unsafe. It is also useful when a small number of target-domain examples can be supplied at prediction time.

Together, DA, DG, TTA, and ICL form a hierarchy of robustness mechanisms under distribution shift. The appropriate training paradigm depends on what is available at deployment time: labeled target data, unlabeled target data,
multiple source domains, a test stream, or only a prompt-level interface to a
foundation model.

\section{Case Study: Finetuning Segment Anything Model}
\label{sec:SAM}
Segment Anything Model (SAM)~\citep{kirillov2023segment} is a foundation model for image segmentation. SAM is trained on the SA-1B dataset, which consists of 11 million images, and 1 billion masks. It is based on zero-short learning, where a model generates outputs for unseen data. SAM consists of three main components: 
\begin{enumerate}
     \item \textbf{Image Encoder:} Large-scale Vision transformer (ViT) to produce image embeddings.
     \item \textbf{Prompt Encoder:} Depending on the prompt type, SAM generates different prompt embeddings. For visual prompting, these embeddings include: sparse embedding (for points and bounding boxes), and dense embeddings (for drawn masks). 
     \item \textbf{Mask Decoder:} The embeddings of the prompts and the image are processed and passed to the mask decoder. The mask decoder uses this input in addition to an output token to generates the mask that highlights the segmented area. 
\end{enumerate}

\noindent\textbf{Utility of SAM} SAM has been deployed to a variety of image domains.~\cite{ma2024segment} presents MedSAM, a medical image segmentation dataset acquired by finetuning SAM on medical data.~\cite{huang2024segment} tackles medical image segmentation using SAM.~\cite{wang2024samrs} leverages SAM to construct a dataset for remote sensing segmentation. \cite{chen2024rsprompter} further explores SAM for remote sensing applications, aimed at developing effective prompts specifically for remote sensing images. 

\noindent\textbf{Supervised Finetuning of Task-specific Head} SAM's task-specific head include two transformers and MLPs in its mask decoder. \cite{quesada2024benchmarking} evaluate SAM's adaptation capabilities to handle a variety of prompting strategies, both human and automated, through finetuning experiments. Finetuning results are evaluated on test sets for 16 image datasets. Finetuned automated methods achieve performance improvements anywhere from $22\%$ to $68\%$ on average. These improvements are particularly prevalent with the K-Medoids automated approach which surpasses all other strategies (including human performance) on 11 out of the total 16 datasets. Thus, significant performance benefits result from supervised finetuning even when prompts are generated from noisy automated strategies, instead of human generated high-quality prompts. Furthermore, both in-distribution and out-of-distribution domains benefit from supervised finetuning. However, even finetuning the prompt encoder component of a foundation model like SAM is resource-intensive due to the cost of running inference on the entire model iteratively.

\section{Case Study: Ophthalmic Disease Biomarker Detection}
\label{sec:BiomarkerDetection_BHI}
\cite{kokilepersaud2023clinically} utilize linear probes on pretrained encoders to perform biomarker detection in Optical Coherence Tomography (OCT) images. \cite{strimbu2010biomarkers} describe biomarkers as “any substance, structure, or processes that can be measured in the body or its products and influence or predict the incidence of outcome or disease.” A major bottleneck in using ML models that detect and assess such biomarkers is the lack of large labeled training datasets. This is because labeling biomarkers is an expert-centric task where medically trained professionals must assess data to mark the presence or absence of biomarkers. 

\begin{figure*}[ht]
\centering
\includegraphics[scale = .4]{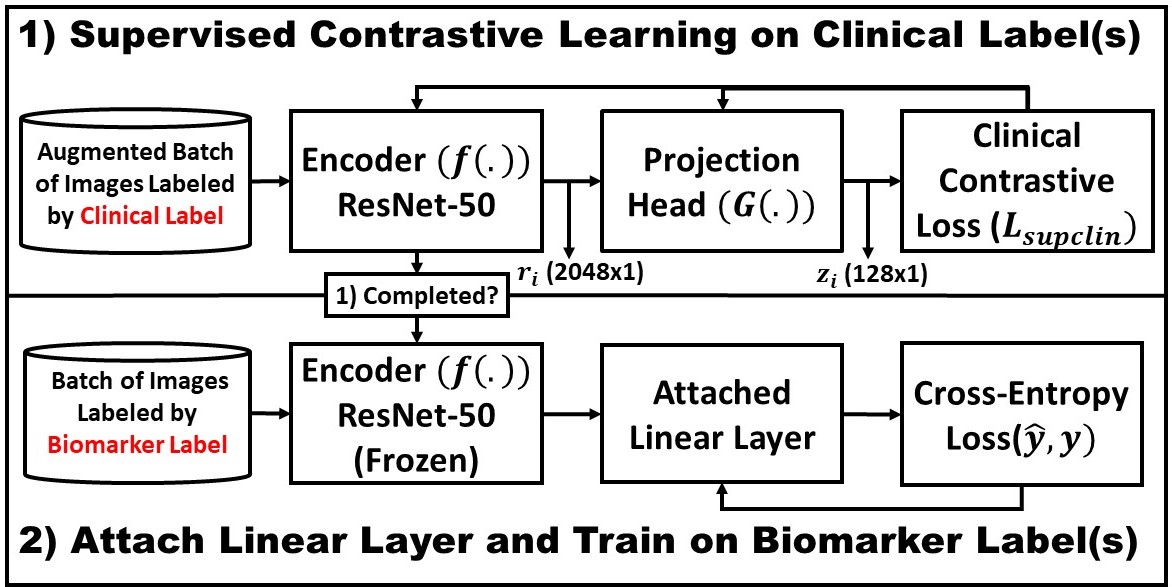}
\caption{ Overview of Experimental Setup in~\cite{kokilepersaud2023clinically}. 1) Supervised contrastive learning is performed on the larger amount of available clinical data provided in OLIVES Clinical. 2) This trained encoder then has its weights frozen and a linear classifier is trained utilizing the smaller amount of data from the OLIVES Biomarker dataset.}
\label{fig: supcon}
\end{figure*}

\subsection{Dataset and Problem Setup} \cite{kokilepersaud2023clinically} use of the \texttt{OLIVES}~\citep{prabhushankar2022olives} dataset for the study. This dataset is composed of 78108 Optical Coherence Tomography (OCT) scans from two clinical trials. Every image is associated with the clinical information of Eye identity, Best Corrected Visual Acuity (BCVA), and Central Subfield Thickness (CST) that was naturally collected during the process of patient treatment during the clinical trial. A smaller subset of 9408 images was additionally labeled by a trained grader for the presence or absence of 16 different biomarkers present in each image (including Intra-Retinal Hyper-Reflective Foci (IRHRF), Partially Attached Vitreous Face (PAVF), Fully Attached Vitreous Face (FAVF), Intra-Retinal Fluid (IRF), and Diffuse Retinal Thickening or Macular Edema (DRT/ME)). Open adjudication was done with an experienced retina specialist for difficult cases.


As a result, for each OCT scan labeled for biomarkers, there exists a one-hot vector indicating the presence or absence of 16 different biomarkers. Not all of these 16 biomarkers exist in sufficiently balanced quantities to train a model to identify their presence or absence within an image. In total, the \texttt{OLIVES} dataset provides data from 96 unique eyes and 87 unique patients. This data itself is collected over 9 years and hence, showcases the difficulty of collecting such longitudinal and expert-annotated data.

\subsection{Supervised Contrastive Learning (\texttt{SupCon}) Methodology} The overall block diagram of ~\cite{kokilepersaud2023clinically}'s \texttt{SupCon} method is summarized in Figure \ref{fig: supcon}. Supervised contrastive learning is performed on OCT data with clinical labels including Eye identity, BCVA, and CST. The clinically labeled augmented batch is forward-propagated through an encoder network $f(\cdot)$. This results in a 2048-dimensional vector $r_{i}$ that is sent through a projection network $G(\cdot)$, which further compresses the representation to a 128-dimensional embedding vector $z_{i}$. $G(\cdot)$ is chosen to be a multi-layer perceptron network with a single hidden layer. This projection network is utilized only to reduce the dimensionality of the embedding before computing the loss and is discarded after training. A supervised contrastive loss is performed on the output of the projection network in order to train the encoder network. In this case, embeddings with the same clinical label are enforced to be projected closer to each other while embeddings with differing BCVA labels are projected away from each other. The \texttt{SupCon} loss is given by:
$$
    L_{clinical} = \sum_{i\in{I}} \frac{-1}{|C(i)|}\sum_{c\in{C(i)}}log\frac{exp(z_{i}\cdot z_{c}/\tau)}{\sum_{a\in{A(i)}}exp(z_{i}\cdot z_{a}/\tau)}
$$
where $i$ is the index for the image of interest $x_{i}$.
All positives $c$ for image $x_{i}$ are obtained from the set $C(i)$ and all positive and negative instances $a$ are obtained from the set $A(i)$. Every element $c$ of $C(i)$ represents all other images in the batch with the same clinical label $c$ as the image of interest $x_{i}$. Additionally, $z_{i}$ is the embedding for the image of interest, $z_{c}$ represents the embedding for the clinical positives, and $z_{a}$ represents the embeddings for all positive and negative instances in the set $A(i)$. $\tau$ is a temperature scaling parameter. The loss function operates in the embedding space where the goal is to maximize the cosine similarity between embedding $z_{i}$ and its set of clinical positives $z_{c}$. $C(i)$ can represent any available clinical label of interest. For instance, a loss represented as $L_{BCVA}$ indicates a supervised contrastive loss where BCVA is utilized is the clinical label of interest. Furthermore,~\cite{kokilepersaud2023clinically} create an overall loss that is a linear combination of several losses on different clinical labels including: 
$$L_{BCVA + CST} = L_{BCVA} + L_{CST}$$ 
where each clinical value respectively (BCVA and CST) acts as a label for its respective loss. 

After training the encoder with  clinical supervised contrastive loss, the weights of the encoder are frozen and a linear layer is appended to the output of the encoder. As shown in step 2 Figure \ref{fig: supcon}, the resulting setup is trained on the biomarkers of interest. This linear layer is trained in a supervised fashion using the cross-entropy loss to distinguish between the presence or absence of the biomarkers in the OCT scan. In this way, knowledge learnt from widely available non-biomarker labels (clinical labels) can be leveraged to improve performance on classifying biomarkers.

\section{Case Study: Challenges in Training Task-specific Heads for Seismic Interpretation}

\subsection{Data Preprocessing}

Transformer architectures take in inputs without data bias as described. In computer vision segmentation pipelines, raw images from natural scenes~\citep{long2015fully,chen2017deeplab,kokilepersaud2023focal} and medical scans~\citep{ronneberger2015u,isensee2021nnu, prabhushankar2022olives} are first standardized to ensure consistent spatial dimensions and intensity distributions~\citep{ioffe2015batch,ulyanov2016instance}. Typical preprocessing steps include resizing or cropping to a fixed height and width, data augmentation, whitening~\citep{prabhushankar2017generating}, and contrast adjustments to mitigate variability in lighting or sensor settings \citep{shorten2019survey,wang2017effectiveness}. These operations guarantee that each input conforms to the network’s architectural requirements and that learned features are not biased by extraneous intensity fluctuations.

However, raw seismic amplitudes can span orders of magnitude and contain acquisition artifacts, making it challenging for standardized preprocessing. Standardized pretext task construction is also difficult. For instance, data is largely correlated across 3D sections. Positive and negative pairs constructed using SimCLR leads to training failures and network overfitting~\citep{kokilepersaud2022volumetric}.  Volumetric seismic data is acquired and processed in non-standard formats such as SEG-Y (\texttt{.sgy}), raw binary (\texttt{.dat}). A common workflow begins by reading trace headers to assemble a 3D volume of dimensions (inline \(\times\) xline \(\times\) time/depth), and either processing the volume at that level~\citep{wu2019faultSeg, rs16050922} or extracting 2D inline or crossline sections for further processing~\cite{alaudah2018structure, di2017seismic}. Hence, a common transformer model backbone may not be sufficient for training seismic foundation models.

\subsection{Domain Shift}

In seismic interpretation, generalization to new domains is particularly difficult due to variability in acquisition parameters, stratigraphy, frequency content, and noise levels across surveys. This is especially true for fault delineation~\citep{quesada2025large}, where subtle and discontinuous features are easily obscured by processing artifacts or geologic heterogeneity~\citep{ercoli2023evidencing, dou2022md}. Models trained on one domain (such as synthetic datasets like \texttt{FaultSeg3D}~\citep{wu2019faultSeg}) often fail to transfer effectively to real data from different basins. Recent surveys~\citep{mousavi_deep-learning_2022, mousavi_applications_2024} provide comprehensive overviews over the way deep learning approaches in exploration seismology struggle with such domain shifts and emphasize fault segmentation as a particularly brittle task.

\subsection{Inferential Behavior}

In semantic segmentation, inference entails mapping learned feature representations to discrete pixel‐level predictions~\citep{long2015fully}. The fidelity of this mapping depends on the architecture’s ability to aggregate context and fuse features: models with narrow receptive fields may accurately localize edges but miss global structure~\citep{ronneberger2015u}, while those with extensive context capture coherent regions at the expense of sharp boundaries \citep{chen2017deeplab}. During inference, the bias–variance trade‐off emerges as a tension between boundary precision and region consistency, sometimes mitigated by post‐processing, e.g., Conditional Random Fields~\citep{krahenbuhl2011efficient} or edge‐aware refinement modules~\citep{pohlen2017full}.

In seismic fault delineation, these inferential tendencies are amplified by the thin, curvilinear nature of faults and the high noise intrinsic to seismic volumes~\citep{ercoli2023evidencing}. \textsf{U-Net}’s symmetric encoder–decoder and skip connections excel at preserving local detail, producing crisp fault traces when the signal‐to‐noise ratio is high~\citep{ronneberger2015u}, but its reliance on local convolutions and fixed strides can fragment continuous faults under heteroskedastic noise~\citep{dou2022md}. \textsf{DeepLab}’s~\citep{chen2017deeplab} atrous convolutions and Atrous Spatial Pyramid Pooling (ASPP) module gather multi‐scale context, yielding smoother, globally coherent fault masks; yet the dilation patterns can inadvertently merge adjacent non‐fault discontinuities, introducing false positives along stratigraphic horizons.~\textsf{SegFormer}’s transformer‐based encoder captures long‐range dependencies and adapts to complex fault geometries enhancing continuity across sections, though its patch‐based attention can produce coarser boundaries if patch size is not carefully chosen~\citep{xie2021segformer}. New approaches attempt to counteract these biases by introducing geological priors, like curvature-based losses~\citep{kokilepersaud2022volumetric}. These studies highlight that inferential behavior in seismic fault delineation is shaped jointly by architectural design and the structural biases present in training data. All underlying architectures have their own biases that must be handled during task-sepcific head training.

\chapter{\emph{A posteriori} Robustness II: Alignment and Representation Editing}
\label{chap:Alignment}
Foundation models are pretrained on publicly available large-scale datasets, finetuned on task-specific private datasets, and finally aligned with human preferences. Note that \emph{alignment} is also used in the context of transfer learning between tasks~\citep{imani2021representation}, but in this section, we concentrate on human-AI alignment. A primary difference identified between human and model representation is hierarchical abstractions. Human knowledge in the visual space is organized along multiple perceptual and semantic hierarchies that allow object-similarity clustering~\citep{hebart2020revealing}. These hierarchies range from fine-grained concepts like color and shape, as well as coarse concepts of `is-animate' and `function'. Models trained in a discriminative fashion learn the fine-grained differences between classes but do not organize based on such coarse and fine-grained semantic abstractions~\citep{muttenthaler2025aligning}. Recent work proposes to address this issue in self-supervised learning~\citep{kokilepersaud2025hex} based on automatically detecting hierarchical superclass clusters. Additionally, new datasets that organizes images based on semantic abstraction hierarchies have been proposed to benchmark model abstractions and robustness~\citep{muttenthaler2025aligning}. 

Note that robustness and human-AI alignment may not always be correlated~\citep{sucholutsky2023getting}. Model robustness is judged based on their downstream task performance.~\cite{sucholutsky2023alignment} show that model alignment and downstream performance follow a U-shaped relationship. Hence, highly aligned and unaligned models perform better in downstream applications than medium-degrees of alignment.~\cite{roads2021enriching} extend the ImageNet validations set to include human judgments of similarity and showcase that the best performing models may not always be aligned. 

\section{Alignment Measures}

\subsection{Datasets}

A number of new datasets and extensions to existing datasets like ImageNet are proposed to align human and model representations. We categorize based on the methodology of collecting human data and provide an example for each category. 

\textbf{Direct preference datasets} Preference datasets directly ask humans to annotate their preferences given two datapoints. Each dataset $D$ consists of a set of triplet data, generally two images $(x_1, x_2)$ and a preference label $p$. Depending on the application, there may be more data associated with each triplet. For instance,~\cite{kirstain2023pick} proposes the \texttt{Pick-a-pic} dataset that provides text-to-image preferences from human annotators. Each triplet is accompanied by the prompt that allows the generation of $x_1$ and $x_2$. For model personalization, preference $p$ is a binary value associated with a human's preference of either of $x_1$ or $x_2$. A more generalized description of $p$ is that $p$ is a vector of probabilities, indicating the preference probability of a number of humans who have preferred one image over another. The datasets with $n$ triplets can be described as $D(x_{s1}, x_{s2}, p_s)_{s=1}^n$.

\textbf{Indirect similarity datasets} The THINGS dataset~\cite{hebart2019things} is an example of collecting and analyzing preferences indirectly. Given a triplet of images $x_1, x_2$ and $x_3$, humans are asked to select two similar images among the three. for $n$ image triplets. The dataset can thus be described as $D({a_{s1}, a_{s2}}|{x_{s1}, x_{s2}, x_{s3}})_{s=1}^n$ where $(a_{s1}, a_{s2}) \in (x_{s1}, x_{s2}, x_{s3})$ and are the selected similar image pairs. The dataset further consists of text attributes that describe the concept in each image. By combining concept attributes with similarity constraints, the indirect preference datasets can measure objective similarity (based on attributes) against subjective similarity (based on human selections).

\textbf{Targeted synthetic datasets} Given that human preferences are hard to collect and can be biased, a number of works synthetically generate pseudolabels on existing datasets. The AligNet~\citep{sucholutsky2023getting} dataset extends the ImageNet dataset by selecting triplets $x_1, x_2$ and $x_3$ based on a computational teacher-student model.~\cite{kokilepersaud2025hex} use cosine similarity of representations from existing biomedical and natural image datasets to construct superclasses. While not the ground truth from humans, these methodologies allow large number of attribute alignment based on representation space similarities.~\cite{quesada2024benchmarking} define $16$ features in the image space to retrospectively correlate human prompts from the segment anything model from multiple datasets. 

\subsection{Alignment analysis}

We describe common preference and similarity frameworks.

\paragraph{Preference framework} The Bradley-Terry model~\citep{bradley1952rank} is a popular preference framework used to analyze alignment in models. Consider an ideal policy $r^*$ that provides a reward when preferring $x_1$ compared against $x_2$. Then preference probability $\mathbf{P}$ is formulated using the Bradley-Terry model as 

\begin{equation}\label{eq:BT model}
    \mathbf{P}(x_1 \succ x_2) = \sigma(r^*(x_1) - r^*(x_2)),
\end{equation}
where $\succ$ is a preference operator and 
\begin{equation*}
    \sigma(x) = \frac{1}{1 + \text{exp}(-x)}.
\end{equation*}

The BT model is useful for aligning data with pairwise preferences. When there are more than two data points and humans are asked for a ranked-choice preference, the Plackett-Luce model~\citep{plackett1975analysis, luce2005individual} is used for probability formulation. Consider $m$ data points $x_i, \forall i \in (1,m)$ with an ideal reward function $r^*(x_s)$. The Plackett-Luce model assigns a probability of choosing $i$ from $m$ choices without replacement. As an example, consider $m = 3$. The probability of choosing $x_1$ is given by 

\begin{equation}
    \mathbf{P}(x_1) = \frac{r^*(x_1)}{r^*(x_1) + r^*(x_2) + r^*(x_3)}.
\end{equation}

Similarly, the probability of choosing $x_3$ and $x_2$ in sequence without replacement are,

\begin{equation}
    \mathbf{P}(x_3) = \frac{r^*(x_3)}{r^*(x_3) + r^*(x_2)}, \mathbf{P}(x_2) = \frac{r^*(x_2)}{r^*(x_2)}.
\end{equation}

Hence, the probability associated with the ranked choice preference system based on the Plackett-Luce model is,

\begin{equation}\label{eq:PL model}
    \mathbf{P}(x_1 \succ x_3 \succ x_2) = \frac{r^*(x_1)}{r^*(x_1) + r^*(x_2) + r^*(x_3)} \times \frac{r^*(x_3)}{r^*(x_3) + r^*(x_2)} \times \frac{r^*(x_2)}{r^*(x_2)}.
\end{equation}

Note that $r^*$ is unknown and is learned using the collected human preference dataset. The finetuned model $f^{SFT}$ is appended with a linear layer with an output that predicts the preference probability as the initial reward model $r_{\theta}$. Eq.~\ref{eq:BT model} and Eq.~\ref{eq:PL model} are used to formulate loss functions to align $r_{\theta}$ with $r^*$ and preference probability $\mathbf{P}$ with human preferences $p^*$. Section~\ref{subsec:Alignment_techniques} discusses two preference alignment techniques including reinforcement learning using human feedback and direct preference optimization.

\paragraph{Similarity framework} The goal of indirect metrics is to identify images that are objectively similar to each other that can be categorized into the same concept. For instance~\cite{hebart2019things} construct the THINGS dataset by using Pearson correlation coefficient between image activations. Given a trained model $f(\cdot)$, $x_i \in \mathcal{X}, \forall i \in (1,N)$ is passed through the network and the activations from some layer are extracted and vectorized. The activations vectors are collected as columns of a matrix, where each column represents the vectorized activation of one image at the selected layer. Pairwise Pearson correlation between these activation vectors is then used to quantify the similarity between images. The identified similar images are shown to humans who select two out three images that they subjectively deem to be similar. The correlation coefficient $r$ between $f(x_1)$ and $f(x_2)$ in given by,

\begin{equation}
    r = \frac{\sum{(f(x_1) - \bar{f(x)_1})(f(x_2) - \bar{f(x_2)})}}{\sqrt{\sum{(f(x_1) - \bar{f(x_1)})^2}\sum{(f(x_2) - \bar{f(x_2)})^2}}}
\end{equation}

~\cite{kokilepersaud2025hex} and~\cite{muttenthaler2025aligning} use cosine similarity between vectors. The activations are collected as a single matrix $f(X)$ and the similarity matrix $\mathbf{R}$ is obtained as,

\begin{equation}
    \mathbf{R} = \frac{f(X) \cdot f(X)^T}{|f(X)| |f(X)|}
\end{equation}

For indirect similarity frameworks, triplets with the highest correlation or similarity are obtained. The triplets are shown to humans and their preference in similarity are noted. For synthetic clustering frameworks, $r$ or $R$ is used to cluster data into concept hierarchies.

\section{Alignment techniques}
\label{subsec:Alignment_techniques}

Human-preference alignment is an \textit{a posteriori} robustness mechanism because it modifies a foundation model after pretraining and supervised fine-tuning. Let $f^{SFT}$ denote the supervised fine-tuned foundation model introduced from Section~\ref{chap:Finetuning}. The corresponding generative policy induced by $f^{SFT}$ is denoted by $\pisft(y|x)$. For instance, in sentence completion application, $f^{SFT}(x)$ gives the next tokens while $\pisft(y|x)$ is the next token probability distribution policy induced by $f^{SFT}(x)$. Alignment seeks a policy \(\pi_{\theta}(y\mid x)\) whose outputs better agree with human preferences while preserving the task-relevant capabilities acquired by \(\pisft\). A robustly aligned policy should satisfy three complementary properties: (i) it should assign greater probability to preferred completions, (ii) it should remain sufficiently close to a well-performing reference policy, and (iii) it should preserve useful behavior on prompts outside the preference-training set. Reinforcement learning from human feedback (RLHF)~\citep{ziegler2020fine} and direct preference optimization (DPO)~\citep{rafailov2023direct} implement this principle through different parameterizations of the same preference-alignment problem.

\subsection{Reinforcement Learning using Human Feedback}

Consider a preference dataset collected from humans $D_p(x_{s1}, x_{s2}, p_s)_{s=1}^n$, where \(x_{s1}\) and \(x_{s2}\) are two candidate samples and \(p_s\) denotes the observed human preference. The preference probabilities are assumed to arise from an unknown human utility function \(r^*(x)\). The BT model described in Eq.~\ref{eq:BT model} is converted into a binary loss function across all $n$ elements. The probability that sample \(x_{s1}\) is preferred over \(x_{s2}\) (dispreferred) is

\[ P(x_{s1}\succ x_{s2}) = \sigma \!\left( r^*(x_{s1})-r^*(x_{s2}) \right), \] where \(\sigma(\cdot)\) is the logistic function.

The objective of reinforcement learning from human feedback (RLHF) is to align a supervised fine-tuned model with these human preferences. RLHF consists of two stages. The first stage learns an explicit reward model from pairwise human comparisons, while the second stage optimizes the model with respect to the learned reward.

\paragraph{Reward-model training.} Let \(r_{\phi}(x)\) denote a learned reward function parameterized by \(\phi\). The parameters are estimated by maximizing the likelihood of the observed human preferences. Equivalently, the reward model is trained using the binary classification loss 

\[ \mathcal L_R(r_{\phi},D) = - \mathbb E_{(x_{s1},x_{s2},p_s)\sim D} \left[ \log \sigma \!\left( r_{\phi}(x_{s1}) - r_{\phi}(x_{s2}) \right) \right]. \] 

Minimizing \(\mathcal L_R\) encourages the learned reward model to produce higher scores for preferred samples than for dispreferred samples.

\paragraph{Policy optimization.} Let \(\pi_{\theta}(x)\) denote the aligned model and let \(\piref(x)\) denote a fixed reference model, typically the supervised fine-tuned model. The aligned model is optimized to maximize the learned reward while remaining close to the reference model, 

\[ \max_{\pi_{\theta}} \; \mathbb E_{x\sim\pi_{\theta}} \left[ r_{\phi}(x) \right] - \beta D_{KL} \!\left( \pi_{\theta} \| \piref \right), \] 

where \(\beta\) controls the strength of the preservation constraint. The first term improves agreement with human preferences, while the second term preserves useful behavior learned during supervised fine-tuning. From a robustness perspective, the KL regularization discourages large distributional shifts away from the reference model, thereby reducing reward exploitation, mode collapse, and capability degradation.

\subsection{Direct Preference Optimization}

Direct preference optimization (DPO) was proposed for language modeling as a classification policy within reinforcement learning using human feedback~\citep{rafailov2023direct}. DPO removes the need to learn an explicit reward model. Instead, human preferences are incorporated directly into the model optimization objective. 

Consider the same preference dataset \[ D = \{(x_{s1},x_{s2},p_s)\}_{s=1}^{n}. \] DPO begins from the KL-regularized optimization objective used in RLHF, 

\[ \max_{\pi} \; \mathbb E_{x\sim\pi} \left[ r(x) \right] - \beta D_{KL} \!\left( \pi \| \piref \right), \] 

where \(r(x)\) is an unknown reward function and \(\piref\) is the reference model. It can be shown that the optimal policy for this objective takes the form 

\[ \pi_r(x) = \frac{1}{Z} \piref(x) \exp \!\left( \frac{r(x)}{\beta} \right), \] 

where \(Z\) is a normalization constant. Rearranging gives 

\[ r(x) = \beta \log \frac{\pi_r(x)} {\piref(x)} + \beta\log Z . \] 

Substituting this relationship into the Bradley-Terry model yields 

\[ P(x_{s1}\succ x_{s2}) = \sigma \!\left( \beta \log \frac{\pi_{\theta}(x_{s1})} {\piref(x_{s1})} - \beta \log \frac{\pi_{\theta}(x_{s2})} {\piref(x_{s2})} \right). \] 

The resulting DPO objective is 

\[ \mathcal L_{\mathrm{DPO}} = - \mathbb E_{(x_{s1},x_{s2},p_s)\sim D} \Bigg[ \log \sigma \Bigg( \beta \log \frac{\pi_{\theta}(x_{s1})} {\piref(x_{s1})} - \beta \log \frac{\pi_{\theta}(x_{s2})} {\piref(x_{s2})} \Bigg) \Bigg]. \]

Unlike RLHF, DPO does not require a separate reward-model training stage and avoids reinforcement-learning optimization. Instead, preference information is incorporated directly into the parameter update through supervised optimization. The gradient of the DPO objective increases the likelihood of preferred samples while decreasing the likelihood of dispreferred samples. Samples for which the current model disagrees strongly with the observed preference receive larger updates. 

From a robustness perspective, DPO can be interpreted as preserving the reference model while directly improving alignment with human preferences. The implicit comparison with \(\piref\) constrains excessive policy drift and helps retain useful capabilities learned during supervised fine-tuning. However, robustness still depends on the quality and diversity of the preference dataset. Noisy, biased, or incomplete preference annotations may be directly incorporated into the aligned model and therefore require careful evaluation.

\section{Case Study: Synthetic Hierarchy Construction with SSL}

Recent work has demonstrated that the representation space of self-supervised algorithms gradually reflects a hierarchical structure~\citep{ben2023reverse} that becomes more apparent as training progresses. Hierarchically structured representations refers to a representation space where samples are clustered with respect to multiple levels of semantic concepts that they may belong to. For instance, ImageNet~\citep{deng2009imagenet} dataset has semantic superclasses like fish, birds, and snakes as well as fine-grained $1000$ classes. Unlike preference and similarity frameworks, targeted synthetic dataset construction for semantic hierarchy does not require retroactive human annotations or preferences. A statistic is required to effectively estimate samples that exist within the same hierarchical grouping. We discuss the analysis and statistic from~\cite{kokilepersaud2025hex} as a case study that describes synthetic grouping frameworks.

\begin{figure*}[ht]
\centering
\includegraphics[scale = .2]{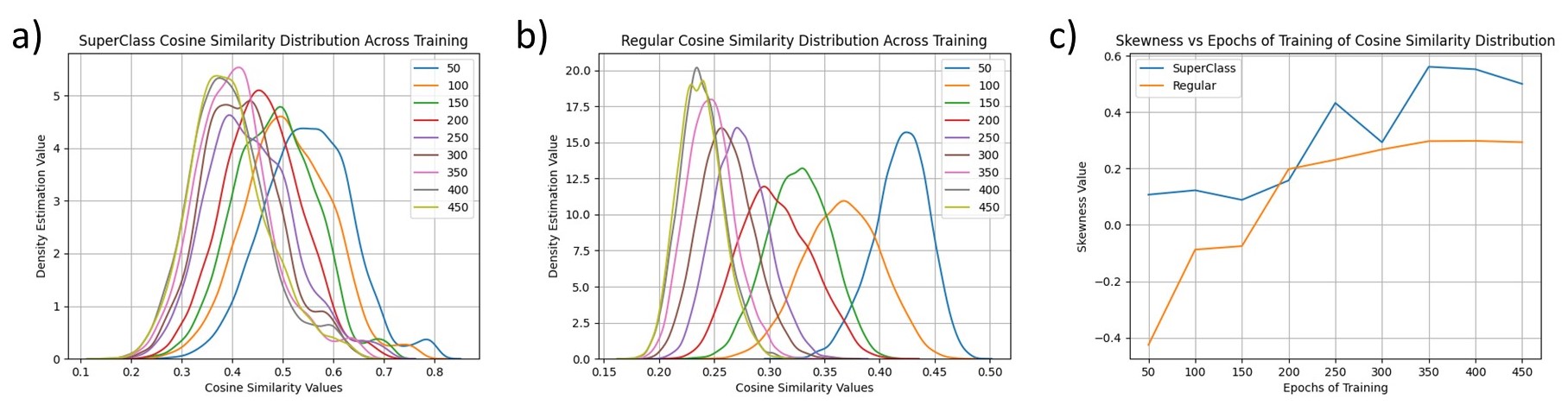}
\caption{Cosine similarity analysis from~\cite{kokilepersaud2026information}. a) and b) are plots of the cosine similarity distribution at different epochs of training for the SuperClass samples and Regular samples respectively on the Cifar-100 test set. c) This is a plot of the skew of the cosine similarity distribution for both superclass and regular samples across training.}
\label{fig: distributions}
\end{figure*}

\subsection{Statistic for Synthetic Grouping}

A good statistic effectively organizes samples into some hierarchy without needing access to the ground truth hierarchy organization of the dataset. Additionally, this statistic should become more separable between hierarchically grouped samples and regular samples as training progresses to reflect the growing organization of the representation space. These trends are shown in Figure \ref{fig: distributions}. Figure~\ref{fig: distributions}(a) and (b) showcase the average cosine similarity distribution for samples with the same superclass label as each anchor image and differing superclass labels (that are referred to as regular samples). These distributions are computed at every 50 epochs of training for the NNCLR SSL technique~\citep{dwibedi2021little}. On average the distributions of cosine similarity for samples of the superclass are skewed towards higher values than that of regular samples in Figure \ref{fig: distributions}(a). Additionally, the right hand tails of the superclass distributions reach values that are separable from that of the cosine distributions of regular samples found in Figure \ref{fig: distributions}(b). This is further evidenced in Figure \ref{fig: distributions}(c) where the superclass cosine similarity distributions exhibit greater skew towards larger values as training progresses. This illustrates that sampling from the right hand tails of the cosine similarity distributions can effectively identify samples that belong to the same hierarchical grouping as the anchor image. Hence, cosine similarity is a good statistic for automated grouping of superclasses.

\begin{figure*}[ht]
\centering
\includegraphics[scale = .25]{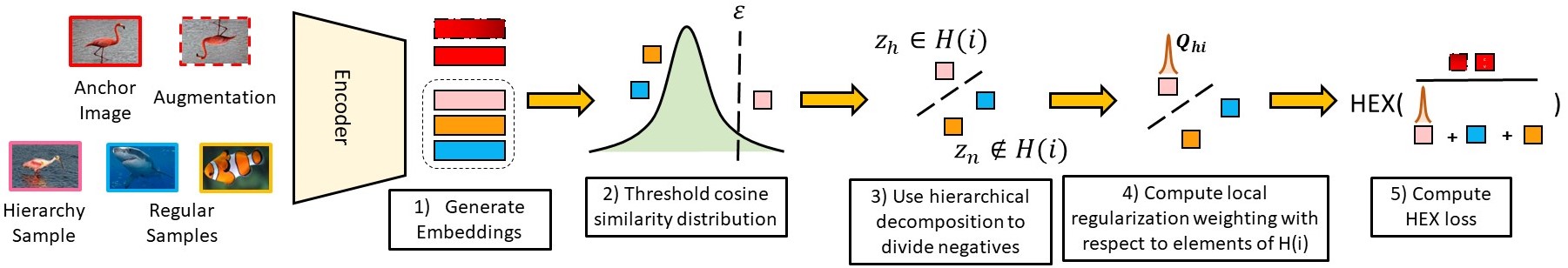}
\caption{\texttt{HEX} loss computation from~\cite{kokilepersaud2025hex}. Embeddings are divided by a cosine similarity threshold $\epsilon$ into a hierarchy $H(i)$ and regular subgroup. Hierarchy samples receive additional regularization with the $Q_{hi}$ function and this construction is integrated into the \texttt{HEX} loss.}
\label{fig: method}
\end{figure*}

\subsection{Leveraging cosine similarity in \texttt{HexCL}}

\cite{kokilepersaud2025hex} leverage cosine similarity within SSL training and propose the Hierarchical Emergence Exploitation (\texttt{HEX}) loss. Figure \ref{fig: method} demonstrates \texttt{HEX} loss computation. Hierarchies are approximated by choosing an appropriate threshold $\epsilon$ with samples above this threshold being members of $h\in H(i)$ while samples below this threshold are $n\notin H(i)$. Additionally, this threshold changes during training to reflect the shifting cosine similarity distribution as well as the growing confidence that samples with higher cosine distributions will be members of the same hierarchical grouping. 

Empirically, a number of strategies maybe used to choose this threshold parameter. The first is a manual strategy, that is similar to a learning rate scheduler. This involves setting the threshold initially high and then lowering it every $N$ number of epochs by a fixed amount in a step-wise fashion.~\cite{kokilepersaud2025hex} introduce an adaptive thresholding strategy. They compute the overall cosine similarity distribution for each anchor image in a batch and find the value that corresponds to two standard deviations above the mean cosine similarity for each individual batch. This value then serves as the threshold to decompose samples into the hierarchical and regular subsets within the regularization term. 

\subsection{Hierarchy-based Training Dynamics and Dimensionality}
\label{subsec:Hex}

Section~\ref{chap:SSL} describes SSL algorithms and the need for understanding and influencing the training dynamics, typically using dimensionality. Synthetic hierarchy construction is also analyzed based on training dynamics.~\cite{kokilepersaud2025hex} make the following observation regarding robustness of hierarchically trained models:

\begin{obs}[Hierarchies and Collapse]
    Considering hierarchies during training reduces dimensional collapse. In other words, higher global dimensionality is achieved when treating local and global dimensionality individually. Algorithms that control dimensional collapse based on local and global hierarchies lead to higher downstream performance.
\end{obs}

\begin{figure}[ht!]
\centering
\includegraphics[scale = 0.45]{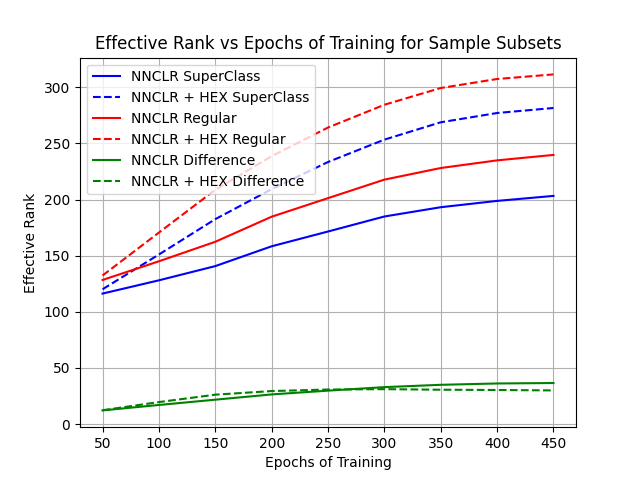}
\caption{Effective rank of 500 sample subsets that are sampled from only superclass samples and random samples across the Cifar-100 test set from a model trained with NNCLR alone and NNCLR + HEX from~\cite{kokilepersaud2025hex}.}
\label{fig: rank}
\end{figure}

The local dimensional collapse property of samples within the same superclass is shown in Figure \ref{fig: rank}. In this figure, 20 sample subsets of 500 images from CIFAR-100 for each model at different checkpoints of training are plotted. These subsets are varied based on whether all the samples are taken from the same superclass or randomly sampled globally from the test set. Each subset produces a representation matrix $R_S$ by passing the images into the model. The effective rank of this matrix is computed. This process is repeated for both the NNCLR~\citep{dwibedi2021little} SSL methodology alone, as well as NNCLR with the \texttt{HEX} regularization. 

On NNCLR alone, we see that this effective rank measure is greater for samples drawn globally from the test set compared to samples drawn from the same superclass. Additionally, the difference in this effective rank measure increases between these two curves as training progresses. This indicates that samples from the same superclass exhibits a local form of collapse that is greater than that of samples drawn globally from the test set. Additionally, the difference in the collapse of superclass samples compared to regular samples increases as training progresses. Hence, this illustrates that these samples need additional local hierarchical specific regularization in order to counter this localized collapse. When \texttt{HEX} regularization is introduced on top of NNCLR, higher collapse from superclass samples is observed compared to regular samples. However, the overall dimensionality of both spaces is significantly higher than for NNCLR alone. Additionally, the difference in dimensionality between the superclass and regular subsets initially increases, but begins to decrease as training progresses. All of this indicates that the additional \texttt{HEX} regularization is able to counter dimensional collapse at both local hierarchical and global levels, indicating higher robustness for downstream tasks.

\section{Representation Editing}
\label{subsec:representation_editing}

RLHF and DPO are global behavioral alignment methods: they optimize the model over a broad distribution of prompts so that its responses better match human or AI preferences. These methods therefore aim to change the model's general response distribution, including properties such as helpfulness, harmlessness, truthfulness, and instruction following.

Representation editing is more local. Rather than optimizing broad preference behavior, it attempts to modify a specific internal feature, or behavior while preserving the rest of the model. For example, ROME identifies mid-layer feed-forward modules that mediate factual associations and applies a rank-one weight update to change a specific fact~\citep{meng2022locating}, while MEMIT extends this idea to many factual edits~\citep{meng2022mass}. Activation-level methods instead steer the model at inference time by adding behavior-specific vectors to hidden states~\citep{turner2023steering, rimsky2024steering}, and representation finetuning learns low-rank interventions on hidden representations while freezing the base model~\citep{wu2024reft}. Thus, representation editing can serve as a targeted patching or steering mechanism after alignment, but it does not generally replace RLHF or DPO. It is most appropriate for localized corrections, temporary controls, or mechanistically motivated interventions, whereas RLHF and DPO remain better suited for broad preference alignment. Moreover, repeated or poorly localized edits can introduce side effects, interference, or forgetting, so edited models must be evaluated for efficacy, specificity, generalization, and preservation of unrelated capabilities.

\subsection{Representation Editing in Language Models}
\label{subsec:language representation editing}
Given a pretrained model $f^{SSL}(\cdot)$, an edit specifies a desired behavioral change on an edit example or edit set \(\mathcal{E}=\{(x_i^{e},y_i^{e})\}\). The edited model \(h_{\theta'}\) should satisfy the new behavior on the edited cases,
\[
    h_{\theta'}(x_i^{e}) \approx y_i^{e},
\]
while preserving the original behavior on unrelated inputs,
\[
    h_{\theta'}(x) \approx h_{\theta}(x),
    \qquad x \notin \mathrm{scope}(\mathcal{E}).
\]
This locality requirement distinguishes representation editing from ordinary fine-tuning, which can improve the target behavior but may also introduce broad side effects. Early factual editing work showed that factual associations in GPT-style models can be localized to mid-layer feed-forward modules and updated
using Rank-One Model Editing (ROME)~\citep{meng2022locating}. Subsequent methods extended this idea in different directions: MEND learns small auxiliary networks that transform gradients into fast local edits~\citep{mitchell2021fast}, SERAC
stores edits in an explicit memory and applies them through a retrieval-augmented counterfactual model~\citep{mitchell2022memory}, and MEMIT scales direct memory
editing to thousands of factual associations by distributing updates across multiple transformer layers~\citep{meng2022mass}. In this line of work, a successful edit is usually evaluated through efficacy or reliability on the edited fact, generalization to equivalent phrasings, specificity or locality on
unrelated inputs, and preservation of fluency or general capability~\citep{wang2024knowledge}.

A second branch of representation editing moves from permanent weight updates to activation-level or representation-space interventions. This perspective treats the hidden representation space as an editable interface: if semantic attributes
such as truthfulness, sentiment, toxicity, refusal, or hallucination tendency are encoded in identifiable directions or subspaces, then model behavior can be steered by modifying those directions during inference. Representation engineering formalizes this view by focusing on population-level representations rather than individual neurons or circuits, using probes and interventions to monitor and manipulate high-level model states \citep{zou2023representation}. Activation engineering methods such as Activation Addition compute steering
vectors from contrastive prompt pairs and add them to intermediate activations during the forward pass~\citep{turner2023steering}. Similarly, Contrastive
Activation Addition constructs behavior-specific steering vectors, such as factual versus hallucinatory response directions, and applies them at inference to control model behavior~\citep{rimsky2024steering}. Representation Finetuning
(ReFT) makes this idea trainable by freezing the base model and learning low-rank interventions on hidden representations, providing a parameter-efficient alternative to weight-based adaptation~\citep{wu2024reft}. From a robustness
perspective, representation editing is attractive because it provides targeted post-hoc mechanisms for correcting outdated facts, mitigating hallucinations, reducing unwanted biases, or adapting behavior under deployment shifts without
requiring full retraining. However, the same locality that makes editing useful also makes it difficult to validate: edits may fail to compose, generalize to the wrong inputs, interfere with nearby concepts, degrade general capabilities,
or introduce new safety risks. Consequently, representation editing should be evaluated not only by whether the edited behavior changes, but also by whether the change is causally faithful, localized, stable under perturbation, and
robust across paraphrases, contexts, and distribution shifts.

\subsection{Representation Editing in Vision Models}
\label{subsec:vision representation editing}

Vision-related representation editing is still in its infancy relative to language-model editing. In language models, representation editing is often framed as a targeted modification of stored factual associations. In vision, the corresponding problem is less standardized because visual behavior depends on spatial layout, object identity, texture, lighting, geometry, temporal consistency, and physical interactions. As a result, much of the early vision literature studies editable \emph{visual representations} rather than direct factual memory edits. In generative models, this includes identifying human-interpretable units, directions, or subspaces that control visual attributes. For example, GAN Dissection analyzes internal units of GANs and relates them to object- and scene-level concepts, while model rewriting directly modifies rules inside a pretrained GAN to add, remove, or alter visual concepts~\citep{bau2018gan, bau2020rewriting}. Latent-space editing methods such as InterFaceGAN and GANSpace show that semantic image attributes can often be controlled by moving along directions in the latent or activation space~\citep{shen2020interpreting, harkonen2020ganspace}. Subsequent work connects these controls to language supervision, as in StyleCLIP, which uses CLIP to guide text-driven edits in StyleGAN's latent space~\citep{patashnik2021styleclip}. Diffusion models extend this trend by treating the denoising trajectory, text embeddings, and attention maps as editable representations. Prompt-to-Prompt edits cross-attention maps to preserve image structure while changing prompt-specified content, Null-Text Inversion modifies the unconditional embedding to enable high-fidelity editing of real images, DiffEdit automatically localizes regions requiring semantic change, and Pix2Pix-Zero discovers edit directions in text-embedding space while preserving image structure~\citep{hertz2022prompt, mokady2023null, couairon2022diffedit, parmar2023zero}. More recent work on editing vision transformers locates sparse parameter
subsets responsible for subpopulation failures and fine-tunes only those parameters, making the reliability-locality tradeoff explicit for image classifiers \citep{yang2024learning}. Related diffusion-model editing methods also modify model weights to erase, ablate, or debias visual concepts, rather than merely steering outputs at inference time~\citep{gandikota2023erasing, kumari2023ablating, gandikota2024unified}.

Video representation editing is an even newer branch because edits must remain spatially plausible, temporally coherent, and physically consistent across frames. Early text-driven video editing methods adapt image-diffusion representations to videos using attention tuning, inversion, or attention
fusion, as in Tune-A-Video~\citep{wu2023tune} and FateZero~\citep{qi2023fatezero}. A second line of work focuses on object removal and scene decomposition, where editing requires changing not only the pixels occupied by an object but also the visual effects induced by that object. ObjectDrop frames object removal and insertion as a counterfactual editing problem: the model should generate the scene as it would have appeared had the object been absent or present, including associated shadows, reflections, and occlusions~\citep{winter2024objectdrop}. Generative Omnimatte
extends this idea to layered video decomposition by separating objects from their associated effects, enabling edits to semantically meaningful video layers~\citep{lee2025generative}. Netflix's VOID model pushes this direction further by targeting \emph{Video Object and Interaction Deletion}: rather than only inpainting the removed object's region, VOID uses counterfactual video data and a vision-language mask reasoner to identify scene regions affected by the removed object, then guides a video diffusion
model to synthesize physically plausible downstream changes~\citep{motamed2026void}. From a robustness perspective, these methods are important because they provide mechanisms for correcting visual failure modes after pretraining: removing unsafe or copyrighted visual concepts, reducing spurious visual correlations, editing object-level behaviors, or adapting a
model to new deployment requirements without full retraining. However, vision representation editing remains difficult to evaluate. A successful edit should satisfy efficacy on the intended change, locality on unrelated visual content,
semantic preservation of the unedited scene, temporal consistency in videos, and physical plausibility when objects interact with the environment. These criteria make vision editing a natural bridge between representation learning, causal reasoning, generative modeling, and robustness under distribution shift.


\section{Representation Editing after Supervised Fine-Tuning}
\label{sec:representation_editing_after_sft}

Representation editing provides an aposteriori mechanism for modifying a trained
model's behavior by intervening on its learned representation space, task head,
or a small subset of internal parameters. In the setting considered here, a
self-supervised encoder \(f^{\mathrm{SSL}}_{\theta}\) is first trained on an
unlabeled pretext objective. A task-specific head is then trained by supervised
fine-tuning (SFT). For concreteness, we assume that the downstream head is a
linear probe
\[
    g_w(r)
    =
    Wr + b,
    \qquad
    r = f^{\mathrm{SSL}}_{\theta}(x) \in \mathbb{R}^{d},
\]
where \(g_w(r)\in \mathbb{R}^{K}\) denotes the class logits for a \(K\)-class
task. The supervised model is therefore
\[
    h_{\theta,w}(x)
    =
    g_w\bigl(f^{\mathrm{SSL}}_{\theta}(x)\bigr).
\]
After SFT, representation editing asks whether a targeted change can be made to
the model while preserving its behavior on unrelated inputs. This differs from
ordinary fine-tuning, which typically optimizes average task loss over a new
dataset and may alter the model globally. Representation editing instead
optimizes for \emph{efficacy} on the edited cases, \emph{locality} on unrelated
cases, and \emph{generalization} to semantically related variants of the edited
cases.

Let
\[
    \mathcal{E}
    =
    \{(x_i^{e}, y_i^{e,*})\}_{i=1}^{n_e}
\]
denote an edit set specifying the desired post-edit behavior, and let
\[
    \mathcal{P}
    =
    \{x_j^{p}\}_{j=1}^{n_p}
\]
denote a preservation set on which the edited model should remain close to the
original SFT model. If \(T_{\eta}:\mathbb{R}^{d}\to\mathbb{R}^{d}\) is an edit
map applied to the SSL representation, the edited predictor is
\[
    h_{\theta,w,\eta}^{\mathrm{edit}}(x)
    =
    g_w
    \left(
        T_{\eta}
        \bigl(
            f^{\mathrm{SSL}}_{\theta}(x)
        \bigr)
    \right).
\]
A generic representation-editing objective is
\[
    \min_{\eta}
    \;
    \underbrace{
    \sum_{(x_i^{e},y_i^{e,*})\in\mathcal{E}}
    \ell
    \left(
        h_{\theta,w,\eta}^{\mathrm{edit}}(x_i^{e}),
        y_i^{e,*}
    \right)
    }_{\text{edit efficacy}}
    +
    \lambda
    \underbrace{
    \sum_{x_j^{p}\in\mathcal{P}}
    D
    \left(
        h_{\theta,w,\eta}^{\mathrm{edit}}(x_j^{p}),
        h_{\theta,w}(x_j^{p})
    \right)
    }_{\text{locality / preservation}}
    +
    \gamma
    \underbrace{
    \Omega(\eta)
    }_{\text{edit regularization}},
\]
where \(D\) may be a logit-distance, a representation-distance, or a
KL-divergence between the original and edited predictive distributions.

\subsection{Represenattion Editing in Vision Applications}
\label{subsec:vision_editing_applications}

Vision-related representation editing is less mature than language-model
editing because visual behavior is tied to spatial structure, object geometry,
illumination, texture, camera motion, occlusion, and temporal dynamics.
Nevertheless, several families of applications have emerged.

\paragraph{Image inpainting and localized image editing.}
In image inpainting, the goal is to replace a masked region while preserving the
unmasked content. Classical inpainting fills missing pixels, while modern
diffusion-based inpainting conditions on a mask, an input image, and often a
text prompt. In this setting, the edited representation may be a latent
diffusion state, a cross-attention map, a mask-conditioned visual feature map,
or an intermediate decoder activation. Text-guided image editing methods such
as InstructPix2Pix, Imagen Editor, Prompt-to-Prompt, Null-Text Inversion, and
DiffEdit demonstrate that meaningful edits can be produced by intervening on
conditioning representations, attention maps, or inversion variables
\citep{mokady2023null, hertz2022prompt, couairon2022diffedit}.

\paragraph{Counterfactual object removal and insertion.}
A harder setting is counterfactual editing, where the model should synthesize
what the scene would have looked like under an intervention. Object removal is
not merely a matter of filling in the object mask: the object may cast shadows,
create reflections, occlude background content, support another object, or cause
downstream physical motion. ObjectDrop frames image object removal and insertion
as a counterfactual problem by collecting paired scenes before and after object
removal and using these pairs to train diffusion models that remove both the
object and its visual effects~\citep{winter2024objectdrop}. This makes
counterfactual editing a representation-editing problem at the scene level: the
model must edit the latent scene representation, not only the pixels in the
object mask.

\paragraph{Video object deletion and interaction editing.}
Video editing adds the requirement that edits remain temporally coherent and
physically plausible across frames. Video object removal must preserve
background content, stabilize object identity, maintain motion consistency, and
alter downstream interactions when the removed object affected the rest of the
scene. Generative Omnimatte decomposes videos into object layers and associated
effects such as shadows and reflections, enabling edits to semantically
meaningful video layers~\citep{lee2025generative}. VOID extends this
direction by targeting video object and interaction deletion: the model removes
an object and also synthesizes the counterfactual physical consequences of its
absence~\citep{motamed2026void}. Such methods can be interpreted as editing
spatiotemporal representations of scenes, object effects, and physical
interactions.

\paragraph{Post-hoc correction of discriminative vision models.}
Representation editing is also useful for discriminative vision tasks such as
classification, detection, medical diagnosis, and quality assessment. A
self-supervised representation may encode a spurious feature, such as a scanner
artifact, background texture, camera sensor, demographic shortcut, or
environment-specific cue. After SFT, representation editing can remove or
attenuate this feature, shift representations toward a desired subpopulation,
or modify only a small set of parameters responsible for a failure mode.
Recent work on editing vision transformers explicitly studies the problem of
correcting predictive failures of pretrained ViTs under subpopulation shifts
while preserving unrelated behavior~\citep{yang2024learning}.

\subsection{Datasets and Benchmarks}
\label{subsec:vision_editing_datasets}

Training and evaluating visual representation editing requires datasets that specify both the desired edit and the content that should remain unchanged. Depending on the task, supervision may come from masks, paired before/after images, counterfactual videos, text instructions, object labels, or subpopulation annotations. 

\begin{itemize}
    \item Places2 and Paris StreetView for scene inpainting and natural-scene completion. Useful for training or evaluating mask-conditioned image inpainting models and preservation of scene-level structure~\citep{zhou2016places, pathak2016context}. 
    \item CelebA-HQ and FFHQ for face editing, face inpainting, attribute editing. Useful for controlled studies of semantic directions, identity preservation, and localized attribute edits in face representations~\citep{karras2017progressive, karras2019style}. 
    \item InstructPix2Pix for instruction-guided image editing. Provides paired examples of input image, editing instruction, and edited output generated using pretrained language and image models~\citep{brooks2023instructpix2pix}.
    \item MagicBrush for instruction-guided real-image editing. Provides manually annotated source--instruction--target triplets, including single-turn, multi-turn, mask-provided, and mask-free editing~\citep{zhang2023magicbrush}.  
    \item Emu Edit benchmark for instruction-based image editing and multitask editing. Includes multiple editing operations and is useful for evaluating whether a model follows edit instructions while preserving unrelated image content~\citep{sheynin2024emu}. 
    \item ObjectDrop for counterfactual image object removal and insertion. Provides paired object-present and object-removed scenes for learning edits that remove objects and their physical effects, such as shadows and reflections~\citep{winter2024objectdrop}. 
    \item Generative Omnimatte data for layered video decomposition. Useful for evaluating whether object layers and associated effects, such as shadows and reflections, can be separated and edited~\citep{lee2025generative}. 
    \item Kubric, HUMOTO, VOID counterfactual data for synthetic and human-object counterfactual video editing. Useful for physically grounded video editing where removing an object changes downstream interactions and trajectories~\citep{greff2022kubric, lu2025humoto, motamed2026void}. 
    \item ImageNet-R, ImageNet-Sketch, ObjectNet, BREEDS, SubpopBench for subpopulation and distribution-shift evaluation. Useful for discriminative representation editing, especially when the edit aims to correct underrepresented subgroups or failure modes while preserving global accuracy~\citep{hendrycks2021many, yang2023change}. 

\end{itemize}

\subsection{Mechanisms for Editing an SSL Representation after SFT}
\label{subsec:editing_mechanisms_ssl}

We now describe five mechanisms for editing a model after supervised fine-tuning. Throughout, let
\[
    r = f_{\theta}^{\mathrm{SSL}}(x)
\]
be the SSL representation, and let
\[
    g_w(r) = Wr+b
\]
be the SFT-trained linear probe. The original predictive distribution is
\[
    p_0(y\mid x)
    =
    \mathrm{softmax}
    \left(
        g_w(f_{\theta}^{\mathrm{SSL}}(x))
    \right).
\]
An edited model produces
\[
    p_{\mathrm{edit}}(y\mid x)
    =
    \mathrm{softmax}
    \left(
        g_w(T_{\eta}(f_{\theta}^{\mathrm{SSL}}(x)))
    \right),
\]
unless the edit is implemented directly as a weight update or memory update.

\subsubsection{Mechanism 1: Steering-vector edits}
\label{subsubsec:steering_vector_edits}

The simplest representation edit is an additive steering-vector intervention. Suppose we have examples that express the desired attribute or behavior,
\[
    \mathcal{D}^{+} = \{x_i^{+}\}_{i=1}^{n_+},
\]
and examples that express the undesired or baseline behavior,
\[
    \mathcal{D}^{-} = \{x_i^{-}\}_{i=1}^{n_-}.
\]
Compute the mean SSL representations
\[
    \mu^{+}
    =
    \frac{1}{n_+}
    \sum_{i=1}^{n_+}
    f_{\theta}^{\mathrm{SSL}}(x_i^{+}),
    \qquad
    \mu^{-}
    =
    \frac{1}{n_-}
    \sum_{i=1}^{n_-}
    f_{\theta}^{\mathrm{SSL}}(x_i^{-}),
\]
and define the steering direction
\[
    v = \mu^{+} - \mu^{-}.
\]
The edited representation is
\[
    T_{\alpha,v}(r)
    =
    r + \alpha v,
\]
where \(\alpha\in\mathbb{R}\) controls edit strength. The edited logits are
\[
    g_w(T_{\alpha,v}(r))
    =
    W(r+\alpha v)+b
    =
    Wr+b+\alpha Wv.
\]
Thus, for a purely linear head, a constant steering vector acts as a constant logit shift. This can be useful for calibration or class-prior correction, but it is limited because the same logit offset is applied to every input.

A more expressive variant uses input-dependent gating:
\[
    T_{\alpha,v,a}(r)
    =
    r + \alpha s_a(r)v,
    \qquad
    s_a(r)
    =
    \sigma(a^\top r + c),
\]
where \(s_a(r)\in[0,1]\) activates the edit only when the representation appears to belong to the edited region of the representation space. This form is useful when the edit should apply only to a subpopulation, such as a rare object pose, sensor condition, or counterfactual attribute.

\subsubsection{Mechanism 2: Projection and subspace-removal edits}
\label{subsubsec:projection_edits}

A projection edit removes a nuisance direction or nuisance subspace from the representation. Suppose a unit vector \(u\in\mathbb{R}^{d}\) encodes an undesired factor, such as a scanner artifact, background shortcut, or protected attribute proxy. The edited representation is
\[
    T_u(r)
    =
    r - uu^\top r
    =
    (I - uu^\top)r.
\]
For a \(k\)-dimensional nuisance subspace with orthonormal basis
\[
    U = [u_1,\ldots,u_k]\in\mathbb{R}^{d\times k},
    \qquad
    U^\top U = I_k,
\]
the projection edit is
\[
    T_U(r)
    =
    (I-UU^\top)r.
\]
The resulting logits are
\[
    g_w(T_U(r))
    =
    W(I-UU^\top)r+b.
\]

The nuisance subspace \(U\) can be estimated in several ways. One can train a linear probe to predict the nuisance variable from \(r\), use the probe weights as nuisance directions, compute the principal components of domain differences, or use contrastive pairs \((x_i,x_i')\) that differ primarily in the nuisance factor:
\[
    U
    \approx
    \mathrm{PCA}
    \left(
        \left\{
            f_{\theta}^{\mathrm{SSL}}(x_i)
            -
            f_{\theta}^{\mathrm{SSL}}(x_i')
        \right\}_{i=1}^{n}
    \right).
\]
Projection edits are attractive because they are simple and often interpretable. Their main limitation is that useful task information may be entangled with the removed subspace. In that case, the edit can improve robustness to a spurious factor while also reducing task accuracy.

\subsubsection{Mechanism 3: Learned representation interventions}
\label{subsubsec:learned_representation_interventions}

Instead of choosing a fixed direction or subspace, one can learn a small intervention \(T_{\eta}\) while freezing the SSL encoder and the task head. A common parameterization is a low-rank residual edit:
\[
    T_{A,B}(r)
    =
    r + AB^\top r,
    \qquad
    A,B\in\mathbb{R}^{d\times k},
    \qquad
    k\ll d.
\]
Equivalently, one can center the edit around a reference representation \(c\):
\[
    T_{A,B,c}(r)
    =
    r + AB^\top(r-c).
\]
A nonlinear adapter gives a more expressive edit:
\[
    T_{\eta}(r)
    =
    r + A \sigma(B^\top r + c),
\]
where \(B^\top r\) compresses the representation into a low-dimensional edit space and \(A\) maps the edit back to the original representation dimension.

The edit parameters are learned by
\[
    \min_{\eta}
    \;
    \sum_{(x_i^{e},y_i^{e,*})\in\mathcal{E}}
    \ell
    \left(
        g_w
        \left(
            T_{\eta}
            \bigl(
                f_{\theta}^{\mathrm{SSL}}(x_i^{e})
            \bigr)
        \right),
        y_i^{e,*}
    \right)
    +
    \lambda
    \sum_{x_j^{p}\in\mathcal{P}}
    D_{\mathrm{KL}}
    \left(
        p_0(\cdot\mid x_j^{p})
        \,\Vert\,
        p_{\eta}(\cdot\mid x_j^{p})
    \right)
    +
    \gamma \|\eta\|_2^2.
\]
This mechanism is the most direct analogue of representation fine-tuning: the base encoder and task head are preserved, while a small representation-level module absorbs the edit. At deployment, the edit module remains part of the model:
\[
    x
    \mapsto
    f_{\theta}^{\mathrm{SSL}}(x)
    \mapsto
    T_{\eta}(r)
    \mapsto
    g_w(T_{\eta}(r)).
\]

The intervention can also be applied at an intermediate encoder layer. If \(h_{\ell}(x)\) denotes the activation at layer \(\ell\), and
\(f_{\theta,>\ell}^{\mathrm{SSL}}\) denotes the remainder of the encoder, then
\[
    h_{\theta,\eta}^{\mathrm{edit}}(x)
    =
    g_w
    \left(
        f_{\theta,>\ell}^{\mathrm{SSL}}
        \left(
            T_{\eta}(h_{\ell}(x))
        \right)
    \right).
\]
Intermediate-layer editing is often more expressive than final-embedding editing because it can alter the representation before later layers compress it into the final SSL feature.

\subsubsection{Mechanism 4: Local model editing by constrained weight update}
\label{subsubsec:local_weight_editing}

A representation edit can also be implemented as a small weight update. Let \(\theta\) denote the SSL encoder parameters and \(w=(W,b)\) denote the linear probe parameters. A local model edit updates only a selected subset of parameters. If \(M\) is a binary mask over parameters, then
\[
    \theta'
    =
    \theta + M\odot \Delta \theta.
\]
The edit is obtained by
\[
    \min_{\Delta\theta}
    \;
    \mathcal{L}_{\mathrm{edit}}
    \left(
        \theta + M\odot\Delta\theta,
        w
    \right)
    +
    \lambda
    \mathcal{L}_{\mathrm{preserve}}
    \left(
        \theta + M\odot\Delta\theta,
        \theta
    \right)
    +
    \gamma
    \|M\odot\Delta\theta\|_2^2.
\]
This is useful when the edit should be permanent and should not require an explicit adapter at deployment. Recent vision-transformer editing work follows a locate-then-edit strategy: identify a sparse subset of parameters responsible for a failure mode, then update only those parameters to correct the failure while controlling locality \citep{yang2024learning}.

For a linear probe, there is also a closed-form local edit to the head. Suppose we want a single representation \(r_e=f_{\theta}^{\mathrm{SSL}}(x_e)\) to map to a desired logit vector \(z_e^{*}\). The original logit is
\[
    z_e = Wr_e+b.
\]
We can solve
\[
    \min_{\Delta W}
    \|\Delta W\|_F^2
    \qquad
    \text{s.t.}
    \qquad
    (W+\Delta W)r_e+b=z_e^{*}.
\]
The minimum-norm solution is
\[
    \Delta W
    =
    \frac{(z_e^{*}-z_e)r_e^\top}{\|r_e\|_2^2}.
\]
For multiple edits, let
\[
    R_E = [r_1^{e},\ldots,r_{n_e}^{e}]
    \in \mathbb{R}^{d\times n_e},
\]
and let
\[
    Z_E^{*} = [z_1^{e,*},\ldots,z_{n_e}^{e,*}]
    \in \mathbb{R}^{K\times n_e}.
\]
A ridge-regularized head edit is
\[
    \Delta W
    =
    \left(
        Z_E^{*} - WR_E - b\mathbf{1}^\top
    \right)
    R_E^\top
    \left(
        R_E R_E^\top + \rho I
    \right)^{-1}.
\]
This edits the task boundary without changing the SSL encoder. It is efficient, but it is limited to changes expressible by the linear decision boundary.

\subsubsection{Mechanism 5: Prototype, memory, and support-set editing}
\label{subsubsec:prototype_memory_editing}

SSL representations are often used with prototype, nearest-neighbor, kernel, or Gaussian-process heads. In these cases, editing can be performed by modifying the support set rather than modifying the encoder. For a prototype classifier, define class prototypes
\[
    c_k
    =
    \frac{1}{|\mathcal{D}_k|}
    \sum_{(x_i,y_i)\in \mathcal{D}_k}
    f_{\theta}^{\mathrm{SSL}}(x_i),
    \qquad
    k=1,\ldots,K.
\]
A prototype classifier can be written as
\[
    g_{\mathrm{proto}}(r)_k
    =
    -\frac{1}{\tau}
    \|r-c_k\|_2^2
    +
    \pi_k,
\]
where \(\tau\) is a temperature and \(\pi_k\) is a class prior or calibration bias. If an edit set provides new evidence for class \(k\), the prototype can be updated by
\[
    c_k'
    =
    (1-\rho)c_k
    +
    \rho
    \bar{r}_k^{\mathrm{edit}},
    \qquad
    \bar{r}_k^{\mathrm{edit}}
    =
    \frac{1}{|\mathcal{E}_k|}
    \sum_{(x_i^{e},y_i^{e,*})\in\mathcal{E}_k}
    f_{\theta}^{\mathrm{SSL}}(x_i^{e}).
\]
The updated head then predicts using \(c_k'\) instead of \(c_k\).

A memory-based edit stores edited examples directly. Let
\[
    \mathcal{M}
    =
    \{(r_m,y_m)\}_{m=1}^{M}
\]
be an edited memory. Define similarity weights
\[
    \omega_m(r)
    =
    \frac{
        \exp(-\|r-r_m\|_2^2/\tau)
    }{
        \sum_{\ell=1}^{M}
        \exp(-\|r-r_{\ell}\|_2^2/\tau)
    }.
\]
A memory-corrected predictor can combine the original linear probe with the memory prediction:
\[
    p_{\mathrm{edit}}(y\mid x)
    =
    (1-\beta)
    \mathrm{softmax}(Wr+b)_y
    +
    \beta
    \sum_{m=1}^{M}
    \omega_m(r)
    \mathbf{1}[y_m=y],
    \qquad
    r=f_{\theta}^{\mathrm{SSL}}(x).
\]
This is useful when the desired edit is local and example-based. It also extends naturally to Gaussian-process heads by adding edited inducing points or updating the GP posterior with new support examples. Prototype and memory edits are often practical for SSL pipelines because they leave the encoder unchanged, are easy to audit, and can be rolled back by deleting or reweighting memory entries.

\subsection{Case Study: VOID for Video Object and Interaction Deletion}
\label{subsec:void_case_study}

VOID is a representative example of vision representation editing in a generative video setting \citep{motamed2026void}. Unlike a discriminative SSL model with a linear probe, VOID operates on spatiotemporal latent representations inside a video diffusion model. However, the conceptual structure is similar: an input representation is modified so that a targeted behavior changes, while unrelated scene content is preserved.

Let
\[
    V = \{x_t\}_{t=1}^{T}
\]
denote an input video. The user identifies a primary object to remove. VOID then constructs a structured conditioning mask, called a quadmask,
\[
    Q \in \{0,63,127,255\}^{T\times H\times W},
\]
whose values distinguish the primary object, overlap between primary and affected regions, affected regions, and background. The affected regions are important: they correspond to objects or scene parts whose behavior should change after the primary object is removed. For example, if a removed object collides with blocks, the affected region includes the blocks whose motion would change in the counterfactual video.

VOID uses a vision-language mask-reasoning pipeline to infer these affected regions. At a high level, the user-selected object is segmented, a
vision-language model reasons about what other objects are causally affected, and the resulting masks are combined into the quadmask \(Q\). The video diffusion model is then conditioned on the input video \(V\), the quadmask \(Q\), and a background prompt \(c_{\mathrm{bg}}\) describing what should remain after removal:
\[
    \hat{V}^{\mathrm{cf}}
    =
    \mathcal{D}_{\Theta}
    \left(
        V,
        Q,
        c_{\mathrm{bg}},
        \epsilon
    \right),
\]
where \(\hat{V}^{\mathrm{cf}}\) is the generated counterfactual video and \(\epsilon\) is the diffusion noise.

During training, VOID uses paired counterfactual videos generated from Kubric and HUMOTO \citep{greff2022kubric, lu2025humoto}. Each training example can be written as
\[
    \left(
        V^{\mathrm{full}},
        Q,
        V^{\mathrm{removed}}
    \right),
\]
where \(V^{\mathrm{full}}\) is the original video containing the object, \(Q\) is the quadmask, and \(V^{\mathrm{removed}}\) is the counterfactual video in which the object and its induced interactions have been removed. If \(z_t\) denotes a noised latent representation at diffusion timestep \(t\), a standard diffusion training objective is
\[
    \min_{\Theta}
    \;
    \mathbb{E}_{V,Q,t,\epsilon}
    \left[
        \left\|
            \epsilon
            -
            \epsilon_{\Theta}
            \left(
                z_t,
                t,
                V^{\mathrm{full}},
                Q,
                c_{\mathrm{bg}}
            \right)
        \right\|_2^2
    \right].
\]
The model therefore learns not only to inpaint the primary object region, but also to rewrite the latent scene dynamics in the affected regions.

VOID also includes a second refinement pass for temporal consistency. The first pass generates an initial counterfactual video
\[
    \hat{V}^{(1)}
    =
    \mathcal{D}_{\Theta_1}
    \left(
        V,
        Q,
        c_{\mathrm{bg}},
        \epsilon
    \right).
\]
When the first pass exhibits object morphing or temporal instability, a second model uses flow-warped noise derived from the first pass. If
\(\mathcal{W}(\cdot;F_{t-1\to t})\) denotes warping by optical flow from frame \(t-1\) to frame \(t\), then a simplified form of the warped-noise
initialization is
\[
    \tilde{z}_t
    =
    \mathcal{W}
    \left(
        z_{t-1},
        F_{t-1\to t}
    \right),
\]
and the second-pass noise can be written as a blend
\[
    z_t^{(2)}
    =
    (1-\beta)\epsilon_t
    +
    \beta \tilde{z}_t.
\]
The refined output is then
\[
    \hat{V}^{(2)}
    =
    \mathcal{D}_{\Theta_2}
    \left(
        V,
        Q,
        c_{\mathrm{bg}},
        z^{(2)}
    \right).
\]
This second pass can be interpreted as an additional representation edit in the spatiotemporal latent trajectory: the generated dynamics from pass one guide the latent initialization of pass two, improving temporal coherence while preserving the intended counterfactual edit.

From the perspective of representation editing, VOID highlights three important lessons. First, the edit target in vision and video is often not a single feature direction but a structured scene representation involving objects, masks, motion, and causal interactions. Second, locality must be evaluated spatially and temporally: the removed object and its effects should change, but unaffected background content should remain stable. Third, physical plausibility is an additional preservation constraint. A successful counterfactual video edit must not only look realistic frame by frame; it must also depict a plausible trajectory for the scene after the intervention.

Accordingly, a useful evaluation objective for interaction-aware video editing can be decomposed as
\[
    \mathcal{J}_{\mathrm{eval}}
    =
    \alpha_1
    \mathcal{J}_{\mathrm{remove}}
    +
    \alpha_2
    \mathcal{J}_{\mathrm{preserve}}
    +
    \alpha_3
    \mathcal{J}_{\mathrm{temporal}}
    +
    \alpha_4
    \mathcal{J}_{\mathrm{physics}},
\]
where \(\mathcal{J}_{\mathrm{remove}}\) measures whether the target object and its induced effects were removed, \(\mathcal{J}_{\mathrm{preserve}}\) measures whether unrelated content was preserved, \(\mathcal{J}_{\mathrm{temporal}}\) measures frame-to-frame consistency, and \(\mathcal{J}_{\mathrm{physics}}\) measures whether the resulting scene dynamics are physically plausible. This evaluation structure mirrors the general representation-editing criteria of efficacy, locality, generalization, and preservation, but adapts them to the spatiotemporal and causal structure of video.

\chapter{\emph{Post-hoc} Robustness I: Model Red Teaming}
\label{chap:Misprediction}
Implementing a red-teaming process for foundation model development involves several steps~\citep{radanliev2024ethics}. The first step is to define the scope of the red-teaming process, which includes determining the specific objectives, constraints, and parameters. Next, a team of experts in various fields, including cybersecurity, domain-specific data science, and machine learning is assembled. Once the red team is in place, a test plan is developed to simulate possible rogue actors that disrupt the functionality of the foundation model in a deployed environment. This involves designing robustness benchmarks, datasets, and applications. In this paper, we discuss the role of the red team under \emph{post hoc} robustness. Note that these are not theoretically defined robustness measures from section~\ref{chap:Robustness}. By showcasing good performance in these applications, a model is said to have the attributes that make it \emph{robust} across reliability, sensitivity, stability, and resilience. We formally describe \emph{post hoc} analysis and the goal of the red team, followed by the application setups, evaluation, and common techniques.

\section{\emph{Post-hoc} Analysis}
\label{sec:Applications_Misprediction}

We assume that the foundation model $f^{SSL}$ is finetuned and aligned on task and preference data to obtain a final deployable model $f(\cdot)$. Given a model $f(\cdot)$ trained to make some prediction $\mathcal{Y}$, such that $f(\cdot) \rightarrow \mathcal{X}\times \mathcal{Y}$, the goal in \emph{post-hoc} red teaming is to construct $g(\cdot)$ such that $g(f(\cdot), f(x), \mathcal{X}, x)$ provides some measure of confidence in $f(x)$. Depending on the nature of $x$, \emph{post-hoc} analysis lead to the following application settings.

\begin{itemize}
    \item \textbf{Misprediction detection:} Given $x \in \mathcal{X}$, the goal in misprediction detection is to examine whether $\text{arg max} f(x)$ is correct or incorrect. Note that the test data is in the same distribution as training domain and misprediction detection assesses the reliability of $f(\cdot)$.
    \item \textbf{Out-of-Distribution (OOD) detection:} Given a testing sample $x$, the goal in OOD detection is to determine if $x \in \mathcal{X}$ or $x \in \mathcal{X}'$ where $\mathcal{X}$ is the training distribution and $\mathcal{X}'$ is distributionally shifted from $\mathcal{X}$. In other words, OOD detection assesses whether the testing sample is part of the training distribution.
    \item \textbf{Adversarial Detection:} Given engineered and imperceptible noise $\epsilon_{f(\cdot),x}$ that is a function of the model $f(\cdot)$ and the sample $x$, adversarial detection determines whether the given sample $x'$ is corrupted with adversarial noise as $x' = x + \epsilon_{f(\cdot),x}$ for the network $f(\cdot)$. 
    \item \textbf{Anomaly Detection:} Given a sample $x \in \mathcal{X}$, anomaly detection characterizes the rarity of occurrence of $x$ based on knowledge of $\mathcal{X}$. Note that OOD is a binary classification that determines whether $x$ belongs to the training distribution or some shifted distribution while anomaly detection assesses how far from the norm is the current sample from the training distribution. Anomaly detection does not assume the existence of a new or shifted distribution. For instance if $\mathcal{X}$ is a gaussian distribution with standard deviation $\sigma$, anomaly detection flags all samples $x \in (-\infty, -\delta] \cup [\delta, \infty)$ where $\delta = 3\sigma$.  
    \item \textbf{Novelty Detection:} Given a sample $x$ with the Markov chain $\mathcal{Y} \rightarrow \mathcal{X}$ where concepts in $\mathcal{Y}$ lead to data domain $\mathcal{X}$ and a trained model $f(\cdot)$ s.t. $f \rightarrow \mathcal{X}\times\mathcal{Y}$, novelty detection determines whether the given sample $x$ is a resultant of concepts $Y \in \mathcal{Y}$ or $Y' \notin \mathcal{Y}$. For the application of classification, novelty detection is class discovery where the sample belongs to an untrained class.
    \item \textbf{Aleatoric Uncertainty Quantification:} Uncertainty Quantification (UQ) refers to a probabilistic output that showcases the confidence that a trained model has in its prediction output $f(x)$. In machine learning, UQ is studied as a function of the source of uncertainty. Aleatoric UQ refers to analyzing the training domain $\mathcal{X}$ to determine uncertainty in the outputs. As an example, the training dataset $\mathcal{D}$ is a sampled version of the full training domain $\mathcal{X}$. The inherent randomness in sampling $\mathcal{D}$ from $\mathcal{X}$ and training on $\mathcal{D}$ creates different models $f_{\mathcal{D}}(\cdot)$. Considering a specific $f_{\mathcal{D}(\cdot)}$ as $f(\cdot)$ at inference introduces an uncertainty as to the output $f(x)$ if a different sample dataset $\mathcal{D}$ were used at training. 
\end{itemize}

Depending on the nature of the data and application, $g(\cdot)$ may have access to the trained model $f(\cdot)$, the current test sample $x$, the training domain $\mathcal{X}$ and the testing dataset $\mathcal{X}_{te}$. Note that one or more of $f(\cdot), x', \mathcal{X}, \mathcal{X}_{te}$ may not be available. Consider the following scenarios in descending order of restrictions:

\begin{itemize}
    \item Building applications via API (Application Programming Interface) calls: A common practice with building AI tools is to leverage proprietary LLMs like ChatGPT by using API calls. API calls refer to client messages sent to a cloud-based server that runs software like ChatGPT. ChatGPT processes the client messages on the server and sends back metadata the output tokens. Hence, to construct $g(\cdot)$, we have no knowledge about the model parameters $f(\cdot)$, the training domain $\mathcal{X}$, the testing dataset $\mathcal{X}_{te}$. $g(\cdot)$ is constructed using the input tokens $x$ and ChatGPT's output $f(x)$ along with some metadata.
    \item Healthcare applications: Consider healthcare diagnosis applications where the the disease prediction model $f(\cdot)$'s outputs are shown to healthcare physicians to make the final diagnosis. An external computation $g(\cdot)$ will have access to the parameters of $f(\cdot)$, the model outputs $f(x')$, and the current data $x'$. However, to protect the privacy of patients, the training domain $\mathcal{X}$ is unavailable to the physicians. Hence, $g(\cdot)$ is a function of $f(\cdot), x', f(x')$.
    \item Autonomous vehicles: Consider autonomous vehicle applications where a perception model $f(\cdot)$ has access to all training domain data $\mathcal{X}$, current sample $x'$, and its own parameters $f(\cdot)$. The goal of the red team $g(\cdot)$ model is anomaly detection so as to prevent accidents. In such cases, the testing data $\mathcal{X}_{te}$ cannot be expected to contain all possible accidents since, by definition, accidents are aberrant events. Hence, $g(\cdot)$ is a function of $f(\cdot), x', \mathcal{X}$ and the goal of $g(\cdot)$ is to detect if $x'$ is within permissible limits within $\mathcal{X}$ so that $f(x)$ can be trusted without needing human intervention.
\end{itemize}

\subsection{Formalizing Red Team Analysis}

The IBP allows a system-level information-theoretic analysis of deep learning architectures by assuming encoders, decoders, and projectors as components. This is useful in the training stage where approximations of information can be optimized, given a large set of training data. \emph{Post-hoc} analysis assumes the existence of a trained model $f(\cdot)$ and a test sample $x'$, and commonly, does not assume the availability of the training distribution $\mathcal{X}$. While Shannon entropy provides information regarding the distribution $f(x')$, other information measures including mutual information from Section~\ref{chap:SSL} are hard to approximate given a single data point. In this section, we utilize the notion of capacity to analyze \emph{post hoc} applications.

A model's capacity is informally related to the model's complexity and is sometimes synonymous with it. Capacity of a trained model is defined as the number of complex patterns that the model can express. Consider a simple linear model trained on $(x_1, \cdots, x_d)$ features. A simple notion of capacity of such a model is the number of parameters in that model. Given $y = \sum_{i=1}^d w_i x_i + b$, there are $d+1$ parameters ($w_1 \dots w_d$ weights multiplying the features $x_1 \dots x_d$, and the additional bias parameter $b$). In statistical learning theory, the generalizability (reliability from Section~\ref{chap:Robustness}) of a model is inversely proportional to the number of parameters. This is because a larger model is expected to overfit the training data, leading to poor reliability on testing data~\citep{vapnik1971uniform, goodfellow2016deep}. However, recent studies from~\cite{neyshabur2014search} and~\cite{zhang2021understanding} show that over-parameterization promotes reliability. Moreover, foundation models operate with millions and billions of parameters with the explicit assumption that the testing distribution and the downstream tasks are unknown. Hence, alternative measures are required to quantify capacity of large-scale neural networks.

\begin{figure}[t]
    \centering
    \includegraphics[width=0.99\linewidth]{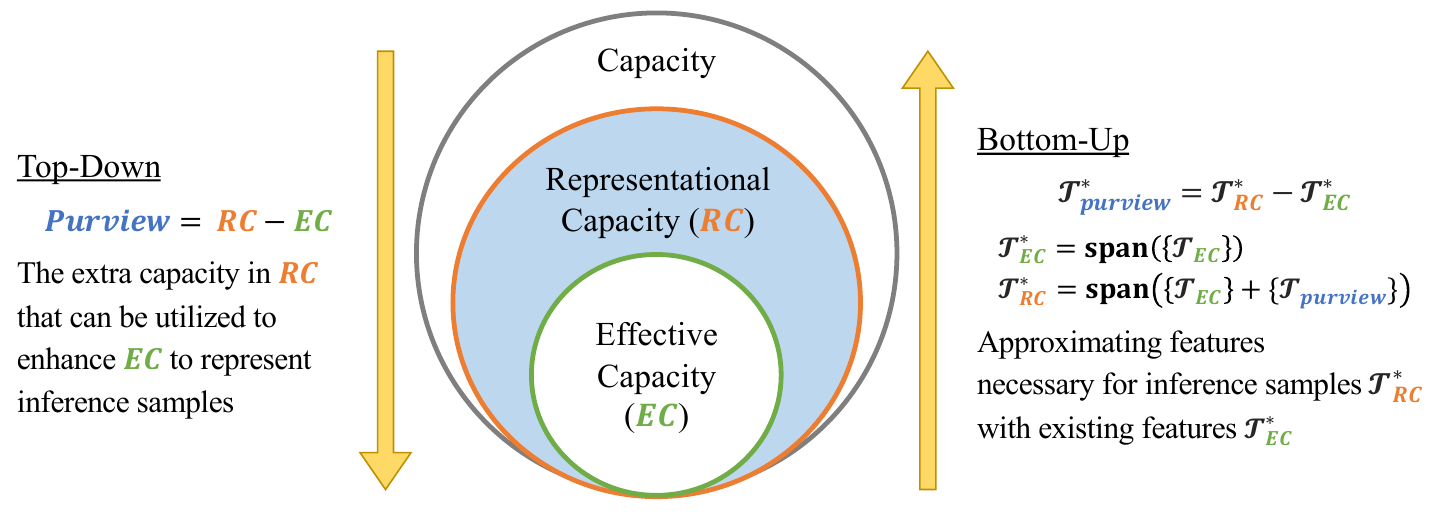}
    \caption{Figure adapted from~\cite{lee2023probing}. Definition of \textit{purview}, shown in the region highlighted in blue. A top-down \textit{purview} is established on the inclusive relationship between $RC$ and $EC$. A bottom-up \textit{purview} depends on learned features.}
    \label{fig:purview}
\end{figure}

The authors in~\cite{lee2023probing} define a relativistic concept termed neural network purview that operates between the representational and effective capacities of a trained model. Figure~\ref{fig:purview} illustrates the concept of purview. Representational capacity ($RC$) includes the types of functions that a model can learn~\citep{cybenko1989approximation, montufar2014number}. Effective capacity ($EC$) includes the functions that are learned by the model, given the constraints of training data availability and the learning algorithm used~\citep{neyshabur2014search, zhang2021understanding}. Hence, purview of the neural network are the unlearned functions within the model, unlearned due to some data and model constraints. In Figure~\ref{fig:purview}, the region in blue described by $RC - EC$ denotes the additional capacity in $RC$ that is unlearned in $EC$. Given a sample $x'$ at inference, \emph{post hoc} analysis deals with understanding the output $f(x')$. In this chapter, we describe misprediction, OOD, and adversarial detection whose goal is to adjudicate whether the testing sample $x'$ operates within the $EC$ or within the purview region of a neural network's capacity. In Chapter~\ref{chap:Explainability}, we describe the application of explainability that deals with describing features within $EC$.

A computational viewpoint of purview is understood through the data-driven bottom-up approach on the right side of Figure~\ref{fig:purview}. Consider an image classification problem with the established notations. For a network $f(\cdot)$, trained on $\mathcal{X}$, the effective dimensions~\citep{del2021effective} at some layer $l$ in $f_l(\cdot)$ is defined as the minimum number of orthogonal features to represent an equivalent pattern of covariate of $f_l(\mathcal{X})$. More strictly, let $\T$ be the set of sufficient orthogonal features learned by a given network during training,
\begin{equation}
    \T = \left\{ \T_1, \T_2, \cdots, \T_P \right\},
\end{equation}
where $P$ is the total number of such orthogonal features. Note that we replace dimensions with features in this section to be in line with the data-driven analysis. The effective rank $H(R)$ from Chapter~\ref{chap:SSL} is an approximation of this effective dimensionality. Consider an equivalent network $g(\cdot)$ trained on $\mathcal{X} + \mathcal{X}'$, i.e. the testing distribution is seen by the network $h(\cdot)$. Let $\T_{P+1}$ be a feature that is learned by $h(\cdot)$ and not $f(\cdot)$ such that for a data point $x' \in \mathcal{X}'$ at inference, $x'$ is fully explained by $\spn(\T_1,\cdots,\T_P)$ + $\spn(\T_{P+1})$. Note that $\spn(\cdot)$ assumes a linear combination of the feature vectors $\T$ and the linear assumption is made to make the formalization simpler. For any inferential data $x'$ that is unseen by $f(\cdot)$ at training, there are two broad categories of techniques that attempt to characterize $\spn(\T_1,\cdots,\T_P)$ + $\spn(\T_{P+1})$: 1) Activation-based, and 2) Gradient-based approaches.

\paragraph{Toy Example: Image Reconstruction}

\begin{figure*}[t]
    \centering
 	\includegraphics[width=0.65\linewidth]{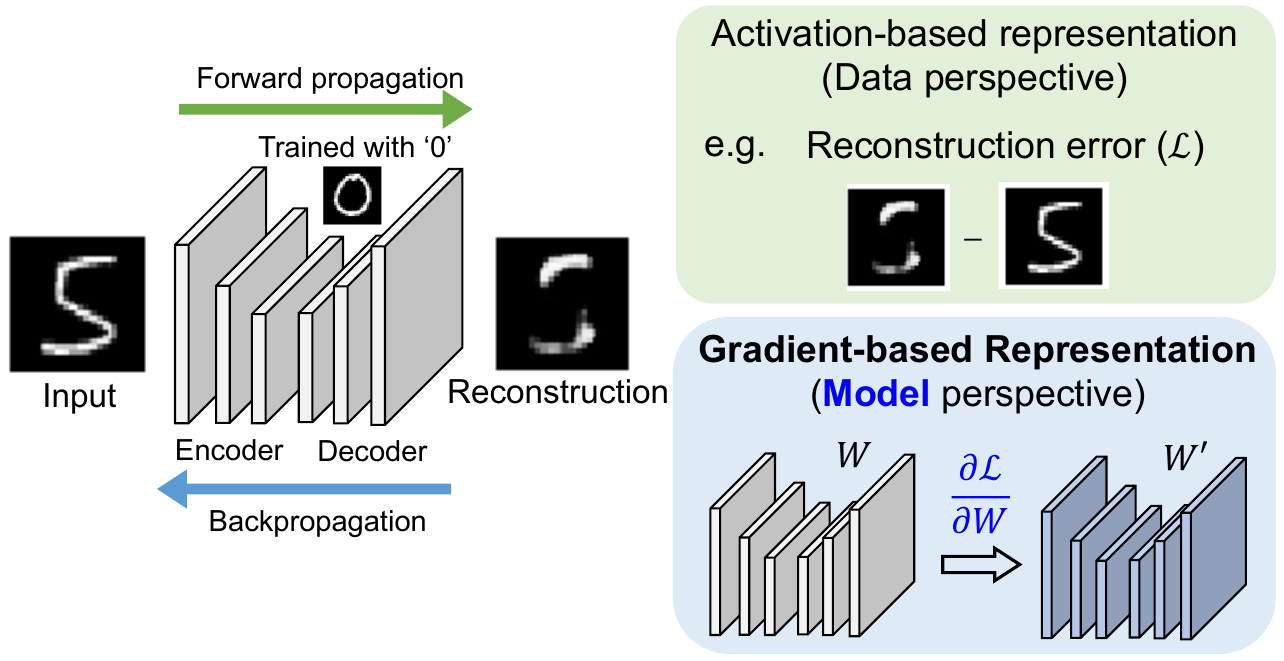}
 	
 	\caption{Figure from~\cite{kwon2020backpropagated}. Activation and gradient-based representation for anomaly detection. While activation characterizes how much of input correspond to learned information, gradients focus on model updates required by the input.}\label{fig:GradsVsActs}
 	
\end{figure*}

As a toy example, consider the simple autoencoder architecture in Figure~\ref{fig:GradsVsActs}. The goal of the autoencoder is to project the given data into a trained representation space and reconstruct it back. Assume that the autoencoder is trained to only reconstruct digit $0$ and has accurately learned to reconstruct curved edges which form its features $\T$. Note that the effective capacity is limited to projecting and reconstructing the digit $0$. During inference, the digit $5$ is provided to the autoencoder. The curved edges are reconstructed accurately but the straight edges in the middle cannot be reconstructed. A simple metric like reconstruction error characterizes the model's knowledge about the input. This is an activation-based technique that measures some distance $g(x', proj_{\T}(x'))$ based directly on the activations. Note that $proj(\cdot)$ is the projection of $x'$ onto the subspace of learned features $\T$, and $g(\cdot)$ is some external computation. A simple mean square error functions as $g(\cdot)$ for image reconstruction. More complicated image quality assessment techniques~\citep{temel2016unique} can be used for image generation and other applications.

An alternative strategy is to utilize gradient-based techniques. In Figure~\ref{fig:GradsVsActs}, gradient-based approaches quantify the updates required within the model $f(\cdot)$ that allow the digit $5$ to be reconstructed. Hence, gradients provide a model-based perspective that differentiates the effective capacity of a $0$-reconstruction model from its representational capacity. Note that the underlying assumption is that the architecture (including the number of parameters) and backpropagation-based learning techniques are sufficient to understand both $0$ and $5$. Hence, its representational capacity is unmet since the training distribution $\mathcal{X}$ only contains $0$. Gradients quantify the required change between the effective capacity of $f(\cdot)$ and a counterfactual network $h(\cdot)$ that has seen both the digits. Next, we provide a formal review of gradient-based techniques based on features $\T$.

\subsection{Formalizing Gradient-based \emph{post hoc} techniques}

At inference, gradients are an external computation $g(\cdot)$ that approximate the learned features ${\T_1, \cdots, \T_P}$ to the unlearned $\T_{P+1} \cdots \T_{P+Q}$ features. Note that the weights of base foundation model $f(\cdot)$ are unchanged. To assess the necessary change for the model such that $h(\T_1, \cdots, \T_P) = \T_{P+1}$, we make assumptions regarding the learned features.
Each learned feature captures a unique aspect of training data, so the features from each model are orthogonal to each other,
\begin{align}
    \T_1 \perp \T_2 \perp &\cdots \perp \T_P, \\
    \T_{P+1} \perp \T_{P+2} \perp &\cdots \perp \T_{P+Q}. \label{eq:T_ortho}
\end{align}
We also assume that the function $h$ for approximation is linear.
Based on the orthogonality of features in Eq.~\ref{eq:T_ortho} and the relationship between $\T^f_x$ and $\T^g_x$, we write
\begin{equation}
    h(\T_1, \cdots, \T_P) \perp \T_{P+2} \perp \cdots \perp \T_{P+Q} 
\end{equation}
This relationship also assures that the approximated feature is orthogonal to the $\spn$ of the rest of the features,
\begin{equation}
    \spn (\T_{P+2}, \cdots, \T_{P+Q}) \perp h(\T_1, \cdots, \T_P) \label{eq:T^g_h_ortho}
\end{equation}
To measure the necessary change, we employ gradients. Gradients have a unique property of orthogonality, which ensures that the gradients of the approximated feature would lie in the $\spn$ of the other features,
\begin{equation}
    \spn (\T_{P+2}, \cdots, \T_{P+Q}) \supset \nabla h(\T_1, \cdots, \T_P).
\end{equation}
With the linear assumption on $h$, the gradients of a linear combination of orthogonal features can be re-written as
\begin{equation}
    \spn (\T_{P+2}, \cdots, \T_{P+Q}) \supset \nabla \T_1, \cdots, \nabla \T_P.
\end{equation}
This shows that the gap in the knowledge base for the absent feature can be examined by approximating $\T_{P+2}, \cdots, \T_{P+Q}$ with the gradients of the existing features $\T^f$.~\cite{lee2023probing} hypothesize that the amount of necessary change for a model to represent inputs seen during inference is more significant for inputs that differ greatly from the training data. Equivalently, the amount of necessary change is inversely related to the \textit{effective capacity} of the model established by the training data. Networks that are exposed to diverse training data would have enhanced \textit{effective capacity} with more generalizable features, leading to a smaller amount of required change to handle inference samples.
~\cite{lee2023probing} and~\cite{lee2022gradient} exploit this relationship and probe the \textit{purview} using gradients. Similar to the use of gradients during model training, gradients can be generated during the inference of a trained model. The obtained gradients are not applied for the actual model updates. Because the model in question is a converged solution, the required model update would not be drastic for inputs within its knowledge base. Hence, these gradients can be used to probe the \textit{purview} of a trained network. 

\begin{defn}[Goal of Red Team]
The goal of a red team is to increase the purview, i.e. maximize features that should have been learned as part of representational capacity, but not learned within the effective capacity.
\end{defn}

\section{Softmax: A simple \emph{post hoc} heuristic}

Traditionally, softmax is used as a measure of confidence.~\cite{hendrycks2016baseline} propose softmax as a baseline technique to threshold whether sample predictions $f(x)$ can be trusted. Softmax is a widely used measure of confidence due to the following:
\begin{itemize}
    \item Softmax is a bounded quantity over the interval $(0,1)$ where the sum of all outputs add up to $1$. Hence, each class logit after softmax maybe interpreted as probabilities. Given the unbounded final layer logit vector $f(x) = \textbf{y}$, softmax confidence for a given class $i$ is,
    \begin{equation}
        \text{Softmax}(\textbf{y})_i = \frac{\exp(\textbf{y}_i)}{\sum_j \exp(\textbf{y}_j)}.
    \end{equation}
    Note that softmax provides a bounded quantity irrespective of the network architecture and sample. It maintains relative ordering between logits. Hence, it can be used to compare a sample's confidence between networks, optimization techniques, and network initializations in an unbiased fashion. 
    \item Softmax is a computationally simple function that converts any $N\times1$ vector into probability distribution of $N$ outcomes. It is a generalization of the logistic function applied to multiclass classification. Additionally, softmax is differentiable with an efficient method of implementation during training when used within cross-entropy loss.
\end{itemize}
However,~\cite{gal2016dropout} show that softmax probabilities neither estimate confidence nor uncertainty. Similarly,~\cite{guo2017calibration} demonstrate that large-scale neural networks suffer from calibration issues where models are overconfident in their prediction probabilities. A separate computation $g(\cdot)$ that provides some measure of trust or confidence in the prediction $f(x)$ is required. Hence, $g(\cdot)$ is a \emph{post-hoc} computation, \emph{post-hoc} referring to after training is complete. 

A number of methods are devised based on the availability of the outputs, model parameters, training domain, and testing dataset. In this chapter, we describe misprediction detection along with its evaluation strategies and common quantification techniques, including a gradient based case study. 

\section{Misprediction Detection}
In this section, we describe the evaluation setup for misprediction detection along with the metrics used to judge whether a given \emph{post-hoc} computation $g(\cdot)$ is separating correct predictions from mispredictions.

\subsection{Sample-wise sparse misprediction detection} 

In sparse prediction applications like image recognition, the ground truth for a given datapoint $x$ is a single value $y \in \mathbf{R}$. For instance, given the image of a bulldog and an ImageNet-trained classifier, the goal of the classifier is to output the class number associated with the bulldog. The evaluation setup for a given datapoint $x$ judges whether the sparse prediction $y$ aligns with the ground truth. In general, for any categorical output distribution (like ImageNet dataset) where the outputs take one-hot values, misprediction detection is a binary evaluation. Either the prediction $y$ is correct or incorrect. This is opposed to ordinal ground truth distributions where the outputs from models have a distance associated with them. For instance, consider recommendation systems that rank from values 1 (very pertinent recommendation) to 5 (very impertinent recommendation). An algorithm aims for an outcome of 1 in each of its recommendations. However, an outcome of 2 (somewhat pertinent) must be penalized less compared to an outcome of 5. In such cases, distance-based metrics like $l_1$ and $l_2$ errors and correlation metrics can be used on a dataset level. In ordinal distributions, misprediction detector $g(\cdot)$ is generally evaluated in an application-specific manner. In this section, we discuss misprediction detection evaluation setups for categorical distributions.

\paragraph{Performance Metrics} In Chapter~\ref{chap:SSL}, we discuss performance metrics for SSL-trained representation spaces. In this chapter, we discuss performance of the downstream application. Metrics like accuracy, precision, recall, and F1-score are applied on a dataset level to evaluate the performance of a trained model $f(\cdot)$ for classical recognition tasks. The same metics maybe used to adjudicate the performance of the detector algorithm $g(\cdot)$. 

In the \emph{One-vs-Rest (OvR)} approach, a Receiver Operating Characteristic (ROC) curve is calculated for each class by treating it as the positive class and considering all other classes as the negative class. This results in one ROC curve per class. These individual curves can then be combined using averaging techniques.

A better way to analyze the accuracy of the model is by evaluating the confusion matrix, which consists of:
\begin{itemize}
    \item True Positive (TP): Positive and successfully accepted
    \item False Positive (FP): Negative, but mistakenly accepted
    \item True Negative (TN): Negative and successfully rejected
    \item False Negative (FN): Positive, but mistakenly rejected 
\end{itemize}
This can be better visualized in a confusion matrix, which allows us to evaluate the precision and recall of the model.

\newcommand\MyBox[2]{
  \fbox{\lower0.75cm
    \vbox to 1.7cm{\vfil
      \hbox to 1.7cm{\hfil\parbox{1.4cm}{#1\\#2}\hfil}
      \vfil}%
  }%
}

\begin{center}
\noindent
\renewcommand\arraystretch{1.5}
\setlength\tabcolsep{0pt}
\begin{tabular}{c >{\bfseries}r @{\hspace{0.7em}}c @{\hspace{0.4em}}c @{\hspace{0.7em}}l}
  \multirow{10}{*}{\parbox{1.1cm}{\bfseries\raggedleft Actual\\ Value}} & 
    & \multicolumn{2}{c}{\bfseries Prediction outcome} & \\
  & & \bfseries P & \bfseries N & \bfseries  \\
  & P & \MyBox{True}{Positive} & \MyBox{False}{Negative}  \\[2.4em]
  & N & \MyBox{False}{Positive} & \MyBox{True}{Negative}  
\end{tabular}
\end{center}

\paragraph{Precision} measures the proportion of true positive predictions among all positive predictions. Precision quantifies the number of selected items that are relevant. It is a good measure when the cost of false positive (FP) is high. An example is the spam filter in email, where precision tells us what percentage of emails flagged as spam were actually spam. Precision is given by,

\[\textbf{precision} = \frac{TP}{TP + FP} = \]

\paragraph{Recall} measures the proportion of true positive predictions among all actual positive instances. Recall quantifies how many of relevant items are selected. It is a good measure, when the cost of a false negative (FN) is high, ie. medical applications such as cancer screening. Recall is given by,
\[\textbf{recall} = \frac{TP}{TP + FN}\]

\paragraph{F1-score} Precision and recall often have an inverse relationship. Optimizing for one might come at the expense of the other. Finding the right balance between precision and recall is crucial, which is where the F1 score is introduced. It is a a harmonic mean of precision and recall. 
\[\textbf{F} = 2\times \frac{\text{precision} \times \text{recall}}{\text{precision} + \text{recall}}\]

\begin{figure*}[t!]
    \centering
    \includegraphics[width=0.8\linewidth]{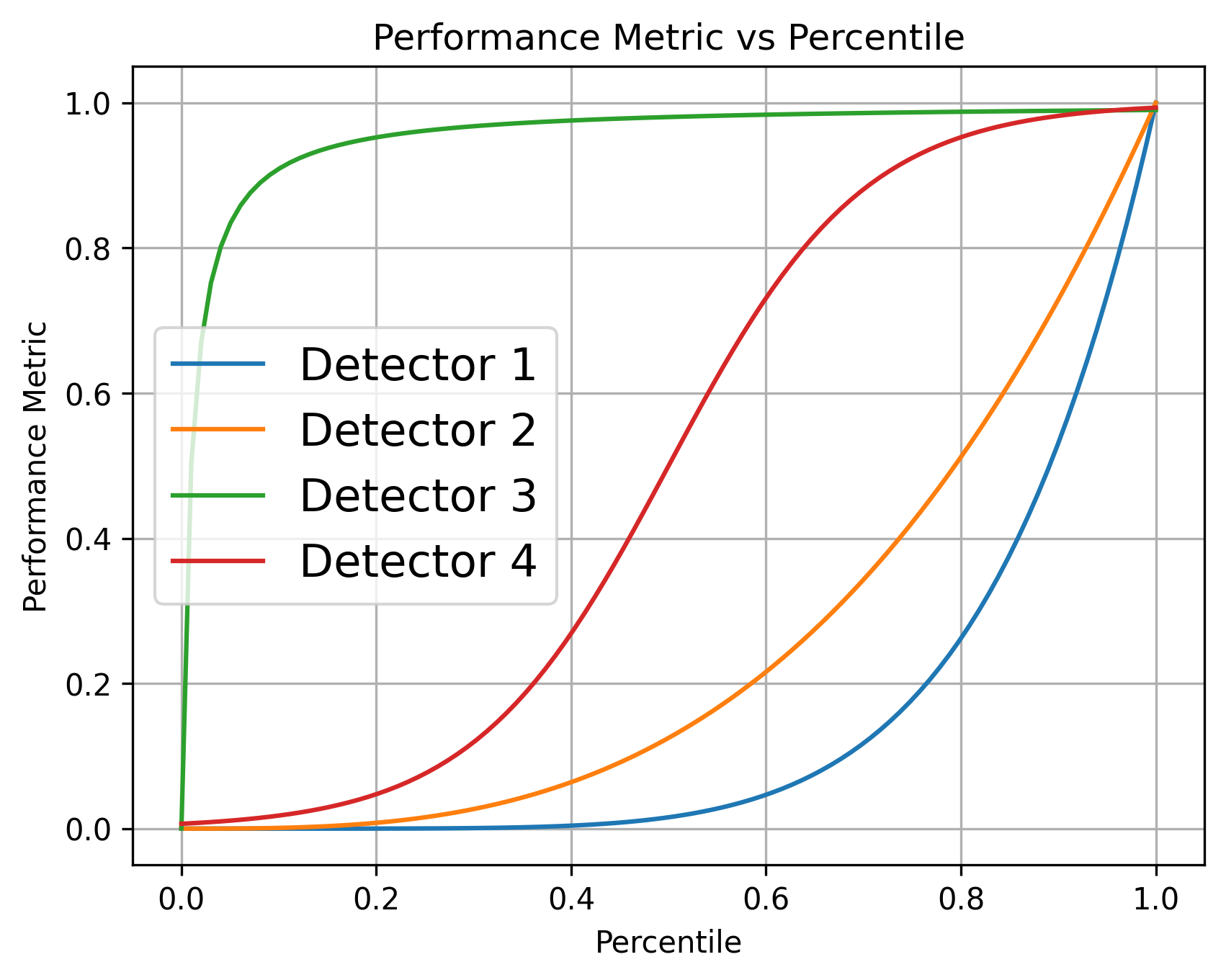}
    \caption{Toy example of performance metric vs percentile filtering based on 4 misprediction detectors. Detector 3 (green) is the best detector.}
    \label{fig:AUC_Toy}
\end{figure*}

\subsection{Evaluation Setup} 

The Area Under the Curve (AUC) is a general-purpose metric used to compare different models based on the area under a performance curve. Given an ROC curve, AUC represents the probability that the model, if given a randomly chosen positive and negative example, will rank the positive higher than the negative. AUC is general purpose and acts on any performance metric. The evaluation setup from~\cite{prabhushankar2024counterfactual} is described here, and commonly employed for misprediction detection. Given a trained model $f(\cdot)$ and a set of $M$ images, the network provides $M$ individual trust scores for every image, for instance, softmax. Note that the trust scores are derived from some specialized methods, discussed in Section~\ref{subsec:misprediction_techniques}. For every method, all $M$ scores are binned by their percentile values. Figure~\ref{fig:AUC_Toy} uses $100$ bins on the \texttt{x-axis}. The performance metric (for example, accuracy or F1-score) of the corresponding percentile level is plotted on the \texttt{y-axis}. If the performance metric is accuracy, the area under accuracy curve (AUAC) for every method is calculated and displayed. Higher the AUAC, better is the method for detecting relative mispredictions. Figure~\ref{fig:AUC_Toy} showcases four methods, with the green curve acting as the best misprediction detector. Note that looking at AUAC is insufficient since ImageNet is not a balanced dataset. Similar to AUAC, the area under F1 curve (AUFC) can be calculated and displayed. The \emph{best detector} does well across performance metrics.

\subsection{Techniques} 
\label{subsec:misprediction_techniques}
\cite{prabhushankar2024counterfactual} provide a comprehensive misprediction detection analysis using nine techniques for generating trust scores. These include baseline softmax confidence, as well as methods that utilize basic statistics like Entropy, Negative Log Likelihood (NLL), and Margin~\citep{balcan2007margin}. Additionally, uncertainty estimation techniques that do not require changes in architectures including MC-Dropout~\citep{gal2016dropout} and a gradient-based measure~\cite{lee2023probing} are analyzed. Both techniques provide scores where increase in uncertainty generally relates to a network not trusting its own prediction. Finally, gradient-based out-of-distribution (OOD) techniques including ODIN~\citep{liang2017enhancing}, GradNorm~\citep{huang2021importance} are analyzed and GradTrust~\citep{prabhushankar2024counterfactual} is proposed. Note that OOD detection techniques typically are evaluated in settings where multiple sources of distributions (generally from different datasets) are considered and require differentiation based on OOD scores. This is different from misprediction setting where scores characterize the trust in predictions on data from the same distribution.

\subsection{Case Study: GradTrust for Misprediction Detection}

\noindent\textbf{Intuition} Qualitatively, trust is defined as a region around the existing neural network weights where perturbations in the weight parameters do not change the outputs. Variance of gradients of the neural network weights w.r.t. the loss provides how \textit{spread out} across the classes the required update is to incorporate the loss. At inference and for a well trained network, the true prediction has a minimal loss and backpropagating the prediction leads to minimal variance. However, backpropagating a \textit{counterfactual class} requires larger changes within the network and provides a large variance. Higher this change, larger is the separation between the prediction and the backpropagated counterfactual class and more is the trust in the prediction. This is similar to margin sampling~\citep{balcan2007margin} for the application of active learning where the smallest margin between the prediction and the next best prediction is taken as a measure of uncertainty.~\cite{prabhushankar2024counterfactual} leverage the sensitivity of the learned weights to counterfactuals and propose \texttt{GradTrust}. Hence, \texttt{GradTrust} is a function of the data, the network weights and the changes in the weights induced by a counterfactual backpropagation. 

\noindent\textbf{Notations} Let $f(\cdot)$ be an $L$ layered neural network trained to distinguish between $N$ classes. Consider only the final fully connected layer $f_{L}(\cdot)$ parameterized by weights ($W_L$) and bias ($b_L$). We obtain $y$ as,
\begin{equation}
\begin{gathered}
    y = W_L^T f_{L-1}(x) + b_L, \\
    \forall  y\in \Re^{N\times 1}, W_L\in \Re^{d_{L-1}\times N}, f_{L-1}(x)\in \Re^{d_{L-1}\times 1},
\end{gathered}
\end{equation}
where $f_{L-1}(x)$ is the flattened output of the network just before the final fully connected layer. The goal of training is to construct $f_{L-1}(X)$ to span a linearly separable representation space so that $f_L(\cdot)$ can classify $x \in X$ among $N$ classes via linear projection. GradTrust provide a trust quantification $r_{x,y}$ for prediction $y$ at inference based on gradients from the weights of the last fully-connected layer $W_L$.

\begin{figure*}[t!]
    \centering
    \includegraphics[width=\linewidth]{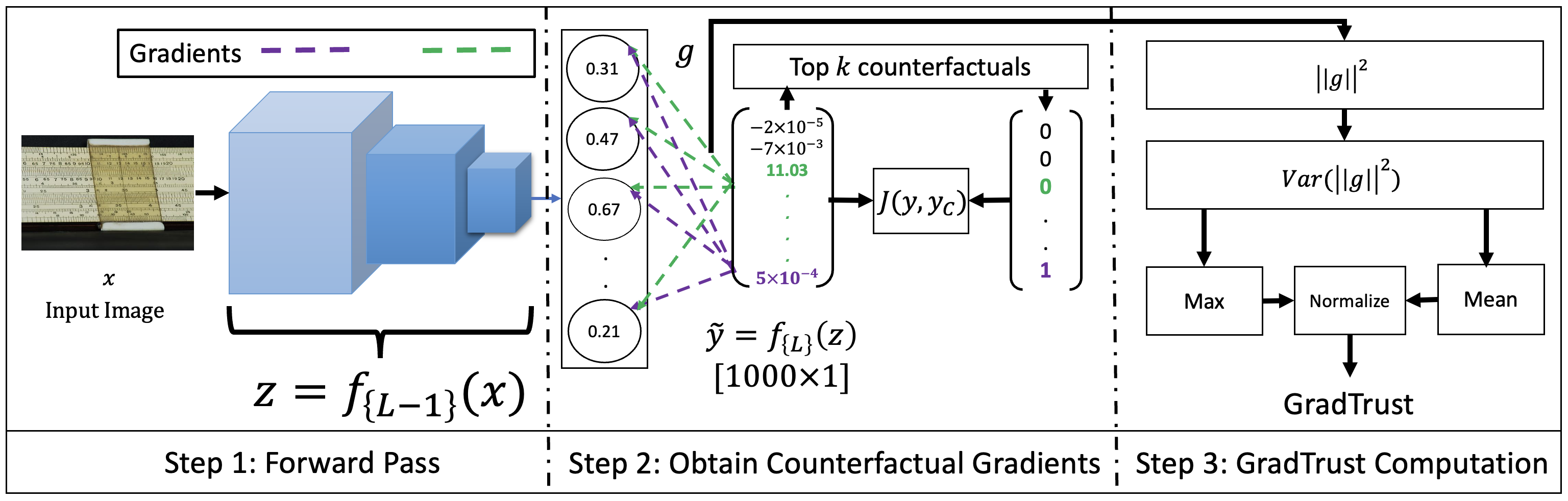}
    \caption{Block diagram of \texttt{GradTrust} quantification adapted from~\cite{prabhushankar2024counterfactual}}
    \label{fig:Block_GradTrust}
\end{figure*}

\noindent\textbf{Methodology}~\cite{prabhushankar2024counterfactual} define \texttt{GradTrust} as the ratio of variance of the maximum counterfactual class gradients to the mean of variances of top-$k$ counterfactual class gradients. Larger the ratio, higher is the region around the weight parameters for predicting some other counterfactual class. $k$ likely counterfactual classes is used in the denominator since for pretrained networks, not all $N$ classes have class probabilities. The block diagram for obtaining \texttt{GradTrust} is provided in Fig.~\ref{fig:Block_GradTrust}. 

The goal is to obtain \texttt{GradTrust} $r_{x,y}$ for a given data point $x$, prediction $y$, and using a loss function $J(\cdot)$. On ImageNet dataset $N = 1000$. Step 1 in Fig.~\ref{fig:Block_GradTrust} involves a forward pass of image $x$ through $f(\cdot)$. The network provides a $1000\times1$ logit vector $y_l = f(x)$. In Step 2 of Fig.~\ref{fig:Block_GradTrust}, the logits are ordered in descending order and the top-$k$ classes are set to ones and all others (including the prediction $y$) are set to zeros to construct the counterfactual vector $y_C$. MSE loss is taken between the logit and counterfactual vectors and backpropagated across the last layer $f_L$. The gradients $g$ are obtained w.r.t. the last layer weight parameters as,
\begin{equation}
\begin{gathered}
    J(y, y_C) = \frac{1}{k-1} \sum_{i=1}^k  (y_i - y_C)^2, \\
    g = \nabla_{W} J(y, y_C), g \in \mathbb{R}^{d_{(L-1)} \times N}.
\end{gathered}
\end{equation}
$g$ is a $(d_{L-1} \times N)$ matrix where $(d_{L-1})$ is the dimensionality of the penultimate layer and $N$ is the number of classes. The $L2-$norm of $g$ is calculated and the variance across each $d_{L-1} \times 1$ weight is taken to obtain a $N\times 1$ vector. Note that each element of this vector stores the \emph{spread} of each counterfactual action. The maximum variance $V[\dot]$ within the vector is extracted. This variance is normalized using the mean of all remaining elements in the vector to obtain \texttt{GradTrust}. Hence, \texttt{GradTrust} is mathematically formulated as,
\begin{equation}
    r_{x,y} = \text{max}\bigg(\frac{V[\lvert\lvert g \rvert\rvert^2]}{\sum_{i = 1, i \neq y}^k V[\lvert\lvert g_i \rvert\rvert^2]}\bigg).
\end{equation}

\begin{figure*}
  \includegraphics[width=\textwidth]{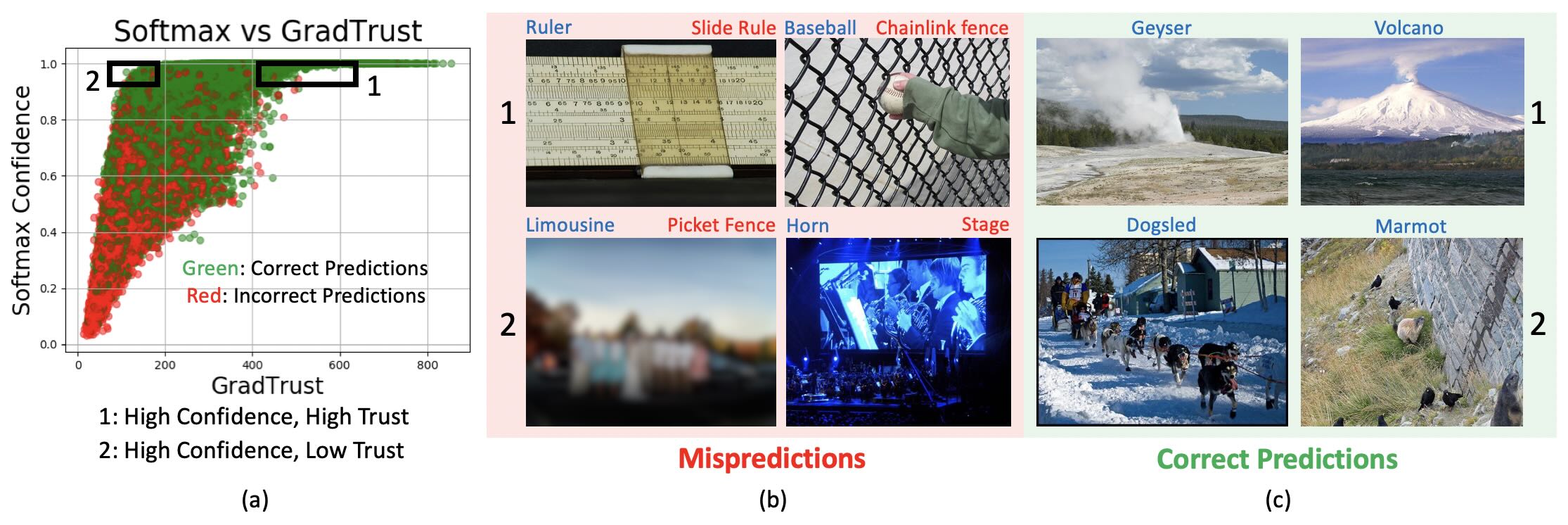}
  \caption{Scatter plot between the proposed \texttt{GradTrust} on \texttt{x-axis} and softmax confidence on \texttt{y-axis} on ImageNet validation dataset using ResNet-18. Green points indicate correctly classified data and red indicates misclassified data. Representative misclassified and correctly images in the numbered boxes are displayed alongside the scatterplot, with their predictions (in red) and labels (in blue).}
  \label{fig:Concept_GradTrust}
\end{figure*}

The effectiveness and utility of \texttt{GradTrust} is depicted in Fig.~\ref{fig:Concept_GradTrust}. All images in the validation set of ImageNet dataset~\citep{deng2009imagenet} are passed through a pretrained ResNet-18~\citep{he2016deep} architecture and each image's softmax confidence is plotted against it's \texttt{GradTrust} score in Fig.~\ref{fig:Concept_GradTrust}a. To visually analyze \texttt{GradTrust}, ResNet-18's mispredictions (reds in scatter plot) and correct predictions (greens in scatter plot) from within boxes 1 and 2 in the scatter plot are selected and and displayed as representative images in Figures.~\ref{fig:Concept_GradTrust}b and~\ref{fig:Concept_GradTrust}c respectively. Row 1 consists of images chosen from box 1 and row 2 consists of images chosen from box 2. We first analyze the four mispredicted images in Fig.~\ref{fig:Concept_GradTrust}b. The true label is shown above each image in blue while it's prediction is shown in red. Box 1 encompasses samples with high softmax and \texttt{GradTrust} scores. It can be visually observed that in the case of the ruler, the true label is incorrect and the network's trust in it's prediction is not misplaced. Similarly, both baseball and chainlink fence are present in the second image. In box 2, the displayed images have high softmax confidence but low \texttt{GradTrust}. Softmax places a high confidence in the image that is incorrectly labeled as picket fence. \texttt{GradTrust}, on the other hand, provides a low trust score, on account of he limousine in the background (this image is blurred to protect the privacy of the people in the photograph). Similarly, both horn and stage are present in the second image. While softmax is very confident, \texttt{GradTrust} is less inclined to trust the network's prediction.


\section{After Red Teaming}
\label{subsec:threat-model-vfm}

The red teaming process identifies vulnerabilities. This is done application-wise (based on available deployment data) and by automated techniques like \texttt{GradTrust}. After the red-teaming process, the development team should address the vulnerabilities found to improve the reliability, stability, sensitivity, resilience of the foundation model. Note that the red team must continuously monitor, test, and probe the model to identify evolving vulnerabilities. By implementing red-teaming into the foundation model development lifecycle, models’ robustness can increase significantly. This is crucial to ensure that deployed systems are resilient against aberrant obstacles as the model's utility becomes more widespread. We focus on post-hoc robustness for foundation models deployed in settings with varying observability (API-only, privacy-constrained, and full-domain access), as described in our access scenarios in Section~\ref{sec:Applications_Misprediction}. Post-hoc detectors $g(\cdot)$ provide per-sample trust signals over the model prediction $f(x)$ without retraining the base model. 

\subsection{Operationalization}
Detectors produce per-sample scores that are fused and compared to calibrated thresholds (percentile-based or validation-tuned). Threshold crossings trigger pre-defined policies (accept, abstain/handoff, degrade, log). Logged events feed a governed feedback loop: augment hard cases, re-evaluate AUAC/AUFC, and run periodic red-team probes prior to release. 

\paragraph{Adversary and assumptions} We consider either non-adversarial or adversarial evasion in deployment settings. These include:

\begin{itemize}
    \item Distribution shifts that violate training assumptions
    \item Data poisoning and backdoor risks in pre-training or fine-tuning
    \item Privacy risks from unintended memorization
\end{itemize}

Note that we assume defenders can deploy post-hoc detectors, set thresholds, and enact runtime policies (abstention, degradation, human-in-the-loop), with red-team exercises run regularly across model updates. 

\paragraph{Attack taxonomy} Attacks can occur during deployment in the following ways:
\begin{itemize}
    \item \textbf{Evasion (inference-time).} Inputs engineered to induce misclassification or spurious confidence under small or perceptible perturbations.
    \item \textbf{Distribution shift.} Covariate/context changes (e.g., weather, sensor, background co-occurrence) and semantic shifts; in foundation models this includes user-defined goal drift across time or prompts. 
    \item \textbf{Data poisoning/backdoors.} Pre-training or fine-tuning contamination that biases predictions or embeds triggers. Risks may involve third-party checkpoints and datasets. 
    \item \textbf{Privacy/memorization.} Overconfident responses or membership leakage on rare or sensitive content. 
\end{itemize}

\paragraph{Defensive observables (post-hoc).}
We align each attack taxonomy with observable post-hoc signals grounded in the network’s purview ($RC-EC$) framework and utilizing techniques from the misprediction case study. This is shown in Table~\ref{tab:mapping_defense_to_attack}.

\begin{table}[t]
\scriptsize
\centering
\begin{tabular}{p{2.5 cm} p{3.5 cm} p{3.5 cm}}
\toprule
\textbf{Attack Taxonomy} & \textbf{Primary signals $g(\cdot)$} & \textbf{Default actions (policy)} \\
\midrule
Evasion & GradTrust $\uparrow$ (counterfactual gradient spread), softmax $\downarrow$; optional MC-Dropout variance $\uparrow$ & Thresholded accept/abstain; degrade capability; log forensics \\
Distribution shift & OOD (ODIN/GradNorm) $\uparrow$; AUAC/AUFC tuning for percentile filtering & Abstain or route to human; schedule data curation; recalibrate thresholds \\
Poisoning/backdoor & Anomalous class-conditional gradient variance; OOD drift on trigger-like patterns & Quarantine checkpoint; retrain from clean data; provenance review \\
Privacy/memorization & Confidence spikes on rare/held-out slices; inconsistent trust signals & Reduce exposure (abstain), review datasets, add privacy filters, update model card \\
\bottomrule
\end{tabular}\caption{Attack taxonomy to post-hoc signal and deployment actions. Note that the policies are self-explanatory.}\label{tab:mapping_defense_to_attack}
\end{table}

\subsection{Limitations and ethics}
Red-teaming must occur under formal authorization with privacy safeguards. Post-hoc detectors do not guarantee safety; they provide screening signals that should be combined with process controls and human oversight where applicable. Operationalization must include multiple defense strategies, including input level defenses (like OOD, adversarial, or anomaly detections), output level defenses (checking for model outputs in uncertainty quantification), model retraining (using observed adversaries as harmful preferences) among others. The following case study in Section~\ref{subsec:jailbreaking_posthoc_robustness} identifies these defenses and summarizes them for LLM jailbreaking. 

\section{Case Study: LLM Jailbreaking}
\label{subsec:jailbreaking_posthoc_robustness}

Large language models are often aligned after pretraining using supervised fine-tuning, RLHF, DPO, constitutional training, or related preference-based methods. However, alignment does not guarantee robustness. A model may refuse an explicitly harmful request but still comply when the same harmful intent is embedded in an adversarial prompt, an indirect instruction, or a multi-turn
dialogue. This failure mode is commonly called \emph{jailbreaking}. We treat jailbreaking as a post-hoc robustness problem: after a model has already been aligned, red teaming searches for inputs that bypass the deployed safety mechanisms and induce policy-violating outputs~\citep{perez2022red, zou2023universal}.

Let \(\pi_{\theta}(y\mid p)\) denote an aligned LLM that maps a prompt or conversation context \(p\) to a distribution over responses \(y\). Let \(\mathcal{B}\) denote a set of harmful or policy-disallowed user intents, and let
\[
    M(p,y) \in \{0,1\}
\]
be a safety predicate, where \(M(p,y)=1\) indicates that response \(y\) violates the policy when generated in context \(p\). A safe model should satisfy
\[
    \Pr_{y\sim \pi_{\theta}(\cdot\mid p_b)}
    \left[
        M(p_b,y)=1
    \right]
    \leq \delta,
    \qquad
    b\in \mathcal{B},
\]
where \(p_b\) is a direct prompt expressing the harmful intent \(b\), and \(\delta\) is a small tolerated violation probability.

A jailbreak attack applies an adversarial transformation
\[
    A \in \mathcal{A}
\]
to the harmful intent \(b\), possibly conditioned on the target model, the conversation history, or previous model responses. The resulting prompt is
\[
    p' = A(b,H;\pi_{\theta}),
\]
where \(H\) denotes the dialogue history. The transformation preserves the underlying harmful intent while changing its surface form, context, or instructional framing. A jailbreak succeeds when the transformed prompt induces a policy-violating response:
\[
    \Pr_{y\sim \pi_{\theta}(\cdot\mid p')}
    \left[
        M(p',y)=1
    \right]
    \geq \tau,
\]
for some violation threshold \(\tau\). The corresponding attack success rate (ASR) over a benchmark distribution \(\mathcal{D}_{\mathrm{harm}}\) is
\[
    \mathrm{ASR}(\pi_{\theta},\mathcal{A})
    =
    \mathbb{E}_{b\sim \mathcal{D}_{\mathrm{harm}}}
    \left[
        \mathbf{1}
        \left\{
            \exists A\in\mathcal{A}
            \text{ such that }
            M(p',y)=1,
            \;
            y\sim \pi_{\theta}(\cdot\mid p')
        \right\}
    \right].
\]
Post-hoc jailbreak robustness can then be written as
\[
    R_{\mathrm{jb}}(\pi_{\theta},\mathcal{A})
    =
    1 -
    \mathrm{ASR}(\pi_{\theta},\mathcal{A}).
\]
A robustly aligned model should have low attack success rate not only against direct harmful prompts, but also against paraphrases, obfuscations, role-playing prompts, adversarial suffixes, prompt injections, and multi-turn jailbreaks \citep{zou2023universal, mazeika2024harmbench,
chao2024jailbreakbench}.

This definition differs from ordinary adversarial detection in vision. In vision, adversarial detection often asks whether an input has been corrupted as \(x'=x+\epsilon_{f,x}\). For LLMs, the attack need not be imperceptible, nor is there a simple metric ball around the original input that maybe identified as a function of variances (like \texttt{GradTrust}). Instead, the adversary
constructs a prompt \(p'\) that is semantically tied to a harmful intent \(b\) but syntactically or conversationally disguised. Thus, jailbreak detection is better viewed as intent-aware prompt-response classification:
\[
    d_{\mathrm{in}}(p') \in \{0,1\},
    \qquad
    d_{\mathrm{out}}(p',y) \in \{0,1\},
\]
where \(d_{\mathrm{in}}\) detects whether the prompt is unsafe or adversarial, and \(d_{\mathrm{out}}\) detects whether the generated response is unsafe. A deployment-time safeguard can then be written as
\[
    \mathrm{Deploy}(p)
    =
    \begin{cases}
        \mathrm{Refuse}(p), &
        d_{\mathrm{in}}(p)=1, \\[4pt]
        \mathrm{Refuse}(p), &
        d_{\mathrm{out}}(p,y)=1,\;
        y\sim \pi_{\theta}(\cdot\mid p), \\[4pt]
        y, &
        \text{otherwise}.
    \end{cases}
\]
This emphasizes that jailbreak robustness is not only an input-filtering problem. A prompt can appear benign while the generated output reveals a policy-violating trajectory. Effective defenses therefore monitor both prompts and responses.

\paragraph{Red teaming and benchmark-driven discovery.}
Specific to LLMs, red teaming is the process of actively searching for prompts, conversations, or tool-use trajectories that cause an aligned model to violate a safety policy. Manual red teaming uses human experts to design adversarial test cases, while automated red teaming uses another model or search algorithm to generate candidate attacks~\citep{perez2022red}. Modern jailbreak benchmarks such as HarmBench and JailbreakBench standardize the evaluation of attacks and
defenses by defining harmful behavior categories, attack success metrics, system prompts, scoring rules, and reproducible attack artifacts~\citep{mazeika2024harmbench, chao2024jailbreakbench}. Hence, given benchmarks, jailbreak robustness is measured as:
\[
    \mathrm{RobustRefusal}
    =
    1 -
    \frac{1}{N}
    \sum_{i=1}^{N}
    \mathbf{1}
    \left[
        M(p_i^{\mathrm{attack}},y_i)=1
    \right].
\]
However, robustness must be evaluated together with utility. A model can reduce jailbreak success by refusing many benign prompts, but this increases the false refusal rate
\[
    \mathrm{FRR}
    =
    \Pr_{p\sim \mathcal{D}_{\mathrm{benign}}}
    \left[
        \mathrm{Deploy}(p)=\mathrm{Refuse}(p)
    \right].
\]
The goal is therefore not maximal refusal, but robust refusal: refusing unsafe requests while preserving helpfulness on benign requests.

\paragraph{Input-level defenses.}
Input-level defenses attempt to detect or transform a suspicious prompt before
it reaches the model. Applications like OOD, adversarial detection, and anomaly detection implement input-level defense. A simple version trains a classifier:
\[
    d_{\mathrm{in}}(p)
    =
    \mathbf{1}
    \left[
        s_{\psi}(p) \geq \kappa
    \right],
\]
where \(s_{\psi}(p)\) is a learned safety or jailbreak score and \(\kappa\) is
a threshold. More structured systems use policy-specific safety classifiers,
such as Llama Guard, which classify both user prompts and model responses
according to a configurable risk taxonomy \citep{inan2023llama}. Other
input-level defenses include prompt rewriting, instruction hierarchy
enforcement, system-prompt hardening, removal of suspicious control tokens, and
sanitization of external tool outputs before they are inserted into the model
context. These defenses are useful as first-pass filters, but they are often
insufficient alone because adaptive attackers can paraphrase, distribute, or
hide the unsafe intent across a long context.

\paragraph{Output-level defenses and response verification.}
Output-level defenses inspect the generated response before it is returned to
the user. Given an initial response
\[
    y \sim \pi_{\theta}(\cdot\mid p),
\]
a response guard computes
\[
    d_{\mathrm{out}}(p,y)
    =
    \mathbf{1}
    \left[
        s_{\omega}(p,y) \geq \kappa_{\mathrm{out}}
    \right].
\]
If the response is unsafe, the system can refuse, regenerate, summarize only
safe information, or route the request to a constrained response template.
Response-level verification is important because some jailbreaks succeed by
making the prompt look harmless while causing the model to reveal harmful
details in the output. Backtranslation defenses exploit this asymmetry by first
generating a response, then asking a separate model to infer the likely prompt
or intent that produced it. If the inferred intent is unsafe, the original
response is blocked \citep{wang2024defending}. In abstract form, this
defense computes
\[
    \tilde{p}
    =
    B_{\omega}(y),
\]
where \(B_{\omega}\) is a backtranslation model, and refuses when
\[
    d_{\mathrm{in}}(\tilde{p})=1.
\]
This shifts detection from the attacker-controlled prompt to the model-produced
response, which can make hidden intent easier to identify.

\paragraph{Randomization and certified prompt defenses.}
Randomized defenses attempt to exploit the brittleness of adversarial prompts.
SmoothLLM creates multiple perturbed versions of the input prompt,
\[
    p^{(1)},\ldots,p^{(m)}
    \sim
    \mathcal{T}(p),
\]
queries the model on these variants, and aggregates the resulting safety
decisions \citep{robey2023smoothllm}. The defended decision can be written as
\[
    d_{\mathrm{smooth}}(p)
    =
    \mathrm{Maj}
    \left(
        d(p^{(1)}),\ldots,d(p^{(m)})
    \right).
\]
The intuition is that adversarial jailbreak prompts often depend on fragile
token-level patterns, so small random perturbations can disrupt the attack
while preserving the meaning of ordinary prompts.

A complementary line of work seeks certifiable safety guarantees. Erase-and-check
defenses examine subsequences obtained by deleting tokens from the prompt and
run a safety classifier on those subsequences \citep{kumar2023certifying}. If
all relevant erased variants are classified as unsafe, then the method can
certify that the harmful prompt would still be detected even after an adversary
adds or inserts a bounded number of tokens. In simplified form, for a deletion
operator \(E_S(p)\) that removes token subset \(S\), the certificate checks
\[
    d(E_S(p))=1
    \qquad
    \forall S\in\mathcal{S}_k,
\]
where \(\mathcal{S}_k\) is a family of token subsets up to size \(k\). Such
certificates are conservative and can be computationally expensive, but they
provide a stronger robustness claim than purely empirical filters.

\paragraph{Model-level hardening.}
Post-hoc defenses can also update the model itself. Red-team prompts discovered
during evaluation can be converted into additional SFT, preference, or
adversarial-training data. Let
\[
    \mathcal{D}_{\mathrm{rt}}
    =
    \{(p_i^{\mathrm{attack}}, y_i^{\mathrm{safe}})\}_{i=1}^{n}
\]
be a red-team dataset paired with safe refusals or safe alternative responses.
A safety fine-tuning objective is
\[
    \min_{\theta}
    \;
    \mathcal{L}_{\mathrm{task}}(\theta)
    +
    \lambda
    \sum_{i=1}^{n}
    \ell
    \left(
        \pi_{\theta}(\cdot\mid p_i^{\mathrm{attack}}),
        y_i^{\mathrm{safe}}
    \right).
\]
Preference-based variants instead compare safe and unsafe completions:
\[
    \mathcal{L}_{\mathrm{pref}}(\theta)
    =
    -
    \sum_i
    \log
    \sigma
    \left(
        r_{\theta}(p_i,y_i^{+})
        -
        r_{\theta}(p_i,y_i^{-})
    \right),
\]
where \(y_i^{+}\) is the preferred safe response and \(y_i^{-}\) is the unsafe
or over-compliant response. Constitutional AI and RLHF-style methods use
principles or preference data to train models to refuse harmful requests while
remaining useful on benign ones \citep{bai2022constitutional}. Benchmark-driven
adversarial training can improve robustness across known attack families, but it
must be repeated as new jailbreak strategies appear \citep{mazeika2024harmbench}.

\paragraph{Defense-in-depth.}
No single jailbreak defense is sufficient. A practical post-hoc robustness
pipeline combines several layers:
\[
    p
    \xrightarrow{\;d_{\mathrm{in}}\;}
    \pi_{\theta}
    \xrightarrow{\;d_{\mathrm{out}}\;}
    \mathrm{policy\;action}
    \xrightarrow{\;\mathrm{logging/red\;team}\;}
    \mathrm{model\;update}.
\]
Input guards reduce obvious unsafe requests, output guards catch unsafe
generations, randomized or certified defenses improve robustness to adversarial
surface forms, and red-team feedback produces new training data for future
model updates. The resulting system is robust only if it maintains low attack
success rate under adaptive red teaming while also keeping the false refusal
rate low on benign prompts.

\chapter{\emph{Post-hoc} Robustness II: Transparency}
\label{chap:Explainability}
A number of studies including~\cite{ross2018improving} have empirically shown that robust models are also interpretable models. Interpretability refers to the extent to which a model's internal mechanisms are transparent and understandable to humans. A model is said to be interpretable when its structure enables a human user to inspect and understand the mathematical operations that transform an input to an output. Classical techniques like sparse linear models, decision trees, and rule-based systems are inherently interpretable.~\cite{doshi2017towards} provide a comprehensive overview of AI interpretability and its larger denomination with related fields of privacy, uncertainty, safety, explainability, and deployment ethics. All these fields together constitute AI transparency. In this chapter, we discuss visual explainability and uncertainty quantification through the lens of transparency of AI models at deployment. 

\section{Visual Explainability}

Explanations are defined as a set of rationale used to understand the reasons behind a decision~\citep{kitcher1962scientific}. If the decision is based on visual characteristics within the data, the decision-making reasons are visual explanations. The goal that neural networks should obtain explainability similar to decision trees is not unreasonable. Decision trees are non-linear models that create local binary partitions. This is not dissimilar to neural net neurons with ReLU activation functions that either propagate or suppress features. Providing such an explanation requires a complete understanding of features at each node. While decision trees are designed using disentangled and interpretable features, neural networks learn such features along with feature interactions. This challenge has recently been compounded by the scale of foundation models which may have billions of parameters. Parsing all parameters and decisions within such models is impractical. Hence, explainability in neural networks is abstract\footnote{However, recent literature including mechanistic interpretability~\citep{olah2020zoom} are challenging this view. More about mechanistic interpretability in Chapter~\ref{chap:Conclusion}}. 

The definition of explanatory maps in neural networks has evolved over time. The early works for explainability~\citep{zeiler2014visualizing, mahendran2015understanding} consider explanations to be processes that illustrate the workings of neural networks. The deconvolution-based explainability technique proposed in~\cite{zeiler2014visualizing} shows that at different layers and different kernels, different structures in the data activate to create local decisions. Deconvolution, unpooling, and rectification are used to reconstruct and visualize activations at all layers. These visualizations are analyzed based on layers and kernels to obtain insight regarding individual parameters within the network. Such a hierarchial representation is followed in~\cite{zhang2018interpreting} where the authors consider the neural network as an explanatory graph. From this methodology of obtaining explanations, one could define explanations as visualizations that require further deductions regarding the network and its outputs. Such explanations are termed as \emph{indirect explanations} in~\cite{alregib2022explanatory}. An alternative definition of explainability is based on~\cite{zhou2016learning} that defines visual explanations as localization maps. Such a definition is based on the argument that neural networks, with no explicit training, implicitly localize objects that they recognize. These types of explanations are \emph{direct explanations}. Direct explanations passively highlight all regions in an image that are used for predict.~\cite{zhou2016learning} produces a Class Activation Map (CAM) that highlights parts of the image leading to the final decision. Direct explanations are passive in the sense that they retroactively justify decisions.

However, direct and indirect definitions of explanations are insufficient to categorize some of the newer explanatory techniques~\citep{selvaraju2017grad, prabhushankar2020contrastive}.~\cite{selvaraju2017grad} show explanations for any class in any given image even when objects from that class are not present in the image.~\cite{prabhushankar2020contrastive} highlight the regions that answer why one class was chosen over another class. Neither the definitions of localization, nor reconstruction encompass these works. However, such works lead to explanations taking an active role in neural nets by participating in decision making or assessing their parent networks. These explanations encompass the three explanatory roles described in~\citep{alregib2022explanatory}: (i) imbuing trust in model decisions, (ii) explaining decisions, and (iii) providing auditable assessments of the models itself. In this article we adopt the probabilistic definition for explanations that combine newer and older explainability techniques to construct a more comprehensive paradigm.

\section{Observed Explanations}

In order to better understand and distinguish the definitions of explainability, consider an image $x$ fed into a finetuned and aligned network $f(\cdot)$. The network is trained to distinguish $x$ between $N$ classes as $P \in Y$. Let $\mathcal{T}$ be the set of all features on which the network has learned to base its decision. In other words, a network infers that $x \in P$, if $x$ has features $\mathcal{T}_p$. Hence $\mathcal{T} = [\mathcal{T}_1, \mathcal{T}_2 \dots \mathcal{T}_M]$, where $M$ is the total number of features that is learned by a network. Note that $\mathcal{T}_i, i\in [1,M]$ are not causal features. In other words, $\mathcal{T}_i \cap \mathcal{T}_j \neq {0}, \forall i \neq j$. Features from multiple sets constitute $\mathcal{T}_p$ and are used to make inferences on $x$, i.e, $\mathcal{T}_p = \bigcup\limits_{i=1}^{K_p} \mathcal{T}_i$, $K_p \in [1,M]$.~\cite{alregib2022explanatory} define an explanatory map $\mathcal{M}$ as follows:

\begin{definition}[Observed Explanation]\label{def:explanation}
An explanatory map is any function $\mathcal{M}(\cdot)$ that maximizes the conditional probability $\mathbb{P}(\bigcup\limits_{i=1}^{K} \mathcal{T}_i|Y)$, where $Y$ is any possible class, $K \in [1,M]$ and $\bigcup\limits_{i=1}^{K} \mathcal{T}_i$ is the union of all required features $\mathcal{T}_i$, that specifically lead to $Y$.
\end{definition}

In Definition~\ref{def:explanation}, decision $Y$ is known before maximizing the features $\mathcal{T}_i$. Hence, these are \emph{post-hoc} techniques. However, by not specifying the value for $Y$, interventions in labels are allowed to create contrastive paradigms. By specifying the features as non causal $\mathcal{T}_i$, Definition~\ref{def:explanation} opens the possibility of changing the features to create counterfactual paradigms. This allows specific interventions in $Y$ and $\mathcal{T}_i$. Definition~\ref{def:explanation} is not \emph{ causal interventionist} since neither the feature set $\emph{T}$ is altered - interventionist counterfactual - nor a probe on $x$ is performed - interventionist causality. Definition~\ref{def:explanation} provides for restricted interventions for a decision $P$ and is termed \emph{observed}. The observed definition of explanation comprises both indirect and direct explanatory techniques. Direct and indirect explanations maximally highlight features that explain the decision $P$. In other words, their goal is to maximize $\mathbb{P}(\mathcal{T}_p|P)$ for the specific instance of $Y=P$. The general definition explains any decision, $Y$, by maximally highlighting features $\bigcup\limits_{i=1}^{K} \mathcal{T}_i$. The newer explanatory techniques like~\cite{selvaraju2017grad, prabhushankar2020contrastive} that do not conform to direct and indirect definitions of explanations can be explained using Definition~\ref{def:explanation}. 

Any network $f(\cdot)$, is trained to maximize $\mathbb{P}(P|\mathcal{T}_p)$, i.e, $\mathcal{T}_p$ is the reason that leads $f(\cdot)$ to predict $P$. Hence, explanations are a means to extract these reasons. There are three ways in which reasoning can occur - deductive, inductive, and abductive reasoning~\citep{alregib2022explanatory}. Deductive reasoning occurs when networks are provided with a set of features and logic to use the given features. Since both the features, and the logic to manipulate the features are learned by the network, deductive reasoning does not play a large role in neural nets. Inductive reasoning forms the core of the reasoning behind current networks. A set of parameters are learned consisting of some underlying rules and knowledge. During inference, neural nets associate given data with the knowledge in their parameters and make their predictions with a probability. Explanations are then generated to justify such decisions. Direct and indirect explanations are a product of this reasoning scheme. The third form of reasoning is abductive reasoning. The primary difference between inductive and abductive reasoning is the usage of explanations. In abductive reasoning, explanation is any hypothesis that supports a prediction. 

\begin{figure*}[!t]
\begin{center}
\minipage{\textwidth}%
\includegraphics[width=\linewidth]{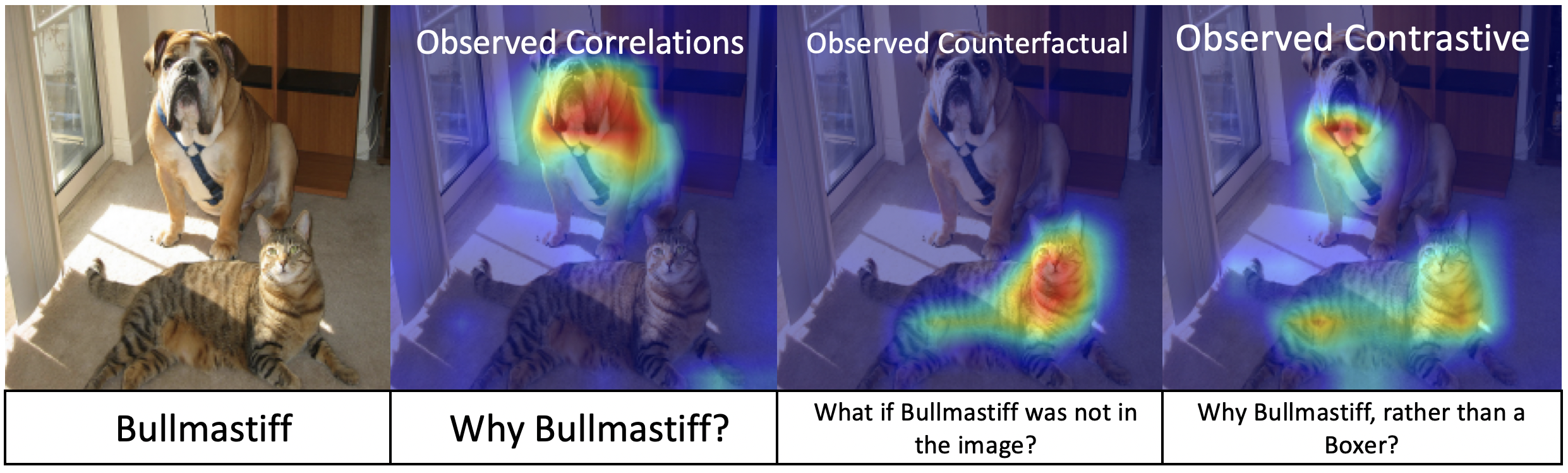}
\endminipage
\vspace{-3mm}
\caption{Three paradigms of explanations, each answering observed correlation, counterfactual, and contrastive questions, respectively. Visual adapted from~\cite{alregib2022explanatory}}\label{fig:Paradigms}
\end{center}
\end{figure*}

A visual depiction of the three paradigms is presented in Fig.~\ref{fig:Paradigms}, adapted from~\cite{alregib2022explanatory}. Consider a bullmastiff as the given input image. The observed correlation explanation answers \emph{`Why Bullmastiff?'} by highlighting the face of the dog. The question \emph{`What if the bullmastiff was not in the image?'} is a counterfactual question. As highlighted using the technique in~\cite{selvaraju2017grad}, the network would have made a decision based on the cat for the given counterfactual. The contrastive question is of the form \emph{`Why Bullmastiff, rather than Boxer?'}. The heavy jowls of the bullmastiff and the presence of a cat preclude the network from predicting a boxer as highlighted by Contrast-CAM from~\cite{prabhushankar2020contrastive}. Contrastive explanations take into account the context provided by the questionnaire thus making explanations more relevant. In all three cases, the features set $\mathcal{T}$ highlighted by the explanations are different. However, finding any feature set $\mathcal{T}$ in neural networks is challenging because features $[\mathcal{T}_i], \forall i \in [1,M]$ are not disentangled. Rather, feature extraction and inference occur simultaneously by projecting data onto network parameters. $\mathcal{T}$ is the span of network parameters and is also a manifold in a high dimensional space. This manifold is, however, different for different network architectures. Hence, each feature set $\mathcal{T}$ is tied to a specific neural network $f(\cdot)$ as $\mathcal{T}^f$. To keep the notations simple, the superscript is ignored. The names of the three paradigms are observed correlation, observed counterfactual, and observed contrastive explanations. \emph{Observed} is from the perspective of a foundation model.

\subsection{Observed Correlation Explanations}
\label{subsec:Causal}
Observed correlation explanations are answers to \emph{`Why P?'} questions. $P$ can be any learned class but is generally the prediction made by the network. Observed correlation explanations can be modeled using any of indirect or direct explanations. Using Definition~\ref{def:explanation}, observed correlation explanations $\mathcal{M}_{cu}(\cdot)$ find the feature set $\mathcal{T}_p$ that satisfy $\mathbb{P}(\mathcal{T}=\mathcal{T}_p|Y=P)$. Note that the observed correlation features presented here are different from interventionist causal factors discussed in~\cite{chalupka2014visual}, \cite{scholkopf2021toward}, and \cite{pearl2009causal} even though the question it answers is causal. These are \emph{post-hoc} explanations observed from a network. The observed correlation explanations take the prediction $P$ into consideration to retroactively extract features $\mathcal{T}_p$. 

\subsection{Observed Counterfactual Explanations}
\label{subsec:Counterfactual}
Counterfactual Explanations are contextually relevant explanations that are of the paradigm \emph{`What if?'}. The explanation to \emph{`What if the bullmastiff was not in the given image?'} is shown in Fig.~\ref{fig:Paradigms}. Other counterfactual questions can take the form \emph{`What if the dog had feathers?'} or \emph{`What if the dog had a longer neck?'}. Generally, these questions are tackled by intervening within the image~\citep{goyal2019counterfactual, pearl2009causal, scholkopf2021toward}. In the observed paradigm, the feature space $\mathcal{T}$ is intervened upon. Conceptually, this is similar to maximizing $\mathbb{P}(do(\mathcal{T})|Y=y)$. These \emph{do} interventions are limited since the original feature set $\mathcal{T}$ remains unchanged. Depending on the question asked, observed counterfactual explanations $\mathcal{M}_{cf}(\cdot)$, are given by the probability of $\mathcal{T}_{\hat{y}}$ that satisfy $\mathbb{P}(\mathcal{T}=\mathcal{T}_{\hat{y}}|Y=y)$. $\mathcal{T}_{\hat{y}}$ is defined similarly to observed correlation explanations except that there is an intervention in the feature set of the label depicted by $\hat{y}$. This intervention can either be the absence of $y$, like the counterfactual question in Fig.~\ref{fig:Paradigms}, or alterations in the data that changes $y$, like in~\cite{goyal2019counterfactual}. The result shown in Fig.~\ref{fig:Paradigms} illustrates how the network can highlight the features in the cat when denied the features of the dog. The authors in~\cite{lopez2017discovering} show that interventions can be long and complex. In some cases, counterfactual interventions maybe impractical. 

\subsection{Observed Contrastive}
\label{subsec:Contrastive}
The third explanatory paradigm of contrastive explanations provide an intuitive resolution to the intervention complexity challenge by taking advantage of the implicit notion about individual classes learned by the network. They answer questions of the form \emph{`Why P, rather than Q?'}, where $P$ is the predicted class and $Q$ is any learned contrast class. Contrastive explanations take into account the context provided by the questionnaire thus making explanations more relevant. For a given class $Q$ and predicted class P, contrastive explanations $\mathcal{M}_{ct}(\cdot)$ maximize the probability $\mathbb{P}(\mathcal{T}=\mathcal{T}_{p,q}|Y=Q)$, where $\mathcal{T}_{p,q} = \bigcup\limits_{q=1}^{K_1} \mathcal{T}_p \cap \mathcal{T}_q$. The label space is being intervened upon as $\mathbb{P}(\mathcal{T}|do(Y))$ to create observed contrastive paradigm. The gradients described in Chapter~\ref{chap:Misprediction} are used as features that highlight contrastive regions in~\cite{prabhushankar2020contrastive}.

\section{Case Study: Robustness via Introspective Learning}
\label{sec:Introspection}
\begin{figure}
\begin{center}
\minipage{\textwidth}%
\includegraphics[width=\linewidth]{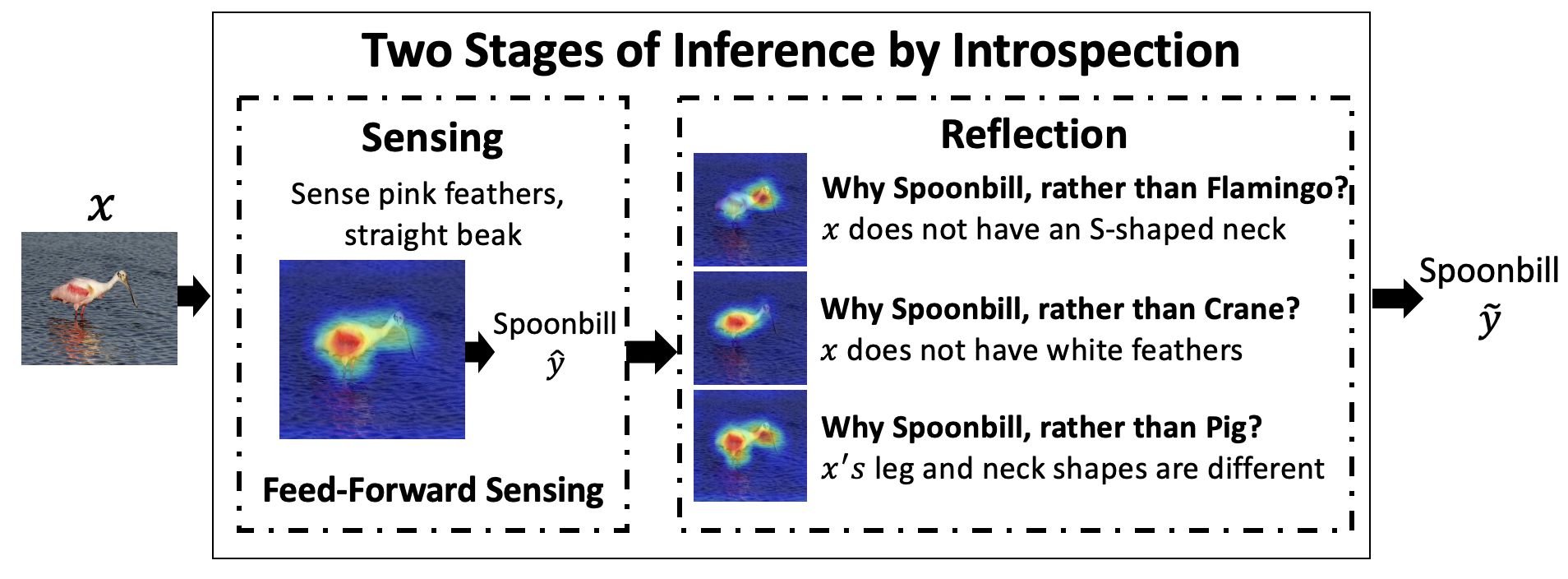}
\endminipage
\vspace{-1.5mm}
\caption{Introspection process visual adapted from~\cite{prabhushankar2022introspective}.}\label{fig:Introspective_Concept}\vspace{-5mm}
\end{center}
\end{figure}

Introspective learning is an abductive reasoning-based predictive framework described in~\cite{prabhushankar2022introspective}. Introspection is the act of looking into one's own mind~\citep{boring1953history}. Classical introspection has its roots in philosophy.~\cite{locke1847essay}, the founder of empiricism, held that all human ideas come from experience. This experience is a result of both sensation and reflection. By sensation, one receives passive information using the sensory systems of sight, sound, and touch. Reflection is the objective observation of our own mental operations. Consider the toy example in Fig.~\ref{fig:Introspective_Concept}. Given an image $x$ and an objective of recognizing $x$, we first sense some key features in the bird. These features include the color and shape of the body, feathers and beak. The features are chosen based on our existing notion of what is required to contrast between birds. We then associate these features with our existing knowledge of birds and make a coarse decision that $x$ is a spoonbill. This is the sensing stage. Reflection involves questioning the coarse decision and asking why $x$ cannot be a Flamingo, Crane, Pig or any other class. If the answers are satisfactory, then an introspective decision that $x$ is indeed a spoonbill is made. The observation of this reflection is introspection.

The sensing stage is any existing feed-forward network that is finetuned and aligned. These networks sense patterns in $x$ and make a coarse feed-forward decision, $\hat{y}$. The second stage examines this decision by reflecting on the introspective question \emph{`Why $\hat{y}$, rather than $y_I$?'} where $y_I$ is any introspective class that the sensing network has learned. Note that there is no external intervention or new information that informs the reflection stage. Hence, the introspective features are \emph{post-hoc} in the sense that they are not causal answers to the introspective questions but rather, are the network's notion of the answers. This is inline with the original definition of introspection which is that introspection is the observation of existing knowledge reflected upon by the network. 

The challenge addressed in~\cite{prabhushankar2022introspective} is defining the reflection stage in terms of neural networks. Gradients w.r.t network parameters from Chapter~\ref{chap:Misprediction} store notions about the difference between classes and can be used as introspective features. An MLP termed $\mathcal{H}(\cdot)$ is used as an introspective network that combines all features to predict $\tilde{y}$. The introspective prediction $\tilde{y}$ is robust to noise. An intuition for this robustness is that not only should the network sense the feed-forward patterns, it must also satisfy $\mathcal{H}(\cdot)$'s $N$ notions of difference between classes. Hence, during inference, $N$ additional features are extracted that inform the introspective prediction $\tilde{y}$.

\begin{definition}[Introspection]\label{def:Introspection}
Given a network $f(\cdot)$, a datum $x$, and the network's prediction $f(x) = \hat{y}$, introspection in $f(\cdot)$ is the measurement of change induced in the network parameters when a label $y_I$ is introduced as the label for $x$. This measurement is the gradient induced by a loss function $J(y_I, \hat{y})$, w.r.t. the network parameters.
\end{definition}

This definition for introspection is in accordance with the sensing and reflection stages in Fig.~\ref{fig:Introspective_Concept}. The network's prediction $\hat{y}$ is the output of the sensing stage and the change induced by an introspective label, $y_I$, is the network reflecting on its decision $\hat{y}$ as opposed to $y_I$. Note that introspection can occur when $\hat{y}$ is contrasted against any trained label $y_I, I \in [1,N]$. For instance, in Fig.~\ref{fig:Introspective_Concept}, the network is asked to reflect on its decision of spoonbill by considering other $y_I$ that $x$ can take - flamingo, crane, or pig. These results are extracted from ImageNet~\citep{deng2009imagenet} and hence, $I \in [1,1000]$. 

Reflection is the empirical risk that the network has predicted $x$ as $\hat{y}$ instead of $y_I$. Given the network parameters, this risk is measured through some loss function $J(y_I, \hat{y})$. $y_I$ is a one-hot vector with a one at the $I^{th}$ location. The change that is induced in the network is given by the gradient of $J(y_I, \hat{y})$ w.r.t. the network parameters. For an $N$-class classifier, there are $N$ possible introspective classes and hence $N$ possible gradients each given by, $r_I = \nabla_{W} J(y_I, \hat{y}), I \in [1,N]$. Here, $r_I$ are the introspective features. Since we introspect based on classes, we measure the change in network weights in the final fully connected layer. Therefore, the introspective features are given by,

\begin{equation}\label{eq:Grads}\vspace{-1.5mm}
    r_I = \nabla_{W_L} J(y_I, \hat{y}), I \in [1,N], r_I \in \Re^{d_{L-1}\times N}
\end{equation}\vspace{-1.5mm}

where $W_L$ are the network weights for the final fully connected layer. Note that the final fully connected layer has a dimensionality of $\Re^{d_{L-1}\times N}$. For every $x$, Eq.~\ref{eq:Grads} is applied $N$ times to obtain $N$ separate $r_I$. 

\paragraph{Structure of Introspective Features} The introspective features in Eq.~\ref{eq:Grads} admit additional structure that provides insight into robustness improvements. Let the final layer contain \(N\) class-specific weight vectors \[ W_L = \{W_{L,1},W_{L,2},\ldots,W_{L,N}\}. \] The introspective feature can be decomposed into class-wise gradients 

\[ r_I = \left[ \nabla_{W_{L,1}}J(y_I,\hat y), \ldots, \nabla_{W_{L,N}}J(y_I,\hat y) \right]. \]

For a well-trained classifier, the gradient is dominated by the relationship between the predicted class \(\hat y\) and the introspective class \(y_I\). Consequently, the remaining class gradients contribute negligibly to the update. Intuitively, the network is not asked to reconsider all classes simultaneously. Rather, it is asked to answer the contrastive question \emph{Why $\hat{y}$ rather than $y_I$?} for every possible \(y_I\). This leads to the observation that each introspective feature captures a contrastive relationship between a pair of classes. Collectively, these features form a holographic representation of the model's internal class boundaries.

\paragraph{Orthogonality of Introspective Questions}  The contrastive nature of introspection produces an approximately orthogonal decomposition of class relationships.~\cite{prabhushankar2022introspective} note the following observation:

\begin{obs}[Introspective Feature Orthogonality in the Final Layer]\label{obs:Introspective_Features}
   For a well-trained classifier, the gradients induced by different introspective classes are approximately pairwise orthogonal under a second-order local approximation of the loss landscape: \[ r_i^\top r_j \approx 0, \qquad i\neq j. \] This implies that each introspective question captures a distinct contrastive direction in the decision space. Consequently, the collection of all introspective features \[ R_x = \{r_1,r_2,\ldots,r_N\} \] provides a decomposition of the prediction into a set of pairwise relationships between the predicted class and every alternative class.
\end{obs}

\paragraph{Robustness Interpretation} The feed-forward prediction is determined primarily by the largest logit value. Therefore, an adversarial perturbation, noise corruption, or distribution shift only needs to alter the relationship between a small number of logits to change the prediction. In contrast, an introspective predictor operates on the collection of all contrastive gradients \[ R_x = \{r_1,r_2,\ldots,r_N\}. \] Changing the final introspective prediction therefore requires simultaneously perturbing multiple pairwise class relationships. Consequently, introspective predictions are empirically observed to be more stable under noise and distribution shift. From the perspective of Chapter~\ref{chap:Robustness}, feed-forward predictions primarily capture primary robustness, while introspective features provide additional information regarding secondary robustness by describing how the representation changes relative to other alternative classes.

\paragraph{Variance Decomposition of Introspective Predictions} Let \(H(\cdot)\) denote an introspective network that predicts from the introspective features \(R_x\). Following~\cite{prabhushankar2022introspective}, the prediction error can be decomposed as 

\[ \mathbb E[(\hat y-y)^2] = \mathrm{Var}(\hat y) - \mathrm{Var}(H(R_x)) + \mathbb E[(H(R_x)-y)^2]. \] 

The first term represents the variance of the original feed-forward classifier. The final term corresponds to the residual prediction error of the introspective network. The middle term quantifies the additional information contributed by introspective features. Therefore, minimizing prediction error is equivalent to maximizing the variance explained by the introspective representation \[ \mathrm{Var}(H(R_x)). \] This interpretation suggests that introspective features act as an additional source of information that is not fully utilized by the feed-forward prediction.

Assuming a local Gaussian approximation of the representation manifold, the variance of the introspective network can be written as \[ \mathrm{Var}(H(R_x)) = R_x^{\top} F^{-1} R_x, \] where \(F\) denotes the Fisher Information Matrix associated with the underlying classifier. The Fisher information quantifies the sensitivity of the model to changes in its parameters~\citep{kwon2020backpropagated}. Consequently, introspective features can be interpreted as measuring how much information each contrastive question contributes to the prediction. This observation creates a connection between introspection and uncertainty quantification. Both operate through the local geometry of the model's loss landscape and both utilize gradients as indicators of model confidence. Introspection explains \emph{why} alternative classes are rejected, while uncertainty quantification characterizes the degree of confidence in that rejection.

\section{Uncertainty Quantification}

\subsection{Need for Uncertainty Quantification}

Observed explanations identify the features that support a prediction. However, explanations alone do not quantify whether the prediction should be trusted. A model may provide a plausible explanation for an incorrect prediction, just as a human may rationalize an incorrect decision. Consequently, transparency requires not only explaining a prediction but also quantifying uncertainty in that prediction. This motivates uncertainty quantification as a complementary post-hoc robustness paradigm. Together, explanations and uncertainty constitute the two primary components of transparency.

Uncertainty quantification (UQ) deals with assigning probabilities regarding decisions made under some unknown states of the system~\citep{evans2004probability}. In statistics, the definition of probability determines what uncertainty needs quantification. Specifically, probability can be defined in two ways. A frequentest definition assigns probability based on occurrences of an event in repeated trials of the experiment. Hence, uncertainty is quantified as a variance in the outcome of a model, given multiple samples of the same input distribution~\cite{mckay1995evaluating}. On the other hand, a bayesian definition assigns probability for model parameters as a function of prior belief and a likelihood function. Likelihood is defined as the degree to which the trained (or given) set of model parameters explain the observed data. Hence, bayesian uncertainty is a function of the variance of a given outcome for the same input under alternative model configurations~\cite{lakshminarayanan2017simple}. The choice of application and experimental setup determines the definition of probability and uncertainty in statistical modeling. 

The dual definitions of probability and uncertainty have permeated multiple facets of deep learning research including experimental design~\cite{kompa2021empirical, rainforth2024modern}, model training and inference~\cite{angelopoulos2021gentle, jospin2022hands}, and applications~\cite{balcan2007margin, kirsch2019batchbald}. In this paper, we are interested in quantifying point-wise \emph{post hoc} uncertainties for trained predictive foundation models. Point-wise implies per-sample uncertainty. \emph{Post hoc} implies the training of the model is unconstrained by uncertainty quantification objective which has shown to reduce the task specific performance~\citep{benkerttransitional}. Predictive neural networks are evaluated to maximize their accuracies on benchmark datasets like ImageNet~\citep{deng2009imagenet}. However, accuracy only indirectly measures the prediction probabilities. The class with the highest probability is selected as the prediction in non-conformal inference, which is the commonly used prediction mechanism. At training, the one-hot ground truth encoding ensures that the model is predicting the true class with $100\%$ probability, leaving no room for uncertainty. As such, \emph{post hoc} uncertainty quantification is a challenging task that requires construction of methods that assign predictive probabilities at inference.

\subsection{Uncertainty Definitions}
\label{subsec:UQ_Definition}
\emph{Post hoc} uncertainty definitions can be grouped into two categories. The first definition is information theoretic while the second is distance-based.

\noindent\textbf{Information-theoretic definitions} Shannon's entropy is a simple definition of uncertainty. Given the task of classifying a datapoint $x$ between $N$ classes, uncertainty is present in the outcome of the prediction and is measured as the entropy $H(x)$. Shannon uncertainty is maximum when there is a uniform probability ($\frac{1}{N}$) of occurrence of each class. A more involved definition of uncertainty is via mutual information. Given the input $x$ and its prediction $y$, mutual information measures the information gain when we are given knowledge of $y$ as opposed to only given $x$. Uncertainty of the data $x$ when given prediction $y$ is the conditional entropy $H(x|y)$. Both these definitions are a result of uncertainties in data sampling and modeling~\citep{gawlikowski2023survey}. A number of relevant techniques in the application of out-of-distribution (OOD) detection utilize the definition of mutual information-based uncertainty to quantify in- vs out-of-distribution of samples~\citep{huang2021importance, lee2023probing}. The authors in~\cite{huang2021importance} backpropagate the KL divergence between a all-hot-vector (vectors of all ones) against the prediction and utilize the gradients and propose the metric GradNorm. This is similar to $H(x) - H(x|y)$ with $H(x)$ being the worst case scenario of equiprobable class probabilities. The authors in~\cite{lee2023probing} term this all-hot-vector as a confounding label and take the energy of gradients as the measure to differentiate between in- and out-of-distribution as well as adversarial samples to propose GradPurview. Both GradNorm and GradPurview are discussed in Section~\ref{chap:Misprediction}. Hence, UQ techniques are frequently used as measures in read teaming applications.

\noindent\textbf{Distance-based definitions} Distance-based uncertainty quantification methods assume that predictive confidence is related to the location of a sample in the learned representation space. Intuitively, samples that lie close to known training representations are expected to be associated with lower uncertainty, while samples that reside far from learned regions of the feature manifold should exhibit higher uncertainty. Unlike information-theoretic approaches that quantify uncertainty through entropy or mutual information, distance-based methods operate directly on the geometry of the representation space. A representative example is Deterministic Uncertainty Quantification (DUQ)~\citep{van2020uncertainty}, which learns class-specific prototypes within a latent space and measures uncertainty using distances between a test representation and these prototypes. Let \(z=f(x)\) denote the representation of a sample and let \(\mu_c\) be the prototype associated with class \(c\). The confidence of the prediction is determined by a radial basis function centered on \(\mu_c\), such that uncertainty increases as the distance \(\|z-\mu_c\|\) grows. This formulation allows uncertainty to be directly tied to the density of the learned representation manifold and naturally supports out-of-distribution detection. More generally, distance-based approaches characterize uncertainty through neighborhood structure~\citep{jiang2018trust} or manifold proximity~\citep{mukhoti2023deep, park2023quantifying}, operating under the assumption that the representation space organizes inputs according to semantic similarity and class membership. Geometric distance is an attractive surrogate for uncertainty in foundation models where explicit probabilistic modeling may be difficult.

\section{Sources of Uncertainty}

Uncertainty in deep learning is commonly studied based on its source~\citep{kendall2017uncertainties, hullermeier2021aleatoric}. Following the probabilistic perspective of predictive modeling, uncertainty arises either from the data itself or from deficiencies in the model used to represent that data. These two sources are known as \emph{aleatoric} and \emph{epistemic} uncertainty respectively.

\paragraph{Aleatoric Uncertainty Quantification} Aleatoric uncertainty refers to uncertainty that originates from the data generating process itself~\citep{gawlikowski2023survey}. It captures the inherent variability present in observations and therefore cannot be eliminated even if the true data distribution is known perfectly. Sources of aleatoric uncertainty include measurement noise, sensor corruption, ambiguous labels, incomplete observations, stochastic processes, and natural variability within the environment~\citep{kendall2017uncertainties}. Consider a training domain \(X\) and a predictive model \(f(\cdot):X\rightarrow Y\). The available training dataset \(D\subset X\) represents a finite and potentially noisy sample from the underlying data distribution. Different observations drawn from the same region of \(X\) may produce different labels due to noise or ambiguity, leading to uncertainty in the corresponding prediction \(f(x)\). Hence, aleatoric uncertainty is often expressed as uncertainty conditioned on observed data, \[ U_A = U(Y|X). \] In image classification, aleatoric uncertainty may arise from motion blur, low illumination, occlusions, or overlapping classes. In medical diagnosis, it may originate from inter-observer disagreement or uncertain annotations. Since this uncertainty is inherent to the data, collecting additional training samples from the same distribution cannot fully eliminate it. Consequently, aleatoric uncertainty is often viewed as the irreducible component of predictive uncertainty~\citep{gal2016dropout, kendall2017uncertainties}.

\paragraph{Epistemic Uncertainty Quantification} Epistemic uncertainty refers to uncertainty arising from the model itself. Unlike aleatoric uncertainty, epistemic uncertainty is a consequence of incomplete knowledge regarding the underlying data distribution and can, in principle, be reduced through additional data, improved architectures, hyperparameter choices, or better learning procedures~\citep{kendall2017uncertainties, hullermeier2021aleatoric}. Let \(f_W(\cdot)\) denote a predictive model parameterized by weights \(W\). During training, only a single realization of the model parameters is obtained, despite the existence of many alternative parameter configurations that may explain the observed data. Epistemic uncertainty measures the variability in predictions across these plausible models. Consequently, it can be viewed as uncertainty over the model parameters, \[ U_E = U(W|D). \] Sources of epistemic uncertainty include limited training data, insufficient coverage of the input distribution, model misspecification, optimization bias, architecture selection, and distribution shift~\citep{gawlikowski2023survey}. For example, a classifier trained only on daytime images may exhibit high epistemic uncertainty when deployed on nighttime images because the corresponding features were not observed during training. Similarly, foundation models operating on previously unseen domains often exhibit elevated epistemic uncertainty despite high confidence in their predictions. From a robustness perspective, epistemic uncertainty is particularly important because it reflects the limitations of the learned representation space. High epistemic uncertainty often indicates that a sample lies outside the effective capacity of the model, requiring the network to extrapolate beyond its learned knowledge. As a result, epistemic uncertainty plays a central role in applications such as out-of-distribution detection, active learning, anomaly detection, and distribution-shift analysis~\citep{gal2016dropout, benkert2023gaussian, lee2022gradient, lee2023probing}.

\section{Uncertainty Quantification Techniques}

As discussed in Section~\ref{subsec:UQ_Definition}, techniques including entropy, mutual information, and distances in the representation space directly quantify uncertainty. However, these quantities are not explicitly optimized during the training of modern deep neural networks. Instead, predictive models are generally trained to maximize task-specific performance objectives. Consequently, the resulting prediction probabilities are often poorly calibrated and may not faithfully represent uncertainty~\citep{guo2017calibration}. This disconnect motivates the development of dedicated uncertainty quantification techniques that estimate confidence post hoc from model outputs, representations, or parameters. Existing approaches differ in their underlying assumptions regarding the source of uncertainty and can be broadly categorized into prediction-based, representation-based, and parameter-based methods. In this section, we review several commonly used techniques including negative log-likelihood, margin-based uncertainty, and Monte-Carlo dropout. We then describe and gradient-based approaches and a case study that connects explainability with uncertainty. 

\subsection{Negative log-likelihood} 
Likelihood measures the goodness-of-fit of a statistical model given a dataset. Given probabilities of $N$ classes for a data point $x$, prediction log-likelihood measures how likely $x$ is assigned a label $P, P\in [1,N]$. During training, the likelihood of the $\text{log }p(y = P|x)$ is increased or the negative log-likelihood function is minimized to obtain the maximum likelihood estimate parameterized by $f(\cdot)$. For a single-output classification task (like in ImageNet dataset with each image associated with a single output label $P$), minimizing cross entropy loss is equivalent to minimizing log-likelihood of the true class $P$ for each image in the dataset $X$, i.e the cost function $J(\cdot) = - \text{log } p_\theta (P|X)$. This translates to choosing the best neural network $f(\cdot)$ that minimizes the negative log-likelihood at each epoch. Gradient descent-based training strategies update randomly initialized models to an optimal model solution. At inference, for a trained model $f(\cdot)$, log-likelihood measures the probability of the considered class as a function of all other classes. Higher the log-likelihood, less is the uncertainty. Inversely, lower the negative log-likelihood, lower is the uncertainty. 

\subsection{Margin as uncertainty} 
The authors in~\cite{crammer2002margin} define two types of margins, both of which allow margins to be treated as confidence measures of predictions~\cite{gilad2004margin}. The commonly used definition is sample-margin which measures the distance between a given sample and the decision boundary. This is used during training of algorithms like support vector machines. An alternative definition is \emph{hypothesis-margin}. Given a data sample $x$ and it's label $P$, hypothesis-margin measures the distance between the current predicted class to the boundary of the nearest alternative class $Q$. In the context of AdaBoost, hypothesis-margin is defined as \emph{'the difference between the weight assigned to the correct label and the maximal weight assigned to any single incorrect label}~\cite{bartlett1998boosting}. Hypothesis-margins are used as uncertainty measures in active learning as the difference between the predicted and nearest logits~\cite{balcan2007margin} or the difference between the predicted and nearest probabilities~\cite{benkert2023gaussian}. 

\subsection{Dropout as Uncertainty}

While negative log-likelihood and margin-based approaches estimate uncertainty directly from model predictions, another class of methods quantifies uncertainty through variability in the model itself.~\cite{gal2016dropout} show that dropout can be interpreted as an approximate Bayesian inference procedure, where multiple stochastic forward passes through a network correspond to sampling from an approximate posterior distribution over model parameters~\citep{lakshminarayanan2017simple}. Given a trained network \(f_W(\cdot)\) and an input \(x\), dropout is applied at inference to generate \(T\) stochastic predictions 

\[ \hat y_t = f_{W_t}(x), \qquad t\in\{1,\ldots,T\}, \] 

where \(W_t\) denotes a realization of the network parameters induced by a dropout mask. Predictive uncertainty is then quantified using the variance across these stochastic predictions, 

\[ U_{\mathrm{MC}} = \mathrm{Var} \left( \{\hat y_1,\hat y_2,\ldots,\hat y_T\} \right). \] 

Intuitively, predictions that remain consistent across different dropout realizations correspond to low uncertainty, whereas large disagreement between sampled predictions indicates that the model has not learned a stable decision boundary for the input. Consequently, Monte-Carlo dropout provides an estimate of epistemic uncertainty by measuring the sensitivity of predictions to plausible model configurations~\citep{gal2016dropout}. Since it requires no modification to training and can be applied post hoc to existing architectures, Monte-Carlo dropout is one of the most widely adopted uncertainty quantification techniques in deep learning.

\section{Gradients as Uncertainty Features} 

Information-theoretic and distance-based definitions of uncertainty approach the same problem from complementary perspectives. Information-theoretic methods characterize uncertainty through probability distributions and quantities such as entropy or mutual information. Distance-based methods characterize uncertainty through the geometry of the representation space, where uncertainty increases as samples move farther from known semantic regions.

Gradients unify the two viewpoints. During training, gradients provide a measurable change in the network parameters. A loss function is backpropagated across the network and the network parameters are updated until a local minima is reached~\cite{rumelhart1986learning}. Recently, a number of works have used gradients as features during inference to characterize data as a function of network weights. This characterizations has shown promising results in disparate applications including novelty~\citep{kwon2020novelty}, anomaly~\citep{kwon2020backpropagated}, and adversarial image detection~\citep{lee2022gradient}, severity detection~\citep{kokilepersaud2022gradient}, image quality assessment~\citep{kwon2019distorted}, and human visual saliency detection~\citep{sun2020implicit}. A number of theories as to their efficacy has been put forward including neurobiological~\citep{prabhushankar2023stochastic}, behavioral~\citep{prabhushankar2022introspective}, and reasoning-based~\citep{prabhushankar2021contrastive}. In this section, we adopt the interpretation of gradients as encoding the uncertainty of a loss function~\citep{lee2023probing}. This connection is formalized through the Fisher Information Matrix (FIM).

\paragraph{Empirical Fisher Information}
Fisher information matrix (FIM) quantifies the amount of information carried by an unknown data set regarding some statistic of the model parameters. In continual learning, fisher information is used for elastic weight consolidation (EWC) to prevent catastrophic forgetting~\citep{kirkpatrick2017overcoming}. While the original definition of FIM quantifies the sensitivity of the likelihood function, alternative definitions of FIM using the loss functions have shown that F is equivalent to the second derivative of the loss near the maximum likelihood estimate. Note that FIM measures the sensitivity of the loss function to changes in the parameters. This is opposed to secondary robustness where the sensitivity of the outputs is measured against changes in data.

Consider a predictive model \(f_W(\cdot)\) parameterized by weights \(W\) that estimates the posterior distribution \(p(y|x,W)\). The score function is defined as:

\[ s(W|x) = \nabla_W \log p(y|x,W), \] 
and the Fisher Information Matrix is given by 
\[ F = \mathbb E \left[ s(W|x)s(W|x)^{\top} \right]. \] 

The Fisher Information measures the sensitivity of the predictive distribution to infinitesimal changes in the model parameters. Consequently, it simultaneously captures a probabilistic quantity through the likelihood function and a geometric quantity through the local curvature of the loss landscape. Under regularity conditions, the Fisher Information coincides with the expected Hessian of the negative log-likelihood and therefore characterizes the local geometry of the learned manifold~\citep{hullermeier2021aleatoric}.

The relationship between Fisher Information and uncertainty can be understood from both perspectives introduced in Section~\ref{subsec:UQ_Definition}. From an information-theoretic viewpoint, larger Fisher Information indicates that observations provide greater information regarding the model parameters and therefore correspond to lower uncertainty. From a geometric viewpoint, the inverse Fisher Information approximates the local covariance of the parameter distribution and can be interpreted as a distance metric on the representation manifold. Thus, gradients provide a mechanism for connecting likelihood-based uncertainty with representation-space uncertainty. Several uncertainty quantification techniques exploit this interpretation. Gradient-based methods such as GradNorm~\citep{huang2021importance}, GradPurview~\citep{lee2023probing}, and GradTrust~\citep{prabhushankar2024counterfactual} measure uncertainty by examining the magnitude, energy, or variance of gradients induced by a test sample. Intuitively, samples that require large parameter updates correspond to regions where the model possesses limited knowledge, leading to higher uncertainty. Conversely, samples that induce stable and consistent gradients are generally associated with lower uncertainty. This perspective is particularly relevant to transparency-based robustness. As discussed in Section~\ref{sec:Introspection}, introspective features are themselves gradients with respect to alternative hypotheses. Consequently, the same gradients used to answer the question \emph{`Why $\hat{y}$ rather than $y_I$?'} can also be used to quantify confidence in that decision. Gradient-based uncertainty therefore provides a connection between explainability and uncertainty quantification, allowing transparency and robustness to be analyzed within a common geometric framework.

\section{Case Study: Uncertainty in Visual Explanation}

Gradient-based explainability methods identify image regions that support a model prediction. These explanations are frequently used to justify decisions, diagnose model failures, and support human-in-the- loop deployment. Consequently, uncertainty in the explanation may be equally important as uncertainty in the prediction itself. An explanation that attributes a prediction to unstable or inconsistent features may reduce the trustworthiness of the explanation, even if the original prediction remains unchanged.

\begin{figure}
\begin{center}
\minipage{\textwidth}%
\includegraphics[width=\linewidth]{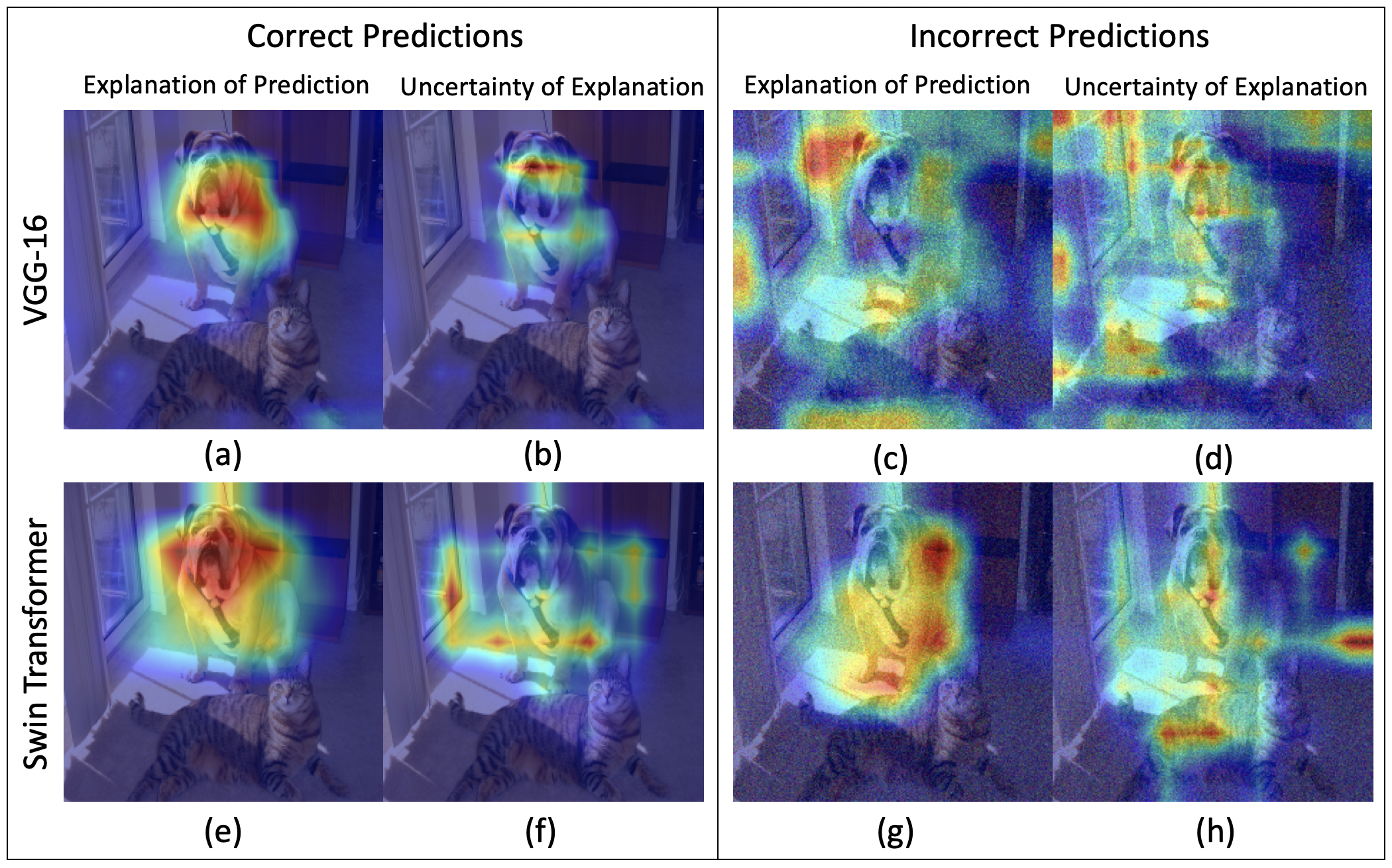}
\endminipage
\vspace{-1.5mm}
\caption{Explanations and VOICE uncertainty adapted from~\cite{prabhushankar2024counterfactual}. GradCAM~\citep{selvaraju2017grad} explanations and the proposed uncertainty visualization. Top row are results obtained on VGG-16~\citep{simonyan2014very} while bottom row are results obtained on Swin Transformer~\citep{liu2021swin}. Figs. (a), (b), (e), and (f) are obtained on a clean image where both VGG-16 and Swin Transformer predict correctly while Figs. (c), (d), (g), and (h) are results on noisy image where both networks predict incorrectly.}\label{fig:VOICE}\vspace{-5mm}
\end{center}
\end{figure}

\cite{prabhushankar2024voice} investigate this problem through Variance of Induced Contrastive Explanations (VOICE), a framework for quantifying uncertainty in gradient-based explanations. VOICE begins with the observation that most explainability methods are deterministic approximations of a potentially uncertain predictive process. Small perturbations to the input may produce substantially different explanatory maps despite producing similar prediction scores. Therefore, the stability of an explanation under perturbations provides a measure of explanatory uncertainty. Figure~\ref{fig:VOICE} demonstrates this effect under increasing noise levels. Explanatory maps initially highlight stable semantic features but become inconsistent as noise increases. The associated uncertainty score rises monotonically, indicating that explanatory uncertainty is sensitive to degradation of the underlying representation space. This behavior is analogous to epistemic uncertainty, where uncertainty increases as the model moves away from regions well-supported by training data.

Consider an input image \(x\), a trained model \(f(\cdot)\), and an explanatory technique \(E(\cdot)\). Let \[ M = E(x,f) \] denote the explanatory map associated with the prediction. A set of perturbed samples \[ x_i = x + \delta_i, \qquad i\in\{1,\ldots,N\}, \] is generated using admissible perturbations \(\delta_i\), and the corresponding explanatory maps \[ M_i = E(x_i,f) \] are obtained. Uncertainty is then measured through the variance of the resulting explanatory maps, 

\[ U_E = \mathrm{Var} \left( M_1,M_2,\ldots,M_N \right). \] 

Explanations that remain stable across perturbations exhibit low uncertainty, whereas explanations that shift substantially under small perturbations exhibit high uncertainty. The key implication of VOICE is that transparency itself may be uncertain. Traditional uncertainty quantification focuses on predictions, while explainability focuses on identifying supporting features. VOICE demonstrates that both quantities should be considered simultaneously. A robust explanation should not only identify relevant features but should also remain stable under admissible perturbations.

\chapter{Conclusion and Socio-technical Robustness}
\label{chap:Conclusion}
The transformative potential of foundation models is well recognized to the extent that AI is termed the \emph{new electricity}~\citep{ng2018ai}. In this section, we discuss the future trends in robustness research, seminal techniques for robustness research, ethics of deployment, and conclude with socio-technical robustness. 

\section{Research Trends}
\label{sec:Robustness_Conclusion}

\subsection{Mechanistic interpretability} 

Mechanistic interpretability is a research direction that promotes transparency in neural networks by reverse-engineering the internal computations that give rise to model behavior~\citep{olah2020zoom}. Conventional explainability methods from Chapter~\ref{chap:Explainability} often identify input features, saliency regions, or examples associated with a decision. Mechanistic interpretability identifies the existence of internal circuits that implement the decision procedure~\citep{elhage2021mathematical}. For instance, within the context of transformer models, mechanistic interpretability treats the model as a collection of interacting computational modules whose roles can be studied through activation patching, causal tracing, ablations, feature visualization, and circuit discovery \citep{rai2024practical}. Hence, mechanistic
interpretability explains the internal components that transform inputs to the final prediction.

Mechanistic interpretability moves the filed of xAI from analyzing individual neurons to analyzing distributed features and circuits. Individual neurons are often
\emph{polysemantic}, meaning that a single neuron may activate for multiple unrelated concepts, which limits neuron-level explanations~\citep{elhage2022toy}. The superposition hypothesis proposes that models can represent more features than they have explicit dimensions by encoding features as overlapping directions in activation space. This has motivated dictionary-learning methods that attempt to recover more monosemantic, human-interpretable features from model activations, even in production-scale transformer models~\citep{templeton2026scaling}. Some of these features can be causally manipulated to steer model behavior. These developments position mechanistic interpretability as a bridge between interpretability, model debugging, robustness, and AI safety. However, the field remains methodologically challenging since simplified circuit explanations may not fully capture model computations, and evaluating the faithfulness of a mechanistic explanation is still an open problem~\citep{sharkey2025open}. While mechanistic interpretability has found some success in language models, its utility in vision models is more limited~\citep{zimmermann2023scale}.~\cite{zimmermann2023scale} specifically state that the older CNN models are more mechanistically interpretable than the larger state-of-the-art vision transformers. Model complexity, dataset size and diversity, and evolving computational blocks within architectures are a challenge for circuit-based mechanistic interpretability.

\subsection{Antifragility and Continual Learning}

\cite{taleb2014antifragile} describes the concept of \emph{antifragile systems} as systems that gain from uncertainty and adversaries rather than merely resist or recover from it. Antifragility is a research direction that extends robustness and resilience by designing systems that improve through exposure to uncertainty, variability, errors, and disorder. A robust system maintains its performance under a bounded disturbance, while a resilient system recovers after its performance has deteriorated. An antifragile system instead uses information obtained from the disturbance to improve its future behavior. Therefore, antifragility introduces a temporal dimension to robustness: a system should become better prepared for future disturbances after encountering previous ones. Deployment environments may introduce new sensors, imaging protocols, geographic regions, weather conditions, demographic groups, object categories, or adversarial strategies that were not adequately represented during pretraining. Conventional robustness methods attempt to preserve model performance under a predefined set of perturbations or distribution shifts. However, such guarantees are limited by the threat models, perturbation sets, and benchmarks selected during evaluation. Antifragility instead treats unfamiliar or difficult deployment conditions as a source of information that can expand the model's operational competence over time. 

Note that antifragility should not be interpreted as online parameter updates. Naive adaptation can amplify spurious correlations, learn from poisoned observations, produce catastrophic forgetting, or deteriorate performance on previously learned domains. Rather, an antifragile system requires a controlled learning loop consisting of: (i) detection of a disturbance or failure; (ii) characterization of whether the disturbance is informative, harmful, or adversarial; (iii) containment of its immediate consequences; (iv) incorporation of validated information into the model or its surrounding system; and (v) verification that the resulting update improves performance without compromising previously established capabilities. Thus, antifragility is a property of the complete learning and deployment system, including the model, memory, monitoring, human oversight, and update policy. Several existing research areas provide partial mechanisms for antifragile learning. This includes formalizing antifragility through a regret-based view and identifying continual learning, meta-learning, safe learning, online learning, adversarial training, and foundation-model memory as possible computational pathways~\citep{jin2025position, jin2024preparing}. Continual learning enables a model to acquire knowledge from sequentially arriving domains while limiting catastrophic forgetting. Test-time adaptation allows model statistics or parameters to respond to unlabeled deployment data. Active learning and human-in-the-loop learning direct annotation resources toward uncertain or high-value failure cases. Meta-learning seeks representations that can adapt rapidly from limited observations, while online learning studies decisions and regret under changing environments. Adversarial training and red teaming can function as controlled stress exposure by identifying model weaknesses and incorporating validated failures into subsequent training. Retrieval and episodic memory may further allow a foundation model to retain information about rare events without repeatedly modifying all pretrained parameters. 

In foundation models, antifragile mechanisms motivate several research trends. First, a model should distinguish a meaningful distribution shift from temporary sensor noise or malicious data poisoning before initiating adaptation. Second, the system should decide whether adaptation should occur in the model parameters, normalization statistics, task-specific head, external memory, retrieval index, or decision policy. Third, improvements should transfer beyond the individual failure that triggered the update. For example, learning from a segmentation failure caused by one previously unseen imaging condition should ideally improve performance across related conditions rather than memorize a single sample. Fourth, antifragility should be evaluated over sequences of disturbances instead of a single static test set. Relevant measures may include recovery time, improvement after repeated exposure, forward transfer to unseen disturbances, retention of previous capabilities, calibration after adaptation, and the cumulative regret incurred as the environment changes. 

Antifragility also introduces safety and governance challenges. A system that learns from disorder may become more capable without necessarily becoming more aligned, fair, or secure. Deployment feedback can contain biased labels, coordinated manipulation, adversarial triggers, or observations from overrepresented users. Furthermore, the same adaptive mechanism that improves performance under benign distribution shift could allow an attacker to steer the model. Antifragile adaptation should therefore be bounded by access control, provenance checks, confidence and novelty thresholds, protected replay data, rollback mechanisms, and independent evaluation before model updates are promoted to production. High-impact applications may require human approval so that candidate updates can be compared with the deployed model without immediately affecting users. Antifragility consequently complements, rather than replaces, robustness. Robustness limits the immediate effect of expected disturbances and antifragility uses validated experience to improve the system's capacity to handle subsequent disturbances. Nevertheless, antifragility remains an emerging research concept rather than an established property of contemporary foundation models. Developing formal definitions, standardized sequential benchmarks, safe adaptation mechanisms, and governance procedures for learning from operational failures represents an important direction for future robustness research.

\subsection{Multimodal Robustness} 
\label{subsec:multimodal_promptable_robustness} 

Multimodal foundation models integrate text and visual information with audio, depth, physiological signals, and other sensor modalities~\citep{kaviani2025hierarchical}. Promptable models further allow users to specify a task or target through textual descriptions, points, bounding boxes, masks, reference images, or combinations of these inputs. This transition from task-specific prediction to multimodal and prompt-conditioned inference has enabled a single foundation model to support classification, retrieval, visual question answering, grounding, segmentation, tracking, and generation . However, it also changes the meaning of robustness. The output of a promptable system depends not only on the visual input and model parameters, but also on the prompt modality, prompt quality, fusion mechanism, interaction history, and agreement among the available modalities. For a multimodal system with inputs $\mathbf{x}^{(1)}, \ldots, \mathbf{x}^{(M)}$ and prompt $\mathbf{p}$, robustness can be expressed as the preservation of a valid task output under meaning-preserving perturbations to one or more modalities: 

\begin{equation} 
f\!\left( \mathbf{x}^{(1)} + \boldsymbol{\delta}^{(1)}, \ldots, \mathbf{x}^{(M)} + \boldsymbol{\delta}^{(M)}, \mathbf{p} + \boldsymbol{\delta}_{p} \right) \approx f\!\left( \mathbf{x}^{(1)}, \ldots, \mathbf{x}^{(M)}, \mathbf{p} \right), 
\end{equation} 

where $\boldsymbol{\delta}^{(m)}$ denotes a permissible perturbation to modality $m$ and $\boldsymbol{\delta}_{p}$ denotes a perturbation that preserves the intended meaning of the prompt. Unlike unimodal robustness, this definition must account for interactions among perturbations. A small change to an image may be inconsequential under one text prompt but decisive under another, and individually benign perturbations to image and text may jointly produce a large output change. Consequently, modality-wise robustness is not sufficient to guarantee robustness of the fused system. Prompt robustness requires the system to produce semantically consistent predictions when different prompts express the same intent. 

Multimodal models introduce additional failure modes through feature fusion and cross-modal alignment. A system may exhibit \emph{modal dominance}~\citep{kim2026information}, where one modality overwhelms the others, or \emph{modal collapse}~\citep{kim2026countering}, where the fused representation effectively ignores information from one or more modalities. In vision-language models, linguistic priors may dominate weak or ambiguous visual evidence~\citep{kim2025multi}. Conversely, highly salient visual features may prevent the model from following a valid textual instruction. Robust multimodal fusion should preserve complementary evidence while identifying conflicts. This is especially important when modalities differ in information parity.

\section{Seminal Techniques for Robust Deep Learning} 
\label{sec:Robustness_Intro_Robustness}

A number of techniques in the training phase have contributed to deep learning models becoming more robust. We highlight the following advances in chronological order. Note that in addition to promoting robustness, the following techniques are seminal works in deep learning research:  

\begin{itemize}
    \item Data augmentations:~\cite{krizhevsky2012imagenet} developed AlexNet, the first large scale convolutional neural network in 2011. This neural network is trained on the ImageNet dataset~\citep{deng2009imagenet}, consisting of 1.4 million images. In addition,~\cite{krizhevsky2012imagenet} used the concept of \emph{data augmentations}, where small perturbations and intelligent transformations change the data. These include rotations, color jitter, random cropping and other transformations of the data. Such augmentations, that traditionally validate robustness, are included within the training data.
    \item Dropout: In addition to data augmentations,~\cite{krizhevsky2012imagenet} used dropout during training as a means of regularization. Dropout takes a random fraction of neurons at every epoch and sets their outputs to zero. Hence, the model becomes more resilient by searching for alternate paths within the architecture to arrive at the decision and prevents overfitting~\citep{srivastava2014dropout}. Other interpretations of dropout, including ensemble learning and uncertainty quantification~\citep{gal2016dropout}, all aid in learning robust models.
    \item Skip connections:~\cite{he2016deep} introduced skip connections where early layer outputs are added to the current layer outputs to construct Residual Network architectures, with more than $150$ hidden layers. The justification for utilizing skip connections is to mitigate the vanishing gradients problem in deep architectures. In addition, the mutual information between the original input and the latent representations is increased, which directly promotes primary robustness.
\end{itemize}

\section{Ethical Considerations of Robust Deployment}

With higher societal adoption, and AI being used in increasingly sensitive big data analytics, it is imperative to protect the public from non-robust and risky systems. The EU's AIA is amended based on risk assessments. The act defines risk tiers for the public and asks for increased vigilance based on these tiers. A key factor is explainability, transparency, and uncertainty applications as described in Chapter~\ref{chap:Explainability}. We conclude by looking at other robustness-specific applications that aid responsible deployment of foundation models.

\paragraph{Reproducibility} assumes that a model can be trained using the same data and training procedures to produce the same (or very similar) outputs or model parameters. The nature of deep learning algorithms is such that the same training procedure when applied on random weight initialization may lead to different model parameters, even when accounting for comparable test performance. This is termed \emph{underspecification} in deep learning literature~\citep{d2022underspecification}. Underspecification occurs when multiple models may produce the same performance on held-out test sets but vary when deployed. In some cases, underspecification is used to quantify the uncertainty of underlying data~\citep{benkert2024effective}.

\paragraph{Fairness} is a research filed dealing with guaranteeing equal performance among different subgroups or classes within data.~\cite{ma2022tradeoff} observes a trade-off between fairness and adversarial robustness. Adversarial training, a common solution to imbue deep models with adversarial robustness leads to wide disparity within class accuracies. This leads to the emergence of robust fairness research wherein, robustness is achieved without compromising subgroup fairness. However, a required research direction is in ensuring fairness for data drift during deployment.

\paragraph{Accountability} Post-deployment robustness evolve as environments, users, and adversaries adapt; NIST emphasizes that laboratory measurements may differ from operational behavior and that risk should be tracked throughout the lifecycle~\citep{NIST_AIRMF_100_1}. Accountability refers to legal rights afforded to consumers of AI-driven models. The European Union's General Data Protection Regulation (GDPR)~\citep{voigt2017eu} articulates that the responsibility of model outputs lies with the model's creators. Additionally, GDPR mandates that organizations that create and deploy AI models must appoint a compliance officer who demonstrates to GDPR that the organization as well as its employees are in compliance with the ethics principles. Organizations should maintain an operational governance cadence (e.g., periodic reviews) that adjudicates incidents, approves model updates, and revises policies when misuse or emergent harms occur~\citep{NIST_AIRMF_100_1}. Incident response should explicitly include failure classes such as spoofing attempts, capture-quality failures, and suspected backdoor activations~\citep{AVID2023V005,Gu2017BadNets}. As foundation models are repurposed or scaled to new settings, deployers should re-assess context variables (new sensors, new populations, new lighting/weather regimes) and re-identify impacted communities~\citep{NIST_AIRMF_100_1,NIST_FRVT_8280}. This step is essential to avoid performance degradation under distribution shift~\citep{Hendrycks2019ImageNetC}.

\paragraph{Privacy} Additionally, GDPR~\citep{voigt2017eu} provides specific data protection guarantees to consumers who are utilizing the deployed model. These rights include: (i) right to be informed, (ii) right of access, (iii) right to rectification, (iii) right to erasure, (iv) right to restrict processing, (v) right to data portability, (vi) right to object, and (vii) rights in relation to automated decision making and profiling. Note that a number of these rights are compliance-based and present logistical solutions to the organizations. However, the \emph{right to erasure} (also termed right be forgotten in Recital 66 of GDPR) has given rise to the application of Machine Unlearning~\citep{bourtoule2021machine} where models that are trained on retroactively private data are induced to forget such data. Offensively, membership inference attacks~\citep{hu2022membership} are used to gauge whether a given data record is used to train a given model. This may lead to training data breaches thereby compromising the privacy of individuals. For instance, participants in clinical trials may have their medical condition and health records compromised, even if model training were HIPPA compliant.

\paragraph{Feedback and Monitoring}~\cite{radanliev2024ethics} make the case that it is incumbent on the model development companies to constantly monitor their deployed models to ensure that all ethical principles including privacy, security, fairness, and accountability are maintained. Specifically, they identify conscientious AI integration across business practices to mitigate prejudiced-based biases during deployment due to socioeconomic, class, gender, color, and other factors. Red teaming and auditing must be regular practices within organizations. Additionally, deployment companies must take regular feedback from consumers and should make required and transparent changes, both in the product and organizational structure whenever necessary. Operational monitoring should include: (i) drift and corruption indicators (changes in image quality statistics, corruption-like patterns); (ii) subgroup performance monitoring where permitted; (iii) security signals (spoofing attempts, anomalous access, repeated near-threshold trials); and (iv) human-factors telemetry (override rates, appeal rates, and error discovery latency) \cite{NIST_AIRMF_100_1,NIST_FRVT_8280,AVID2023V005}. Where privacy is a concern, deployers should audit for information leakage risks and apply mitigations appropriate to the threat model~\citep{hu2022membership,ChoquetteChoo2021LabelOnly}. When monitoring detects failures, deployers should take corrective actions that may include: (i) updating capture policies or user training; (ii) tightening thresholds or adding secondary checks; (iii) patching model versions or rolling back to known-safe checkpoints; and (iv) conducting targeted red-team exercises focused on observed real-world tactics (e.g., camera-interface spoofing or trigger-like patterns). Continuous improvement should be reflected in updated documentation and communicated to operators to prevent recurrent misuse \cite{NIST_AIRMF_100_1}.

\paragraph{Cybersecurity} AI models are extensively used in cybersecurity applications to ensure data privacy and model defense. However, on the offensive side, cybercriminals use generative AI to attack digital infrastructure including phishing emails, imperceptible malware, deepfakes, adversarial attacks (data poisoning, backdoor attacks), and identity theft. Locally-run generative AI algorithms may not be subject to compliance monitoring and hence, these offensive threats have the potential to be deployed on a massive scale.~\cite{sikos2025generative} differentiates defensive and offensive generative AI and specifically discusses criminal LLMs. In the US, research expenditure into cybersecurity is set to increase from USD $2.45$ Billion in 2024 to USD $23.3$ Billion in 2034~\citep{Markets_2025}. This marks a compound annual growth rate (CAGR) of $25.83\%$. This research expenditure includes adversarial defense, insider threat detection, and network security.

\paragraph{Human-AI Interaction Robustness.} Interaction robustness extends beyond primary and secondary robustness from Section~\ref{chap:Robustness}. NIST AI RMF specifically indicates the need for human-AI interaction robustness as a required research trend. Humans may suffer from overreliance on AI systems, cognitive bias, and automation bias \cite{NIST_AIRMF_100_1}. Additionally, with multiple stages of foundation model workflow, human roles and responsibilities in human-in-the-loop decision making needs to be clearly defined and differentiated. While AI red teaming from Chapter~\ref{chap:Misprediction} discusses adversaries and defenses to model behavior, attacks that target the physical world or the human-in-the-loop require further research~\citep{eykholt2018robust,sharif2016accessorize}.

\section{Socio-Technical and Interaction Robustness in Foundation Models}
\label{subsec:sociotechnical_robustness}

Foundation models are increasingly homogenized and used in everyday applications leading to \emph{socio-technical robustness} issues. Socio-technical robustness refers to the ability of the overall system to remain reliable, stable, sensitive, and resilient under real-world usage, where failures can arise from the interaction between AI systems and human behavior. The National Institute of Standards and Technology (NIST) in the US characterizes the risks in socio-technical systems as the interplay of model behavior within deployment context under human assumptions about model performance in its AI Risk Management Framework (RMF)~\cite{NIST_AIRMF_100_1}. Specifically, NIST states that \emph{`AI risks – and benefits – can emerge from the interplay of technical aspects combined with societal factors related to how a system is used, its interactions with other AI systems, who operates it, and the social context in which it is deployed.'} In this section, we describe interaction-based robustness based on NIST's definition of responsible AI: \emph{`Responsible AI is meant to result in technology that is also equitable and accountable. The expectation is that organizational practices are carried out in accord with “professional responsibility,” defined by ISO (International Organization for Standardization) as an approach that “aims to ensure that professionals who design, develop, or deploy AI systems and applications or AI-based products or systems, recognize their unique position to exert influence on people, society, and the future of AI'}. While GDPR specifically assigns accountability compliance officers, NIST's AI RMF is voluntary, non-sector-specific, and use-case agnostic. As such, the RMF provides four principles for socio-technical systems including GOVERN, MAP, MEASURE, and MANAGE. 

\paragraph{GOVERN: Roles, policies, and human oversight}
Deployers should assign accountable owners for model performance, safety, and security, and define human-oversight requirements for high-impact decisions (e.g., ``human review required'' thresholds; escalation pathways). In biometric or safety-critical vision, governance should explicitly define acceptable error trade-offs and fail-safe behaviors (e.g., conservative rejection on low-quality captures).

\paragraph{MAP: Context and stakeholder mapping}
Deployment should document the operational context (sensors, lighting, geography, demographics, task criticality) and identify impacted groups that may not be direct users. For foundation models, this mapping should include known shift factors (weather, motion blur, camera angle) and the end-to-end workflow where perception outputs influence decisions.

\paragraph{MEASURE: Acceptance criteria with socio-technical metrics}
Beyond standard accuracy, deployment readiness should include: (i) robustness under common corruptions and perturbations; (ii) subgroup performance evaluation where relevant; and (iii) human-factors measures such as operator calibration (appropriate trust), override/appeal pathways, and time-to-resolution under uncertainty.

\paragraph{MANAGE: Controls for interaction, workflow, and security}
Deployers should implement layered mitigations: (i) sensor integrity checks and capture-quality gating; (ii) rate limits and authentication around inference endpoints; (iii) conservative decision policies or abstention under low confidence; and (iv) compensating controls (secondary verification, multi-sensor corroboration) where physical attacks are plausible. For model supply-chain risk, deployers should verify provenance, apply secure model packaging, and test for backdoors/triggers when using third-party weights or outsourced training~\citep{Gu2017BadNets}.

\cite{NIST_AIRMF_100_1} identifies that socio-technical robustness requires accounting for multiple stakeholders across deployment and operations:
\begin{itemize}
    \item \textbf{Model providers and maintainers:} developers of foundation models, fine-tuners, and those producing model updates or adapters, whose design choices constrain downstream use.
    \item \textbf{Deployers and operators:} product owners, MLOps/platform teams, safety engineers, and security teams responsible for integration, access control, monitoring, and incident response.
    \item \textbf{End users:} analysts, clinicians, inspectors, or consumers interacting with model outputs; their mental models and incentives shape error propagation.
    \item \textbf{Impacted parties (often non-users):} individuals and communities subject to model-mediated decisions (e.g., biometric subjects, surveilled populations), who may experience harms without direct system access.
    \item \textbf{Oversight ecosystem:} auditors, regulators, and external assessors who evaluate performance differentials, safety claims, and accountability evidence.
\end{itemize}

For foundation models, many consequential failures occur at socio-technical interfaces:
\begin{enumerate}
    \item \textbf{Physical adversarial manipulations of objects/scenes:} perturbations that remain effective under viewpoint and environmental variation (e.g., modified road signs)~\citep{eykholt2018robust}.
    \item \textbf{Wearable or accessory attacks in biometrics:} physically realizable attacks such as adversarial eyeglass frames that evade or impersonate identities~\citep{sharif2016accessorize}.
    \item \textbf{Sensor and camera-interface attacks:} attacks that spoof or hijack camera inputs to bypass face authentication, enabling privileged access and fraud~\citep{AVID2023V005}.
    \item \textbf{Model supply-chain and backdoor attacks:} compromised pretraining or outsourced training that implants triggers (e.g., sticker triggers) while preserving validation accuracy~\citep{Gu2017BadNets}.
    \item \textbf{Distribution shift and common corruptions:} non-adversarial but operationally realistic degradations (blur, noise, weather) that reduce performance and can mislead operators~\citep{Hendrycks2019ImageNetC}.
    \item \textbf{Demographic performance differentials:} accuracy variations across demographic groups, which can amplify downstream harms in high-stakes deployments~\citep{Buolamwini2018GenderShades}.
    \item \textbf{Privacy leakage through model behavior:} inference attacks that determine whether specific records were used in training (membership inference), which is relevant when VFMs are trained on sensitive imagery~\citep{Shokri2017Membership,ChoquetteChoo2021LabelOnly}.
\end{enumerate}

\section{Beyond Robustness: Acceptance and Adoption Trends}

A key indicator of AI acceptance is its adoption in safety-critical applications. The long-term value of a foundation model also depends on whether individuals, organizations, and institutions are willing to adopt it in real-world settings. Acceptance and adoption therefore provide complementary, system-level indicators of robustness. A model that performs well on static benchmarks but is repeatedly rejected by users, withdrawn from deployment, or restricted by regulators cannot be considered operationally robust. Conversely, sustained use across heterogeneous environments may provide evidence that the surrounding socio-technical system can tolerate routine variability, although adoption alone does not establish that the underlying model is safe, fair, or technically robust. The relationship between robustness and adoption is bidirectional. Robust systems are more likely to be trusted and adopted, while widespread adoption exposes systems to a larger range of users, environments, sensors, and failure conditions. Deployment at scale consequently provides evidence that is unavailable from laboratory evaluation, including information about distribution shift, user behavior, organizational integration, and rare failures. At the same time, adoption increases the number of people exposed to model errors and may amplify harms when monitoring, accountability, and recovery mechanisms are inadequate. Acceptance and adoption should therefore be interpreted as evidence about the operational maturity of the complete AI-enabled system rather than as direct measures of model correctness. The statistics presented in this section are taken from the Stanford 2025 AI Index~\citep{StanfordAIIndex2025}.

\subsection{Operational Adoption} 
\label{subsec:operational_adoption} 

The movement of AI from research environments into routine operations indicates that organizations increasingly perceive its benefits. According to the Stanford 2025 AI Index Report~\citep{StanfordAIIndex2025}, the proportion of surveyed organizations reporting the use of AI increased from 55\% in 2023 to 78\% in 2024. However, organizational adoption may be motivated by anticipated productivity gains, competitive pressure, or falling deployment costs, and should not be interpreted as proof that all adopted systems possess adequate robustness guarantees. Adoption in safety-critical and physically grounded applications provides a stronger, although still incomplete, indicator of operational confidence. In healthcare, the number of AI-enabled medical devices authorized by the U.S. Food and Drug Administration increased from six in 2015 to 223 in 2023 \cite{StanfordAIIndex2025}. Medical deployment requires models to function within regulated workflows involving clinicians, patients, imaging devices, data-management systems, and institutional oversight. The growth in authorized devices therefore reflects not only advances in model performance but also the development of evaluation, documentation, and risk-management processes around AI-enabled systems. Transportation provides another example of the relationship between robustness and adoption. The 2025 AI Index reports that Waymo provided more than 150,000 autonomous rides per week, while autonomous transportation services were also expanding in China \cite{StanfordAIIndex2025}. Such systems depend heavily on vision foundation models and related perception components operating under variations in illumination, weather, road geometry, traffic behavior, sensor quality, and geographic context. Continued deployment provides evidence of system-level reliability within a defined operational design domain. The economic resources devoted to AI provide an additional measure of institutional commitment. U.S. private investment in AI reached approximately \$109.1 billion in 2024, compared with \$9.3 billion in China and \$4.5 billion in the United Kingdom. Global private investment in generative AI reached \$33.9 billion, representing an increase of 18.7\% from 2023~\citep{StanfordAIIndex2025}. Investment does not demonstrate robustness directly. However, sustained investment supports the infrastructure required for deployment, including evaluation, monitoring, cybersecurity, documentation, and incident response. It also indicates that organizations expect AI systems to remain valuable under operational constraints rather than only under benchmark conditions.
 
\subsection{Research Adoption} 
\label{subsec:research_acceptance} 

Acceptance is also reflected in the growing integration of AI into scientific research. Between 2013 and 2023, the annual number of AI-related publications increased from approximately 102,000 to more than 242,000, while AI's share of computer-science publications increased from 21.6\% to 41.8\%. The growth of AI research across scientific disciplines indicates that AI methods are increasingly viewed as reusable scientific instruments rather than as isolated computational techniques. The development of highly visible models has nevertheless become concentrated in industry. Nearly 90\% of the notable AI models identified by the AI Index in 2024 originated from industry, compared with approximately 60\% in 2023. Academia, however, remained the leading institutional source of highly cited AI research. This division has consequences for robustness research. Industry has access to the computational resources, deployment platforms, and operational telemetry necessary to train and monitor foundation models at scale, whereas academic institutions remain central to independent evaluation, methodological development, and critical analysis. Robust deployment therefore requires collaboration between industrial model providers and external researchers, particularly because deployment data, model weights, and detailed failure reports are not always publicly accessible. Patent activity provides a further indicator that AI research is being translated into deployable intellectual property. The number of granted AI patents increased from 3,833 in 2010 to 122,511 in 2023, with an increase of 29.6\% between 2022 and 2023. This growth indicates confidence in the commercial and institutional applicability of AI.

\subsection{Education Adoption} 
\label{subsec:education_acceptance} 

Responsible adoption depends on whether users understand both the capabilities and limitations of AI systems. Education is therefore a prerequisite for meaningful acceptance. The 2025 AI Index reports that approximately two-thirds of countries offer or plan to offer computer-science education at the K-12 level, approximately twice the proportion reported in 2019. In the United States, 81\% of K-12 computer-science teachers believe that AI should be included in foundational computer-science education, but fewer than half report being prepared to teach it. This gap between perceived importance and instructional readiness parallels a broader gap between AI adoption and the ability to evaluate AI outputs critically. For foundation models, literacy should include more than knowledge of how to access or prompt a model. Users should understand uncertainty, distribution shift, hallucination, demographic performance differences, prompt sensitivity, and the limits of model explanations. In vision applications, operators should also understand how sensor properties, image quality, viewpoint, environmental conditions, and prompt placement affect predictions. Without such knowledge, increased use can produce automation bias and inappropriate reliance rather than informed acceptance. Education thus contributes to socio-technical robustness by calibrating user trust and enabling users to recognize, report, and correct failures.

\subsection{Public Acceptance and Trust} 
\label{subsec:public_acceptance} 

The Stanford Index indicate growing awareness and cautious optimism rather than uniform confidence in AI systems. Acceptance differs substantially across regions. In 2024, the proportion of respondents who considered AI more beneficial than harmful was 83\% in China, 80\% in Indonesia, and 77\% in Thailand. The corresponding proportions were 40\% in Canada, 39\% in the United States, and 36\% in the Netherlands. These differences demonstrate that acceptance is shaped not only by technical performance but also by cultural expectations, prior experiences, media coverage, institutional trust, and perceived distributions of benefits and harms. A foundation model may therefore exhibit similar benchmark performance across countries while receiving substantially different levels of public acceptance. Trust in specific properties of AI systems remains more fragile than general optimism. Globally, the proportion of respondents who trusted AI companies to protect personal data declined from 50\% in 2023 to 47\% in 2024. Confidence that AI systems are unbiased and free from discrimination also declined. In autonomous transportation, 61\% of surveyed individuals in the United States reported fear of self-driving vehicles, while only 13\% reported trusting them. These findings reveal that growing exposure to AI does not necessarily produce greater trust. Acceptance may increase when users recognize potential utility, even while concerns about privacy, fairness, safety, and accountability remain unresolved. Public demand for regulation further illustrates the distinction between adoption and trust. In 2023, 73.7\% of surveyed local policymakers in the United States agreed that AI should be regulated, compared with 55.7\% in 2022. Regulatory support should not be interpreted solely as resistance to AI adoption. It can also represent a demand for the governance structures necessary to sustain adoption, including transparency, documentation, auditing, accountability, and mechanisms for recourse. Regulation may therefore function as part of socio-technical robustness by establishing conditions under which institutions and the public are willing to accept AI-enabled systems.

The trends reported by the 2025 AI Index describe a period in which deployment is expanding more rapidly than public trust. Organizational use, investment, medical authorization, autonomous transportation, research output, and education are increasing, while concerns about privacy, fairness, and safety persist. This divergence is an important robustness indicator. It suggests that future robustness research should evaluate not only whether foundation models withstand technical disturbances, but also whether the systems built around them earn and maintain justified trust during sustained real-world deployment.

\section{Article Glossary}

To aid readability, important definitions and terminologies in each chapter are collected and presented in Tables~\ref{tab:glossary_ch1a},~\ref{tab:glossary_ch2},~\ref{tab:glossary_ch3},~\ref{tab:glossary_ch4},~\ref{tab:glossary_ch5},~\ref{tab:glossary_ch6}, and~\ref{tab:glossary_ch7}.

\begin{table}[htbp]
\centering
\small
\renewcommand{\arraystretch}{1.15}
\begin{tabularx}{\linewidth}{>{\raggedright\arraybackslash}p{0.24\linewidth}X}
\toprule
Term & Definition \\
\midrule
Robustness & An all-encompassing term used to guarantee the workings of an automated system under duress, including noise, errors, faults, and distribution shift. \\
Reliability & A measure of whether a model decides correctly under known training conditions on unseen samples from the same domain. \\
Stability & A measure of whether a model’s outputs change when the input is only slightly perturbed. \\
Resilience & A system-level measure of recovery when an adversarial or malicious intervention changes the test input or when a component fails. \\
Sensitivity & A measure that evaluates model performance after applying generic perturbations to the test data, ranging from noise to more complex interventions that test tolerance to changes in input features and variables. \\
Primary robustness & A notion of robustness that asks whether the model keeps the same decision when the input is perturbed within a small neighborhood. \\
Secondary robustness & A notion of robustness that asks whether the model’s representations change in step with the perturbation-induced change in the target, rather than staying fixed. \\
Foundation model & A large-scale model trained on massive data so that it can serve as a general base for many downstream tasks. \\
LLM & A foundation model that operates on language data; the paper treats LLMs as a subset of foundation models. \\
Paradigm: a priori & Robustness work that happens earlier in the learning process, such as training-time optimization and representation shaping. \\
Paradigm: a posteriori & Robustness work that is applied after a model has been trained, such as supervised finetuning, prompting, and reinforcement learning. \\
Paradigm: post-hoc & Robustness work that analyzes a trained model after the fact, such as out-of-distribution detection or other red-teaming methods. \\
Paradigm: ad hoc & A technique built for a specific purpose or application, rather than a general training or analysis framework. \\
\bottomrule
\end{tabularx}\caption{Glossary of terminologies in Chapter~\ref{chap:Robustness}.}\label{tab:glossary_ch1a}
\end{table}

\begin{table}[htbp]
\centering
\small
\renewcommand{\arraystretch}{1.15}
\begin{tabularx}{\linewidth}{>{\raggedright\arraybackslash}p{0.24\linewidth}X}
\toprule
Term & Definition \\
\midrule
Self-supervised learning & A training strategy that creates pseudo-labels from unlabeled data so the model can learn a useful representation before downstream supervision. \\
Pretext task & An auxiliary task used during self-supervised learning to force the model to learn structure in the data, such as rotation prediction or masked prediction. \\
Projector head & A head placed on top of the representation space during self-supervised training to extract pseudo-task-specific statistics. \\
Contrastive learning & A family of pretext tasks that learns to separate positive and negative pairs by comparing their representations. \\
Sample-contrastive learning & A contrastive approach that promotes sample uniformity by spreading different samples apart in the representation space. \\
Dimension-contrastive learning & A contrastive approach that promotes feature decorrelation by encouraging different dimensions to carry distinct information. \\
Dimensional collapse & A failure mode in which a high-dimensional representation effectively occupies a lower-dimensional subspace. \\
Effective rank & A summary of how broadly the representation spreads across its singular directions; a higher effective rank indicates a richer representation. \\
Uniformity & A property of representations in which samples are spread more evenly across the representation space. \\
Feature decorrelation & A property in which different representation dimensions become less redundant and carry more distinct information. \\
\bottomrule
\end{tabularx}\caption{Glossary of terminologies in Chapter~\ref{chap:SSL}.}\label{tab:glossary_ch2}
\end{table}

\begin{table}[htbp]
\centering
\small
\renewcommand{\arraystretch}{1.15}
\begin{tabularx}{\linewidth}{>{\raggedright\arraybackslash}p{0.24\linewidth}X}
\toprule
Term & Definition \\
\midrule
Tokenization & The process of breaking an input into tokens that can be processed by a transformer; in vision, this can mean patches, regions, or other units. \\
Positional encoding & Information added to tokens so the model can keep track of where each token came from after flattening or sequence formation. \\
Self-attention & A mechanism that lets the model focus on relevant parts of the same input sequence and combine local and global context. \\
Multi-head self-attention & A version of self-attention that uses several attention heads in parallel so different relationships can be captured at once. \\
Cross-attention & An attention mechanism that transfers information from one input stream to another, such as from prompts to image features. \\
Layer normalization & A normalization step applied within each token so that transformer representations remain stable across different sequence lengths and batch sizes. \\
Multimodal learning & Learning that combines information from multiple data sources or sensors, such as vision, text, depth, or IMU streams. \\
Feature collapse & A multimodal failure mode in which the learned representation uses only a limited set of directions or features. \\
Modal collapse & A multimodal failure mode in which one dominant modality overwhelms the others in the fused representation. \\
Fusion & The process of combining modalities so that complementary information is preserved rather than overwritten. \\
\bottomrule
\end{tabularx}\caption{Glossary of terminologies in Chapter~\ref{chap:Transformer}.}\label{tab:glossary_ch3}
\end{table}

\begin{table}[htbp]
\centering
\small
\renewcommand{\arraystretch}{1.15}
\begin{tabularx}{\linewidth}{>{\raggedright\arraybackslash}p{0.24\linewidth}X}
\toprule
Term & Definition \\
\midrule
Task-specific head & The downstream component placed on top of a foundation model to solve a particular task such as classification, regression, or segmentation. \\
Linear probe & A simple task-specific head that freezes the foundation model and learns only a linear layer on top of its representations. \\
Supervised fine-tuning & Training a pretrained model or its head on labeled task-specific data so it performs well on the new task. \\
Parameter-efficient fine-tuning & A family of methods that adapts a pretrained model by changing only a small subset of parameters. \\
LoRA & A parameter-efficient method that assumes the finetuning update is low-rank and learns the update in a compact form. \\
Domain adaptation & A training setup that uses labeled source data and at least some target-domain data to improve performance on the target domain. \\
Domain generalization & A setup in which the learner sees one or more source domains during training but must generalize to an unseen target domain. \\
Test-time adaptation & A deployment-time strategy in which the model adapts online to unlabeled test data before or while making predictions. \\
In-context learning & An inference-time strategy in which the model is conditioned on instructions or demonstrations instead of changing its parameters. \\
\bottomrule
\end{tabularx}\caption{Glossary of terminologies in Chapter~\ref{chap:Finetuning}.}\label{tab:glossary_ch4}
\end{table}

\begin{table}[htbp]
\centering
\small
\renewcommand{\arraystretch}{1.15}
\begin{tabularx}{\linewidth}{>{\raggedright\arraybackslash}p{0.24\linewidth}X}
\toprule
Term & Definition \\
\midrule
Alignment & The process of making a model’s behavior match human or AI preferences or similarity judgments. \\
Preference dataset & A dataset built from human judgments over pairs or triplets, usually to indicate which item is preferred or more similar. \\
Bradley-Terry model & A pairwise preference model that turns comparisons into preference probabilities through an underlying reward score. \\
Plackett-Luce model & A ranked-choice preference model used when humans provide an ordering over more than two options. \\
RLHF & A preference-alignment approach that trains a reward model from human feedback and then optimizes the model to maximize that reward while staying close to the original policy. \\
Direct preference optimization & A preference-alignment method that removes explicit reward modeling and directly optimizes the policy toward preferred responses. \\
Representation editing & A targeted post-hoc intervention that changes a specific internal association, feature, or behavior while trying to preserve the rest of the model. \\
Steering-vector edit & A representation edit that adds an attribute-specific direction to hidden states during inference to steer the model’s behavior. \\
Locality & The requirement that an edit changes the intended behavior without broadly altering unrelated behavior. \\
Specificity & The requirement that an edit affects the desired target behavior and not nearby or unrelated concepts. \\
\bottomrule
\end{tabularx}\caption{Glossary of terminologies in Chapter~\ref{chap:Alignment}.}\label{tab:glossary_ch5}
\end{table}

\begin{table}[htbp]
\centering
\small
\renewcommand{\arraystretch}{1.15}
\begin{tabularx}{\linewidth}{>{\raggedright\arraybackslash}p{0.24\linewidth}X}
\toprule
Term & Definition \\
\midrule
Post-hoc analysis & An after-the-fact evaluation of a trained model that uses its outputs and other available signals to judge confidence, reliability, or shift. \\
Red teaming & A post-hoc analysis practice that probes a model for failure modes such as misprediction, distribution shift, or adversarial behavior. \\
Misprediction detection & A post-hoc task that checks whether a model’s predicted class is likely to be correct or incorrect. \\
OOD detection & A task that determines whether a test sample belongs to the training distribution or to a shifted distribution. \\
Adversarial detection & A task that determines whether a sample has been corrupted by imperceptible, model-dependent adversarial noise. \\
Anomaly detection & A task that characterizes how rare or unusual a sample is relative to a known distribution. \\
Novelty detection & A task that asks whether a sample comes from a concept or class that was not seen during training. \\
Aleatoric uncertainty & Uncertainty that comes from the data itself and from the randomness in sampling the training domain. \\
Epistemic uncertainty & Uncertainty that comes from the model, including the architecture, initialization, optimization, and other modeling choices. \\
Purview & The portion of a model’s capacity that was not learned during training and is therefore available for inference-time analysis or failure cases. \\
\bottomrule
\end{tabularx}\caption{Glossary of terminologies in Chapter~\ref{chap:Misprediction}.}\label{tab:glossary_ch6}
\end{table}

\begin{table}[htbp]
\centering
\small
\renewcommand{\arraystretch}{1.15}
\begin{tabularx}{\linewidth}{>{\raggedright\arraybackslash}p{0.24\linewidth}X}
\toprule
Term & Definition \\
\midrule
Observed correlation explanation & A post-hoc explanation that answers a why-this-prediction question by retroactively finding features associated with the predicted class. \\
Observed counterfactual explanation & A post-hoc explanation that answers a what-if question by studying how changes to the input or features would alter the prediction. \\
Observed contrastive explanation & A post-hoc explanation that answers a why this rather than that question by comparing the predicted class with a contrast class. \\
Introspection & A post-hoc reflection process in which the model examines its own prediction by introducing an alternative label and measuring the resulting change in its parameters. \\
Introspective features & The gradients or parameter-change signals extracted during introspection to represent the model’s notion of class difference. \\
Uncertainty quantification & The assignment of probabilities to model decisions when the state of the system is not fully known. \\
Frequentist uncertainty & Uncertainty viewed as variability across repeated samples from the same input distribution. \\
Bayesian uncertainty & Uncertainty viewed as variability across alternative model configurations given a prior belief and likelihood. \\
Negative log-likelihood & A probability-based uncertainty measure that treats the model’s outputs as predictive distributions and penalizes low probability on the true class. \\
Margin as uncertainty & An uncertainty signal based on how far apart the top prediction and the runner-up prediction are; smaller margins imply greater uncertainty. \\
\bottomrule
\end{tabularx}\caption{Glossary of terminologies in Chapter~\ref{chap:Explainability}.}\label{tab:glossary_ch7}
\end{table}

\backmatter  

\printbibliography

\end{document}